\documentclass{article} %
\usepackage{style/iclr2027_conference,times}

\usepackage{amsmath,amsfonts,bm}

\def\eqref#1{equation~\ref{#1}}

\def\1{\bm{1}}

\DeclareMathAlphabet{\mathsfit}{\encodingdefault}{\sfdefault}{m}{sl}
\SetMathAlphabet{\mathsfit}{bold}{\encodingdefault}{\sfdefault}{bx}{n}

\usepackage{float}
\usepackage[hidelinks]{hyperref}
\usepackage{url}
\usepackage{booktabs}
\usepackage{multirow}
\usepackage{graphicx}   %
\usepackage{capt-of}
\usepackage{fontawesome5}
\usepackage{pifont}
\usepackage{tabularx}
\usepackage{wrapfig} 
\usepackage{listings}
\usepackage{contour}
\usepackage{stmaryrd}
\usepackage{bbm}

\newcommand{\cmark}{\ding{51}}
\newcommand{\xmark}{\ding{55}}
\newcommand{\rel}{\operatorname{rel}}

\definecolor{ddblue}{HTML}{5A8BEC}
\definecolor{ddorange}{HTML}{F5923B}
\definecolor{ddbrown}{HTML}{8C6D31}
\definecolor{ddteal}{HTML}{47C5AC}
\definecolor{ddpurple}{HTML}{8C5CD1}
\definecolor{ddpink}{HTML}{E6729D}
\newcommand{\lmcolor}{ddblue}
\newcommand{\callpathcolor}{ddbrown}
\newcommand{\setbasedcolor}{ddteal}
\newcommand{\handcraftedcolor}{ddorange}
\newcommand{\generalgraphcolor}{ddpink}
\newcommand{\mpnncolor}{ddpink}
\newcommand{\graphtransformercolor}{ddpink}
\newcommand{\dagcolor}{ddpurple}

\newcommand{\fdscore}[2]{\makebox[7em][c]{$#1 \pm #2$}}
\newcommand{\fdbest}[2]{\makebox[7em][c]{\scalebox{0.914}[1]{$\mathbf{#1 \pm #2}$}}}
\newcommand{\fdsecond}[2]{\makebox[7em][c]{$\underline{#1 \pm #2}$}}
\newcommand{\resultscore}[2]{\makebox[7em][c]{$#1 \pm #2$}}
\newcommand{\resultbest}[2]{\makebox[7em][c]{\scalebox{0.914}[1]{$\mathbf{#1 \pm #2}$}}}
\newcommand{\resultsecond}[2]{\makebox[7em][c]{$\underline{#1 \pm #2}$}}

\title{\raisebox{-0.15em}{\includegraphics[height=1.05em]{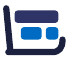}}\;
Iditarod: What Makes a Good Distributed Trace Representation?}

\author{\parbox{\dimexpr\textwidth-2\tabcolsep\relax}{\raggedright
Hugo Miccinilli\textsuperscript{1,2}\thanks{Main author. Correspondence: \href{mailto:hugo.miccinilli@datadoghq.com}{\texttt{hugo.miccinilli@datadoghq.com}}.}\quad
Ben Cohen\textsuperscript{1}\thanks{Joint supervision.}\quad
Ameet Talwalkar\textsuperscript{1,3}\quad
Othmane Abou-Amal\textsuperscript{1}\\[3pt]
David Asker\textsuperscript{1}\quad
Wassila Ouerdane\textsuperscript{2$\dagger$}\quad
Mikhail Khodak\textsuperscript{4,1$\dagger$}\\[5pt]
\normalfont\small
\textsuperscript{1}Datadog\quad
\textsuperscript{2}Universit\'e Paris-Saclay, CentraleSup\'elec, MICS \quad
\textsuperscript{3}Carnegie Mellon University\\
\textsuperscript{4}University of Wisconsin - Madison
}
}

\newcommand{\hugo}[1]{{#1}}
\newcommand{\hugobis}[1]{{#1}}

\newcommand{\iditarodLicense}{Apache 2.0}
\newcommand{\iditarodCorpusName}{Datadog}

\newcommand{\iditarodReleasedTraces}{3.18 million}
\newcommand{\iditarodReleasedTraceCount}{3,182,575}
\newcommand{\iditarodReleasedNodeCount}{236,510,733}
\newcommand{\iditarodReleasedEdgeCount}{233,328,158}
\newcommand{\iditarodReleasedServiceCount}{2,783}

\newcommand{\iditarodPublicTraceCount}{24,893}
\newcommand{\iditarodPublicNodeCount}{4,323,703}
\newcommand{\iditarodPublicEdgeCount}{4,298,810}
\newcommand{\iditarodPublicServiceCount}{584}
\newcommand{\iditarodBenchmarkTraceCount}{3,207,468}
\newcommand{\iditarodBenchmarkNodeCount}{240,834,436}
\newcommand{\iditarodBenchmarkEdgeCount}{237,626,968}
\newcommand{\iditarodBenchmarkServiceCount}{3,367}

\newcommand{\trQueryCount}{3,980}
\newcommand{\trQrelCount}{1,134,621}
\newcommand{\trTraceCount}{45,077}

\newcommand{\trHumanAnnotatorCount}{5}
\newcommand{\trHumanQueryCount}{90}
\newcommand{\trHumanPairCount}{360}
\newcommand{\trHumanQrelAgreement}{94.8\%}
\newcommand{\trHumanAdjacentAgreement}{94.2\%}
\newcommand{\trHumanInterAgreement}{97.7\%}

\newcommand{\fdInstanceCount}{1,158}
\newcommand{\fdFaultyCount}{169}
\newcommand{\fdHealthyCount}{989}
\newcommand{\fdFaultyRate}{14.6\%}
\newcommand{\fdTraceCount}{3,108,538}
\newcommand{\fdNodeCount}{231,638,115}
\newcommand{\fdEdgeCount}{228,529,577}
\newcommand{\fdServiceCount}{2,305}
\newcommand{\fdServiceCountShort}{2.3K}

\newcommand{\intrinsicLabeledExampleCount}{54,755}
\newcommand{\lbTraceCount}{15,755}

\newcommand{\lbNoBottleneckCount}{11,650}
\newcommand{\lbHasBottleneckCount}{4,105}
\newcommand{\epTraceCount}{39,000}

\newcommand{\epNoErrorCount}{31,252}
\newcommand{\epIsolatedCount}{3,874}
\newcommand{\epPropagatedCount}{3,874}

\usepackage{enumitem}

\makeatletter
\let\oldsection\section
\def\section{%
  \@ifstar
    {\oldsection*}%
    {\sectionnovspace}%
}
\newcommand{\sectionnovspace}[1]{%
  \vspace{-4pt}%
  \oldsection{#1}%
  \vspace{-5pt}%
}
\let\oldsubsection\subsection
\def\subsection{%
  \@ifstar
    {\oldsubsection*}%
    {\subsectionnovspace}%
}
\newcommand{\subsectionnovspace}[1]{%
  \vspace{-4pt}%
  \oldsubsection{#1}%
  \vspace{-5pt}%
}
\let\oldparagraph\paragraph
\renewcommand{\paragraph}[1]{%
  \vspace{-0pt}%
  \oldparagraph{#1}%
}
\makeatother

\usepackage{threeparttable}

\iclrfinalcopy %
\begin{document}

\maketitle
\lhead{Preprint}

\begin{abstract}
Distributed traces---graph-based records of individual request executions---are critical for understanding and operating production software systems across industries, supporting security, performance optimization, and debugging.
However, they have received comparatively little attention in machine learning, despite rapid progress in both AI-driven software engineering and graph representation learning.
We address this gap with \textbf{Iditarod}, the first multitask benchmark for distributed trace representation learning on real-world data.
Iditarod combines a new corpus of \iditarodReleasedTraces{} traces from Datadog's internal systems with a subset of the Uber trace corpus.
Its four tasks evaluate two complementary aspects of representation quality: (a)~preserving key properties of individual traces through two intrinsic tasks and (b)~providing efficient and performant embeddings for downstream applications through the Trace Retrieval task and the multimodal Faulty Deployment detection task over traces and time series.
Our evaluation of \hugo{twenty} different trace embedding methods on Iditarod includes models that process traces as either serialized text, call-path collections, or graphs.
We find that to match or outperform language encoders on the intrinsic tasks and Trace Retrieval, graph neural networks often need to exploit the directed acyclic structure of traces.
On Faulty Deployment, meanwhile, we find that no encoder produces trace embeddings that improve upon using time series alone, while a handcrafted feature extractor does, revealing a gap in current graph representation capabilities. Iditarod's data and evaluation code are available
under the \iditarodLicense{} License.\looseness-1

{\small\centering
\href{https://huggingface.co/collections/Datadog/iditarod}{%
\raisebox{-0.2em}{\includegraphics[height=1.2em]{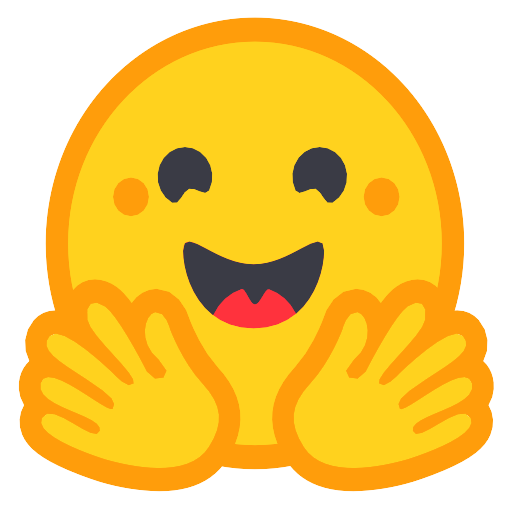}}\;
Datasets \& Leaderboard}\qquad
\href{https://github.com/DataDog/iditarod-bench}{\faGithub\; Code}\par
}
\end{abstract}

\section{Introduction}

Modern software systems are built on distributed architectures, decomposing applications into hundreds to thousands of independently deployable services to gain agility and scalability \citep{dragoniMicroservicesYesterdayToday2017,liEnjoyYourObservability2022,soldaniPainsGainsMicroservices2018}. A single request may traverse dozens of these services across multiple nodes and datacenters \citep{liEnjoyYourObservability2022,zhouFaultAnalysisDebugging2021b}. System failures have been estimated to cost trillions of dollars each year, making rapid detection and diagnosis essential \citep{krasner2018,zhangEfficientRobustTrace2023}. To operate these systems, engineers rely on {\em observability platforms}, which center on three major signals: metrics, logs, and distributed traces \citep{liEnjoyYourObservability2022}. Each trace records a request's execution as a rooted tree of spans, each carrying timing and execution metadata and its parent-child position \citep{sigelmanDapperLargeScaleDistributeda,liEnjoyYourObservability2022}.

Traces are a natural fit for graph learning, and a growing body of work applies machine learning to them \citep{zhangEfficientRobustTrace2023,dingTraceAnomalyDetection2024,liuUnsupervisedDetectionMicroservice2020,xiePointwiseGroupwiseFast2023,xieUnsupervisedAnomalyDetection2023,zhangTraceCRLContrastiveRepresentation2022}, resulting in benchmarks for anomaly detection and root cause analysis \citep{sunComprehensiveBenchmarkEmpirical2025,phamRCAEvalBenchmarkRoot2025,xu2025openrca}. However, these rely on faults injected into small-scale testbeds rather than incidents observed in production, which limits how well they reflect real-world complexity. Furthermore, they focus mainly on failure detection, a high-value use of trace data but not the only one.
In particular, traces are also used to understand system behavior, e.g. by retrieving requests that match a pattern or inspecting an execution's structure;
past benchmarks' focus on failure detection tells us little about such capabilities.
We thus want {\em multitask} benchmarks, which in other modalities have been catalysts for progress in representation learning \citep{enevoldsenMMTEBMassiveMultilingual2025,huOpenGraphBenchmark2020}.\looseness-1

Overall, these limitations raise a basic question: what makes a good distributed trace representation? Our answer is that a good representation both (1)~preserves important properties of individual traces and (2)~supports useful downstream operational tasks by efficiently encoding the relevant information.
To measure these complementary desiderata, we introduce \textbf{Iditarod}, a benchmark that combines \iditarodReleasedTraces{} newly released real-world traces from Datadog's own telemetry with a subset of the Uber trace corpus \citep{leeTaleErrorsMicroservices2024}.
The following summarizes the contributions we make via the release of and evaluations with Iditarod:
\begin{itemize}[leftmargin=*,itemsep=0pt,topsep=0pt]
    \item \textbf{The first real-world multitask trace benchmark:}
    Iditarod is the first machine learning benchmark for evaluating representation on real-world traces. It contains two intrinsic tasks, which measure where latency is concentrated and how errors are distributed, and two extrinsic tasks, which evaluate utility on practical workflows: trace retrieval from natural-language queries and faulty deployment detection.
    The latter task is both {\em multi-modal}, as we provide contemporaneous application performance monitoring~(APM) time series, and {\em latency-sensitive}, requiring representation and prediction to happen fast enough to enable early remediation.
    In addition to being multi-modal, Iditarod is also {\em multi-source}, incorporating traces from Datadog's internal systems and the Uber corpus, and includes the public release of \iditarodReleasedTraces{} new traces.\looseness-1
    \item \textbf{A method for trace-retrieval labeling:}
    To build the trace-retrieval task, we introduced budgeted query relaxation, a method for deriving graded query--trace relevance labels at scale without human annotation.
    The approach is validated via human graders, achieving \trHumanQrelAgreement{} agreement.
     \item \textbf{Diverse evaluation:}
     We evaluate \hugo{twenty} trace encoders spanning distinct ways of processing traces: as text, call-paths, and graphs;
     for the latter, we also study different architectures that take varying advantage of edge structure, including set-based approaches, general graph approaches, and directed acyclic graph~(DAG) approaches.
     Increasing exploitation of edge structure leads to graph neural networks~(GNNs) that are competitive with large-language model~(LLM) embedders, but neither is uniformly better across categories.
     Current encoders thus capture different aspects of trace information but do not provide a uniformly strong representation across both desiderata.
     \item \textbf{New capabilities gaps:}
     We find that all trace representation methods fail to improve upon using APM time series alone at faulty deployment detection.
     At the same time, by combining handcrafted features with quantile-based pooling, we show that traces contain useful information for this task.
     We also find that LLMs---whether used as embedders, in-context learners, or agents---are often too costly to use in practice for tasks like faulty deployment detection.
     Such gaps in capabilities establish concrete objectives for future trace representation methods to conquer.
\end{itemize}

\begin{figure}[!t]
    \centering
    \includegraphics[width=0.9\linewidth]{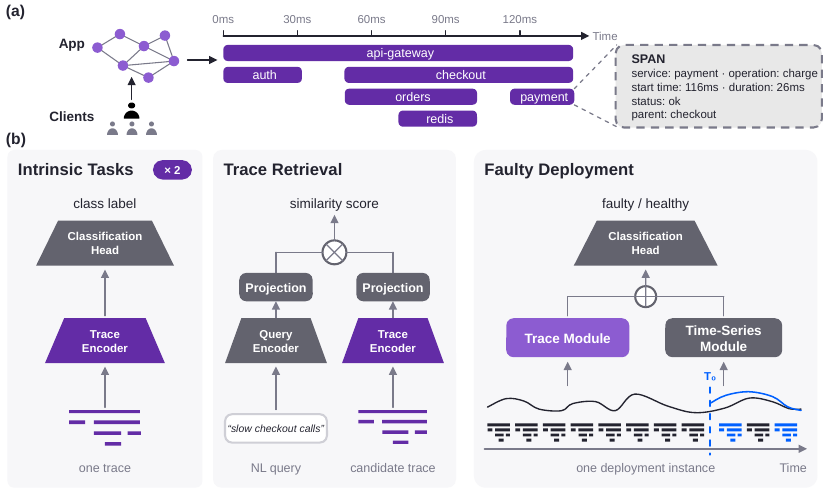}\vspace{-15pt}
    \caption{\textbf{One trace encoder, four tasks.} \textbf{(a)} A request traverses a distributed application, whose services emit spans that together form a trace, shown as a flame graph in which nesting encodes parent-child relations and bar length represents duration. \textbf{(b)} A trace encoder ({\color{violet}purple}) maps each trace to a fixed-size vector consumed by the two intrinsic tasks and by two extrinsic tasks, Trace Retrieval and Faulty Deployment. Task architectures operate on one trace, a query and candidate trace, or a deployment instance combining traces with APM time series.}
    \label{fig:iditarod-overview}
\end{figure}

\section{Related Work}

\textbf{Graph learning benchmarks.} The graph ML community has built standardized benchmarks around canonical tasks such as node classification, link prediction, and graph classification \citep{huOpenGraphBenchmark2020,dwivediLongRangeGraph2023}. Graph retrieval from natural-language queries remains underexplored in these benchmarks~(see Appendix~\ref{app:ir_positioning}). Recent position work argues that further progress requires benchmarks grounded in real-world applications and developed with domain expertise \citep{bechler-speicherPositionGraphLearning2025a}. Observability offers a rich set of real-world use cases yet remains underrepresented in graph-learning benchmarks (Table~\ref{tab:graph-benchmarks}). In particular, distributed traces form rooted execution trees, a special case of DAGs.
Despite the many architectures proposed for DAGs~\citep{zhangDVAEVariationalAutoencoder2019, thostDirectedAcyclicGraph2020, dongPACEParallelizableComputation2022, luoTransformersDirectedAcyclic2023, reyDirectedAcyclicGraph2026}, real-world benchmarks remain scarce, with evaluations relying heavily on synthetic DAGs or graphs made acyclic by removing edges~\citep{luoTransformersDirectedAcyclic2023}.
Beyond static graphs, temporal and dynamic graph learning has attracted growing interest, motivating benchmarks such as TGB~\citep{huangTemporalGraphBenchmark2023a}. Traces offer a distinct setting for this because their temporal information is tied to events within an individual request execution rather than to graph evolution.\looseness-1

\begin{table}[!t]
  \centering
  \small
  \caption{Comparison with graph benchmarks.}
  \label{tab:graph-benchmarks}
  \begin{tabularx}{\columnwidth}{lXcccc}
    \toprule
    Benchmark & Domain(s) & \#Graphs & \#Nodes & \#Edges & Temporal \\
    \midrule
    OGB \citeyearpar{huOpenGraphBenchmark2020} & Society, Nature, Information & 1M+ & 229M+ & 2B+ & \xmark \\
    LRGB \citeyearpar{dwivediLongRangeGraph2023} & Chemistry, Computer Vision & 694K+ & 82M+ & 404M+ & \xmark \\
    TGB \citeyearpar{huangTemporalGraphBenchmark2023a} & Social, Interaction, Rating, Traffic, Trading & 9 & 2M+ & 240M+ & \cmark \\
    \midrule
    Iditarod & Observability & 3.2M+ & 240M+ & 237M+ & \textbf{\cmark} \\
    \bottomrule
  \end{tabularx}
\end{table}

\textbf{AIOps and trace analysis.}
Much of trace-based ML research has focused on anomaly detection and root cause analysis \citep{liuUnsupervisedDetectionMicroservice2020,xieUnsupervisedAnomalyDetection2023,dingTraceAnomalyDetection2024, phamRCAEvalBenchmarkRoot2025}. Open-source microservice testbeds such as TrainTicket \citep{zhouFaultAnalysisDebugging2021b} and DeathStarBench \citep{ganOpenSourceBenchmarkSuite2019a} have supported this work by enabling controlled fault injection and data collection. However, results are difficult to compare across studies: some relied on non-public production data \citep{xiePointwiseGroupwiseFast2023,zhangEfficientRobustTrace2023}, while others used open-source testbeds with heterogeneous pipelines, fault configurations, and label definitions. Public releases of real-world distributed traces remain rare; the Uber corpus is one example, but it does not define benchmark tasks~\citep{leeTaleErrorsMicroservices2024}.
Recognizing this fragmentation, recent efforts have established standardized benchmarks for trace analysis (Appendix~\ref{app:benchmark_comparisons}, Table~\ref{tab:fd-comparison}). TADBench \citep{sunComprehensiveBenchmarkEmpirical2025} consolidates several datasets under a unified framework for trace anomaly detection. RCAEval \citep{phamRCAEvalBenchmarkRoot2025} provides 735 failure cases across three testbed systems with multi-source telemetry for root cause analysis. OpenRCA \citep{xu2025openrca} curates 335 cases from AIOps Challenge datasets \citep{liConstructingLargeScaleRealWorld2022}, including systems deployed on real-world infrastructure. Two limitations remain. First, the underlying systems span only tens of services, limiting the scale and topological diversity represented. Second, their anomalies are predominantly resource-level faults such as CPU stress, memory exhaustion, network delay, and packet loss, introduced through chaos engineering tools rather than encountered naturally in production. Faulty deployment detection lies outside this scope. It asks whether a new service version introduced a fault. To our knowledge, no public benchmark targets this task or pairs real-world traces with labels from naturally occurring deployment faults.

Together, these gaps motivate a benchmark that evaluates trace representations across both intrinsic properties of individual executions and downstream operational tasks, using real-world traces rather than exclusively controlled fault-injection data.
\section{Iditarod: A Trace-Centric Multitask Benchmark}
Iditarod combines two sources of real-world traces. The first, which we release under the procedure described in Appendix~\ref{app:release_protocol}, consists of \iditarodReleasedTraces{} traces collected by Datadog solely from its own internal systems. It contains no customer data. We also integrate a subset of the Uber trace corpus \citep{leeTaleErrorsMicroservices2024}, yielding data from two independent systems.
Iditarod defines four tasks in two families, intrinsic and extrinsic. Both corpora contribute traces to the intrinsic tasks, while the extrinsic tasks draw only on the Datadog corpus. Intrinsic tasks test whether a representation preserves key properties of an individual trace, independently of any downstream workflow. The two together comprise \intrinsicLabeledExampleCount{} labeled examples and probe complementary combinations of span attributes and graph structure:
\begin{itemize}[leftmargin=*,itemsep=0pt,topsep=0pt]
    \item \textbf{Latency Bottleneck (LB)} combines duration and critical-path structure. Its labels are \emph{has bottleneck} and \emph{no bottleneck}. A trace has a bottleneck when one non-root critical-path span contributes strictly more exclusive time than all remaining critical-path spans combined.
    \item \textbf{Error Pattern (EP)} combines span status and structure. It distinguishes traces with \emph{no error}, \emph{isolated} error spans, and \emph{propagated} errors along a parent-child chain.
\end{itemize}
Label constructions, dataset statistics, and an illustration appear in Appendix~\ref{app:intrinsic_details}. Two extrinsic tasks measure utility on real workflows: Trace Retrieval~(TR) and Faulty Deployment Detection~(FD).
  
\subsection{Iditarod-TR: Trace Retrieval}
\label{sec:trace-retrieval}
\begin{figure}[!t]
    \centering
    \includegraphics[width=0.9\linewidth]{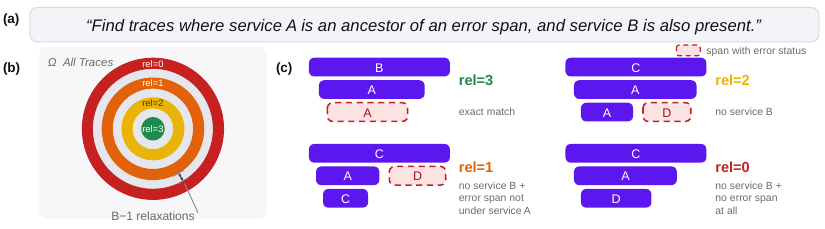}\vspace{-10pt}
    \caption{\textbf{Budgeted query relaxation.}
    \textbf{(a)} A natural-language query.
    \textbf{(b)} Nested result sets from relaxation. Rings are relevance levels, spaced by budget $B$.
    \textbf{(c)} One trace example per level.
    }
    \label{fig:tr-budgeted_relaxation}
\end{figure}

Runtime conditions can make nominally similar requests follow very different execution paths, so even the engineers who own a service struggle to anticipate the full space of traces it produces. Retrieving traces is therefore central to understanding how a system behaves in production and to inspecting requests during incidents.
Observability platforms expose structured query languages that retrieve traces matching explicit predicates and are effective for exact filtering. Embedding-based retrieval complements them by ranking semantically related traces when the behavior of interest is only partially specified or expressed in natural language. It supports trace search without mastering a platform-specific query language and surfaces relevant traces beyond exact matches. Compact trace representations also offer an attractive hot storage layer in this setting: on our data, a 512-dimensional float32 embedding is 23$\times$ smaller than the average trace serialized as JSON.
These applications motivate Iditarod-TR. Given a natural-language query $q_{\text{nlq}}$, TR evaluates rankings of its labeled candidate traces by relevance (Figure~\ref{fig:tr-budgeted_relaxation}). Table~\ref{tab:tr_taxonomy} summarizes the three query types. 

\begin{table}[!t]
  \centering
  \small
  \caption{\textbf{Query taxonomy.}}
  \label{tab:tr_taxonomy}
  \begin{tabularx}{\linewidth}{@{}l>{\raggedright\arraybackslash}X l@{}}
    \toprule
    Category & Description & Example \\
    \midrule
    Trace-Level & Aggregate trace properties only.
      & \emph{Show me traces that took more than a second.} \\
    Non-Structural & One or more span constraints, no relation required between them.
      & \emph{Requests that touched both service A and service B.} \\
      Structural & At least one relation between spans, direct or indirect.
      & \emph{Which traces have service A calling into service B?} \\
    \bottomrule
  \end{tabularx}
\end{table}

Producing graded relevance judgments at this scale by hand would require experts to assess many query--trace pairs \citep{thakurBEIRHeterogeneousBenchmark2021}. We instead introduce \textbf{budgeted query relaxation}: starting from exact matches, the method progressively removes or weakens query constraints, and relevance decreases with the number of changes needed to retrieve a trace (Figure~\ref{fig:tr-budgeted_relaxation}).
Each $q_{\mathrm{nlq}}$ is an LLM rendering (see Appendix~\ref{app:nlq_generation}) of a structured trace query $q_{\mathrm{struct}}$ executed by a deterministic query engine. 
For concision, we write $q$ for $q_{\mathrm{struct}}$ and let $F(q)$ denote the set of traces returned by $q$.
Controlled relaxations of $q$ expand this set, yielding graded relevance labels without human judgments on individual pairs. Budgeted query relaxation has two components: an atomic relaxation (one step of query generalization) and a budget multiplier $B \in \mathbb{N}^*$, the number of atomic relaxations between adjacent relevance levels. With four levels, a path spans a budget of $3B$ atomic relaxations. We formalize both below, starting from the query structure that relaxations operate on.

\textbf{Query structure.} A structured query decomposes as $q=TQ\wedge TF$. The \emph{trace-level filter} $TF$ conjoins constraints on trace attributes such as \texttt{total\_duration} and \texttt{total\_span\_count}. The \emph{trace query} $TQ$ combines aliases and relations. Each alias $a=s\wedge\left(\bigwedge_{i=1}^{k}t_i\right)$ pairs a scope $s\in\{\textsc{root},\textsc{entry},\textsc{any}\}$ with tag constraints $t_i=(\textsc{key}_i,\textsc{op}_i,\textsc{value}_i)$ comparing an attribute to a literal. The three scopes select, respectively, the root, a service entry span, or any span. $TQ$ is a disjunction of conjunctions of alias and relational literals encoding ancestor-descendant relations.\looseness-1

\textbf{Relaxations.} An \emph{atomic relaxation} is a local transformation $a$ satisfying $F(q)\subset F(a(q))$. Examples include dropping a tag, relaxing a numerical threshold, widening a scope, and weakening a relational operator. The complete catalog and its monotonicity-preserving preconditions appear in Appendix~\ref{app:relaxation_policy}.
Applying $T$ atomic relaxations yields a path $P_j=(q_j^{(0)},\ldots,q_j^{(T)})$, where $q_j^{(0)}=q$ and $F(q_j^{(t)})\subset F(q_j^{(t+1)})$. Because several actions may be admissible at each step, we sample $N$ independent paths. Each path defines four disjoint shells $S_k^{(j)}=F(q_j^{(kB)})\setminus F(q_j^{(kB-1)})$ for $k\in\{0,1,2,3\}$.
We set $F(q_j^{(-1)})=\emptyset$, making $S_0^{(j)}=F(q)$ the exact-match shell, and assign $\rel_j(q,x)=3-k$ to every $x\in S_k^{(j)}$. Thus, $B$ controls the spacing between relevance levels. For a trace occurring along multiple paths, its final relevance is $\rel(q,x)=\max_{j\in\llbracket 1,N\rrbracket}\rel_j(q,x)$.

The structured queries are drawn from Datadog's routine use of its own platform.
Iditarod-TR contains \trQueryCount{} queries and \trQrelCount{} graded query--trace pairs.
Observability engineers, blind to the relevance labels and shown only a natural-language query and two traces, judged \trHumanPairCount{} trace pairs from \trHumanQueryCount{} queries. Their preferences match the label ordering on \trHumanQrelAgreement{} of comparisons, including \trHumanAdjacentAgreement{} of adjacent-level comparisons ($\Delta\rel=1$), and pairwise inter-annotator agreement is \trHumanInterAgreement{}. The full protocol and per-dimension results appear in Appendix~\ref{app:tr_human_validation}.

\subsection{Iditarod-FD: Faulty Deployment Detection}
\label{sec:faulty-deployment}

Software deployments are a major source of production incidents \citep{ghoshHowFightProduction2022,liGandalfIntelligentEndToEnd2020}. 
Once a new service version begins receiving traffic, its effects may surface in traces or APM time series as new call paths, altered trace structures, or shifts in error rate.
Iditarod-FD therefore frames early faulty-deployment detection as a multimodal task over graph-structured traces and time series.
The post-deployment window provides a natural axis of difficulty: shorter windows expose less evidence and require efficient inference, but they enable earlier intervention.
Each Iditarod-FD instance is the deployment of a target version for a \emph{service-resource}, a $(\text{service}, \text{operation}, \text{resource})$ triplet. Versions are deployed at the service level, but their effects can be localized to an
operation or resource. Let $T_0$ denote the deployment time. Traces and aligned APM time series are collected over a pre-deployment window $[T_0-W_{\mathrm{pre}},T_0)$, with $W_{\mathrm{pre}}=1\text{h}$, and a post-deployment window $[T_0,T_0+W_{\mathrm{post}}]$.
Observations are partitioned by time and version into three cells: \emph{baseline-pre} holds previous-version observations before $T_0$, while \emph{baseline-post} and \emph{new-post} hold concurrent post-$T_0$ observations from, respectively, previous versions and the target version. Figure~\ref{fig:fd-instance} (Appendix~\ref{app:fd_details}) illustrates this construction.

Constructing ground truth requires distinguishing deployment faults from transient or unrelated changes. Rollback alone is an insufficient proxy, since not every rollback indicates a fault and some faults are fixed by a later deployment instead. Fault labels come from the platform's deployment-monitoring pipeline. A deployment is labeled faulty only when three properties are jointly observed: significant impact relative to the service-resource baseline, temporal correlation with the target-version deployment, and persistence rather than transience. Because such evidence must accumulate, the labels are finalized one to three hours after deployment. Iditarod-FD evaluates prediction of these labels from only the
first seconds or minutes of post-deployment observations.

We define four early-detection subtasks with $W_{\mathrm{post}}\in\{30\text{s},1\text{m},5\text{m},10\text{m}\}$. All four share the same instances and train/test split, differing only in the amount of post-deployment evidence. Iditarod-FD contains \fdInstanceCount{} labeled instances, \fdFaultyRate{} of which are faulty.

\section{Task Architectures and Trace Encoders}
We first present the task-specific architectures that consume fixed-length trace representations, then the encoder families that map different input views to such representations.

\subsection{Task-Specific Architectures}
\label{sec:task-architectures}
Let $x$ denote a trace and $f_\theta(x)\in\mathbb{R}^d$ its representation. Figure~\ref{fig:iditarod-overview} outlines how $f_\theta(x)$ is used across tasks: intrinsic tasks classify one trace, Trace Retrieval compares a query with a candidate trace, and Faulty Deployment combines bags of traces with APM time series. For each intrinsic task $k$, a head $g_k$ maps $f_\theta(x)$ to class logits and is trained with cross-entropy.

\textbf{Trace retrieval.} We use a two-tower dual encoder, a standard dense-retrieval architecture that lets candidate traces be indexed independently of the query \citep{thakurBEIRHeterogeneousBenchmark2021}. A language encoder $f_q$ maps the query $q_{\text{nlq}}$, while $f_\theta$ maps a candidate trace $x$. When the trace is serialized as text, both towers share the same language encoder and projection. Otherwise they are asymmetric. Projection heads $P_q$ and $P_x$ map both outputs to a common space. Cosine similarity gives the retrieval score
\begin{equation}
    s(q_{\text{nlq}},x) = \frac{P_q(f_q(q_{\text{nlq}}))^\top P_x(f_\theta(x))}
    {\lVert P_q(f_q(q_{\text{nlq}})) \rVert_2\,\lVert P_x(f_\theta(x)) \rVert_2}.
\end{equation}
We train the dual encoder with a pairwise margin-ranking loss on candidate pairs $(x^+,x^-)$ whose graded relevance labels satisfy $\rel(q_{\text{struct}},x^+)>\rel(q_{\text{struct}},x^-)$. The per-pair objective is $\max(0, m-s(q_{\text{nlq}},x^+)+s(q_{\text{nlq}},x^-))$. Further details appear in Appendix~\ref{app:tr_details}.

\textbf{Faulty deployment.} 
We introduce a three-cell multimodal framework over the baseline-pre, baseline-post, and new-post cells of Section~\ref{sec:faulty-deployment}.
Its historical and concurrent references help distinguish version-specific changes from temporal shifts affecting both versions.
As detailed in Figure~\ref{fig:fd-architecture} (Appendix~\ref{app:fd_details}), a trace branch operates on bags of traces and a time-series branch on the APM time series. Their outputs $h_T$ and $h_{\mathrm{TS}}$ are concatenated and passed to a binary classification head. For the trace branch, let $\mathcal{C}=\{\text{baseline-pre},\text{baseline-post},\text{new-post}\}$ and $\mathcal{X}_c=\{x_{c,n}\}_{n=1}^{N_c}$ denote the bag of $N_c$ traces in cell $c\in\mathcal{C}$. A shared encoder and per-trace projection independently map every trace to $z_{c,n}=P_x(f_\theta(x_{c,n}))\in\mathbb{R}^p$.
The trace branch has two replaceable aggregation stages: a \emph{set pool} summarizes each cell's unordered bag, and a \emph{cross-cell aggregator} combines the summaries.
Because a fault may affect only a subset of requests, in which case its signal can be concentrated in the tails of the trace-embedding distribution, our default choice for these two stages, \emph{tail-exceedance}, uses order statistics to compare each post-deployment cell with a two-sided baseline-pre reference.
For coordinate $j$, let $\ell_j$ and $u_j$ denote the empirical quantiles of the baseline-pre embeddings at levels $\alpha_\ell$ and $\alpha_u$, respectively.
For each post-deployment cell $c\in\{\text{new-post},\text{baseline-post}\}$, tail-exceedance computes the average of the lower- and upper-tail exceedance rates,
\begin{equation}
    r_{c,j}=\frac{1}{2N_c}\sum_{n=1}^{N_c}
    \left(\mathbbm{1}[z_{c,n,j}<\ell_j]+\mathbbm{1}[z_{c,n,j}>u_j]\right).
\end{equation}
Both tails receive equal weight because the orientation of a learned embedding coordinate is arbitrary. Writing $r_c=(r_{c,1},\ldots,r_{c,p})$, the trace block is $h_T=[r_{\text{new-post}}\,\Vert\,r_{\text{baseline-post}}]$. 
Further details on the classifier architecture and training procedure
appear in Appendix~\ref{app:fd_details}.

\subsection{Trace Encoder Families}
\label{sec:trace-encoder-families}
Our evaluation covers three views of a trace: serialized text, call-path collections, and graphs. Preprocessing, parameter counts, and configuration details appear in Appendix~\ref{app:encoder_details}.
In addition to the encoders specified below, on the faulty deployment task we also evaluate a novel {\em handcrafted} representation, which is a parameter-free 25-dimensional trace vector with features summarizing span-depth and parent-span-type distributions (cf. Appendix~\ref{app:fd_details} for details).

\textbf{Text.} We serialize traces as JSON lists for MiniLM \citep{wangMINILMDeepSelfattention2020,reimersSentenceBERTSentenceEmbeddings2019}, EmbeddingGemma-300M (Gemma 3) \citep{embedding_gemma_2025}, and Qwen3-Embedding-4B \citep{zhangQwen3EmbeddingAdvancing2025}. The pretrained encoders remain frozen during task-specific training, testing whether text embeddings recover useful trace properties without explicit graph inductive bias.

\textbf{Call-path collections.} Two established trace-analysis baselines summarize call paths. The Service Trace Vector (STV) indexes observed call paths and associates each coordinate with latency information \citep{liuUnsupervisedDetectionMicroservice2020}. The Service Critical Path Vector (SCPV) retains call paths traversed by critical-path spans, weighted by exclusive execution time \citep{zhangCRISPCriticalPath2022}.

\textbf{Graph.} We study three levels of access to the trace graph, ranging from no edges to general graph connectivity and DAG structure. This comparison tests the value of increasingly specific structural priors across tasks \citep{bechler-speicherPositionGraphLearning2025a}. \hugo{\hugo{Task-trained} graph and set encoders use 32-dimensional lookup embeddings for service, operation, and resource names, trained jointly with the encoder.} Deep Sets and Set Transformer ignore parent--child edges and process each trace as an unordered span set \citep{zaheerDeepSets2017,leeSetTransformerFramework2019}. Deep Sets pools independently transformed spans, while Set Transformer models interactions within the set through attention.
General graph encoders receive the trace as a graph with explicit span connectivity. They include the message-passing models GCN, GATv2, and GIN \citep{gilmerNeuralMessagePassing2017,kipfSemiSupervisedClassificationGraph2017a, brodyHowAttentiveAre2021,xu*HowPowerfulAre2018}, and the Graph Transformers GT, Graphormer, and SAN \citep{dwivediGeneralizationTransformerNetworks2021, yingTransformersReallyPerform2021,kreuzerRethinkingGraphTransformers2021a}. \hugo{We also evaluate four pretrained graph foundation models (GFMs): GCC \citep{qiuGCCGraphContrastive2020}, OpenGraph \citep{xiaOpenGraphOpenGraph2024}, GFT \citep{wangGFTGraphFoundation2024}, and AnyGraph \citep{xiaAnyGraphGraphFoundation2026}. Their encoders remain frozen while task-specific heads are trained.} Finally, because a trace is a rooted tree and therefore a DAG \citep{sigelmanDapperLargeScaleDistributeda,liEnjoyYourObservability2022}, DAGNN, PACE, and DAGformer provide the strongest structural prior by exploiting partial order, reachability, or depth \citep{thostDirectedAcyclicGraph2020,dongPACEParallelizableComputation2022, luoTransformersDirectedAcyclic2023}.

\section{Experiments}
We compare the \hugo{20} trace encoders across Iditarod's four tasks using task-specific training runs and a common trace-vector interface (Figure~\ref{fig:iditarod-overview}). Within each task, we vary the encoder while retaining the surrounding task architecture.
All experiments use five seeds. Complete TR, FD, and intrinsic results appear in Appendices~\ref{app:tr_extended_results}, \ref{app:fd_extended_results}, and~\ref{app:intrinsic_extended_results}, respectively, and implementation details in Appendix~\ref{app:encoder_details}.
\hugo{Statistical comparisons use two-sided paired $t$-tests across the 5 seeds on fixed test sets, with significance level $\alpha=.05$. Full pairwise comparisons appear in Appendices~\ref{app:tr_stats}, \ref{app:fd_stats}, and~\ref{app:intrinsic_stats}.}

Table~\ref{tab:overall-leaderboard} summarizes performance through task-level ranks. Ranks are computed from the mean primary metric across seeds and exclude task-specific baselines. For each intrinsic task, an encoder is trained separately on the Datadog and Uber corpora and evaluated on both, giving four train--test source pairs. LB and EP each average ranks across these pairs. TR averages MAP@10 ranks across the three taxonomies, while FD averages AUPRC ranks across the four post-deployment windows.
Intrinsic and extrinsic ranks average their respective tasks, and the last ``Overall'' column averages these two aggregates.
\begin{table}[!t]
    \centering
    \caption{Overall benchmark leaderboard. Ranks among the \hugo{20} trace encoders, lower is better.\newline
    \textbf{bold} = best, \underline{underline} = second-best.}
    \label{tab:overall-leaderboard}
\footnotesize
    \setlength{\tabcolsep}{3.5pt}
    \renewcommand{\arraystretch}{0.96}
    \begin{tabular}{@{}c@{\hspace{3pt}}clcccc@{\hspace{8pt}}ccc@{}}
        \toprule
        & & & \multicolumn{4}{c}{Task rank} & \multicolumn{3}{c}{Aggregate rank} \\
        \cmidrule(lr){4-7} \cmidrule(lr){8-10}
        & Input formats & Encoder
        & \shortstack{LB\\{\scriptsize AUPRC}}
        & \shortstack{EP\\{\scriptsize Macro AUPRC}}
        & \shortstack{TR\\{\scriptsize MAP@10}}
        & \shortstack{FD\\{\scriptsize AUPRC}}
        & \shortstack{Intrinsic\\{\scriptsize Avg. rank}}
        & \shortstack{Extrinsic\\{\scriptsize Avg. rank}}
        & \shortstack{Overall\\{\scriptsize Avg. rank}} \\
        \midrule
\multirow{7}{*}[-1pt]{\rotatebox[origin=c]{90}{\hugobis{\textit{Pretrained}}}} & \multirow{3}{*}{\textcolor{\lmcolor}{Text}} & \textcolor{\lmcolor}{\rule{0.8mm}{1.8ex}}\,Qwen3-4B & \hugo{7.25} & 6.25 & \hugo{\underline{4.67}} & \hugo{11.50} & \hugo{6.75} & \hugo{8.08} & \hugo{\underline{7.42}} \\
 &  & \textcolor{\lmcolor}{\rule{0.8mm}{1.8ex}}\,Gemma 3 & \hugo{15.75} & \hugo{10.75} & \hugo{7.33} & \hugo{9.25} & \hugo{13.25} & \hugo{8.29} & \hugo{10.77} \\
 &  & \textcolor{\lmcolor}{\rule{0.8mm}{1.8ex}}\,MiniLM & \hugo{9.75} & \hugo{14.25} & \hugo{15.33} & \hugo{9.50} & \hugo{12.00} & \hugo{12.42} & \hugo{12.21} \\
\addlinespace[2pt]
 & \multirow{4}{*}{\textcolor{\generalgraphcolor}{Graph}} & \textcolor{\generalgraphcolor}{\rule{0.8mm}{1.8ex}}\,\hugo{GFT} & \hugo{10.25} & \hugo{11.75} & \hugo{8.33} & \hugo{11.25} & \hugo{11.00} & \hugo{9.79} & \hugo{10.40} \\
 &  & \textcolor{\generalgraphcolor}{\rule{0.8mm}{1.8ex}}\,\hugo{GCC} & \hugo{14.50} & \hugo{14.75} & \hugo{12.00} & \hugo{4.00} & \hugo{14.62} & \hugo{8.00} & \hugo{11.31} \\
 &  & \textcolor{\generalgraphcolor}{\rule{0.8mm}{1.8ex}}\,\hugo{OpenGraph} & \hugo{10.00} & \hugo{17.75} & \hugo{18.00} & \hugo{\underline{2.50}} & \hugo{13.88} & \hugo{10.25} & \hugo{12.06} \\
 &  & \textcolor{\generalgraphcolor}{\rule{0.8mm}{1.8ex}}\,\hugo{AnyGraph} & \hugo{10.25} & \hugo{15.50} & \hugo{14.67} & \hugo{5.25} & \hugo{12.88} & \hugo{9.96} & \hugo{11.42} \\
\midrule
\multirow{13}{*}[-3pt]{\rotatebox[origin=c]{90}{\hugobis{\textit{Not pretrained}}}} & \multirow{2}{*}{\textcolor{\callpathcolor}{Call-path}} & \textcolor{\callpathcolor}{\rule{0.8mm}{1.8ex}}\,SCPV & \hugo{14.25} & \hugo{19.38} & \hugo{12.33} & \hugo{12.25} & \hugo{16.81} & \hugo{12.29} & \hugo{14.55} \\
 &  & \textcolor{\callpathcolor}{\rule{0.8mm}{1.8ex}}\,STV & \hugo{14.25} & \hugo{19.62} & \hugo{12.00} & \hugo{12.50} & \hugo{16.94} & \hugo{12.25} & \hugo{14.59} \\
\addlinespace[2pt]
 & \multirow{2}{*}{\textcolor{\setbasedcolor}{Set}} & \textcolor{\setbasedcolor}{\rule{0.8mm}{1.8ex}}\,Deep Sets & \hugo{9.75} & \hugo{9.25} & \hugo{7.00} & \hugo{8.25} & \hugo{9.50} & \hugo{\underline{7.62}} & \hugo{8.56} \\
 &  & \textcolor{\setbasedcolor}{\rule{0.8mm}{1.8ex}}\,Set Transformer & \hugo{11.75} & \hugo{10.00} & \hugo{6.00} & \hugo{5.25} & \hugo{10.88} & \hugo{\textbf{5.62}} & \hugo{8.25} \\
\addlinespace[2pt]
 & \multirow{6}{*}{\textcolor{\generalgraphcolor}{Graph}} & \textcolor{\mpnncolor}{\rule{0.8mm}{1.8ex}}\,GIN & \hugo{8.50} & \hugo{10.00} & \hugo{6.67} & \hugo{8.75} & \hugo{9.25} & \hugo{7.71} & \hugo{8.48} \\
 &  & \textcolor{\mpnncolor}{\rule{0.8mm}{1.8ex}}\,GCN & \hugo{13.00} & 7.50 & \hugo{6.00} & \hugo{16.75} & \hugo{10.25} & \hugo{11.38} & \hugo{10.81} \\
 &  & \textcolor{\mpnncolor}{\rule{0.8mm}{1.8ex}}\,GATv2 & \hugo{13.75} & 4.25 & \hugo{12.33} & \hugo{15.50} & \hugo{9.00} & \hugo{13.92} & \hugo{11.46} \\
 &  & \textcolor{\graphtransformercolor}{\rule{0.8mm}{1.8ex}}\,Graphormer & \hugo{\underline{3.75}} & 5.25 & \hugo{8.00} & \hugo{18.50} & \hugo{4.50} & \hugo{13.25} & \hugo{8.88} \\
 &  & \textcolor{\graphtransformercolor}{\rule{0.8mm}{1.8ex}}\,SAN & \hugo{11.50} & \hugo{13.00} & \hugo{16.33} & \hugo{18.25} & \hugo{12.25} & \hugo{17.29} & \hugo{14.77} \\
 &  & \textcolor{\graphtransformercolor}{\rule{0.8mm}{1.8ex}}\,GT & \hugo{17.00} & \hugo{12.50} & \hugo{16.00} & \hugo{\textbf{1.75}} & \hugo{14.75} & \hugo{8.88} & \hugo{11.81} \\
\addlinespace[2pt]
 & \multirow{3}{*}{\textcolor{\dagcolor}{DAG}} & \textcolor{\dagcolor}{\rule{0.8mm}{1.8ex}}\,DAGNN & \hugo{4.00} & \textbf{1.00} & \hugo{\textbf{2.00}} & \hugo{14.00} & \hugo{\textbf{2.50}} & \hugo{8.00} & \hugo{\textbf{5.25}} \\
 &  & \textcolor{\dagcolor}{\rule{0.8mm}{1.8ex}}\,PACE & \hugo{7.25} & \underline{2.25} & \hugo{6.33} & \hugo{16.75} & \hugo{4.75} & \hugo{11.54} & \hugo{8.15} \\
 &  & \textcolor{\dagcolor}{\rule{0.8mm}{1.8ex}}\,DAGformer & \hugo{\textbf{3.50}} & 5.00 & \hugo{18.67} & \hugo{8.25} & \hugo{\underline{4.25}} & \hugo{13.46} & \hugo{8.85} \\
\bottomrule
\end{tabular}
\end{table}

\begin{figure}[!t]
    \centering
    \includegraphics[width=0.95\linewidth]{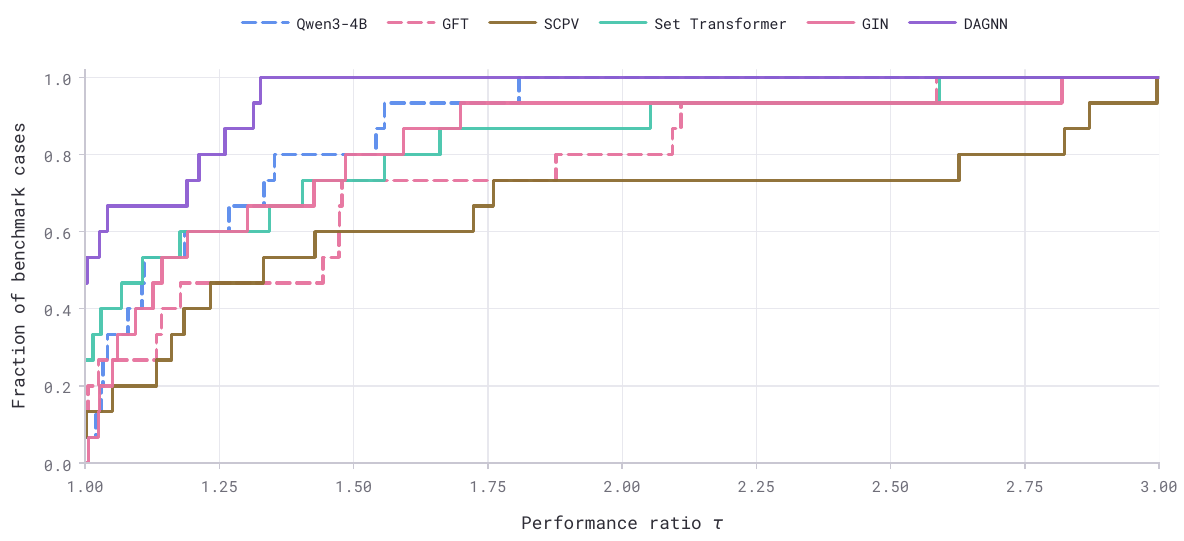}
    \caption{\hugo{\textbf{Iditarod performance profile.} Fraction of the 15 benchmark cases for which each \hugobis{representative} lies within a factor $\tau$ of the best displayed score. At $\tau=1.25$, this means at least $80\%$ of the best score. Higher and further left is better. Representatives minimize overall average rank \hugobis{within each group} in Table~\ref{tab:overall-leaderboard}. \hugobis{Dashed lines denote pretrained encoders.} Details appear in Appendix~\ref{app:performance-profile}.}}
    \label{fig:performance-profile}
\end{figure}

DAGNN ranks first overall and Qwen3-4B second\hugobis{, leading among pretrained encoders}, but no encoder family dominates every task. \hugo{Different DAG-aware encoders rank first on LB, EP, and TR, although they can be inconsistent, e.g. DAGformer performs best on LB but does catastrophically poorly on TR. Meanwhile, GT leads FD and OpenGraph ranks second, but no encoder is especially effective compared to handcrafted features. In Figure~\ref{fig:performance-profile}, we complement these ranks with performance profiles~\citep{dolanBenchmarkingOptimizationSoftware2002} for top-performing representatives from each group.
The plot shows that DAGNN reaches at least $80\%$ of the best displayed score on 12 of 15 cases, making it the strongest profile among these representatives.}

\subsection{Intrinsic Tasks}
\label{sec:intrinsic-results}

\begin{figure}[!t]
    \centering
    \includegraphics[width=0.9\linewidth]{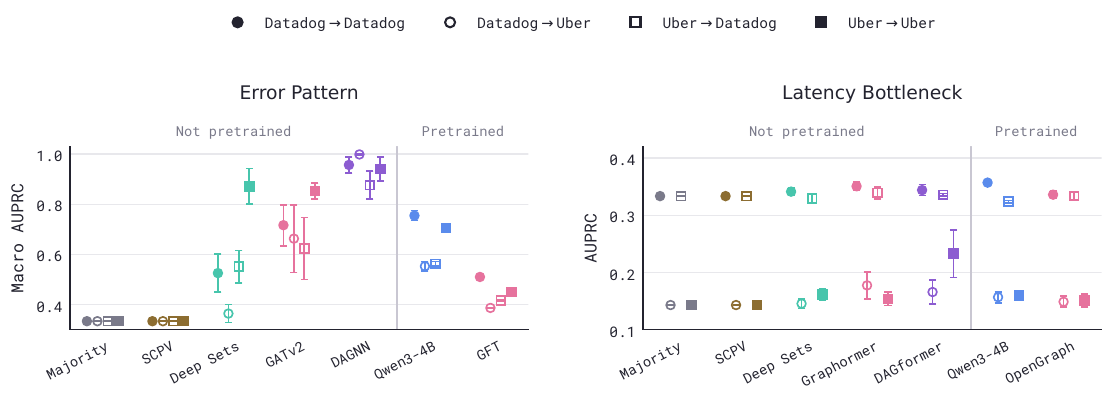}\vspace{-10pt}
    \caption{\textbf{Intrinsic-task results across trace sources.} Each panel compares Majority with the best encoder in each group. Points and error bars give mean Macro AUPRC (EP) and AUPRC (LB) $\pm$ sample standard deviation over five seeds. Colors correspond to input formats~(cf. Table~\ref{tab:overall-leaderboard}).}
    \label{fig:intrinsic-source-results}
\end{figure}

Evaluations are in-source when training and test traces come from the same corpus, and cross-source otherwise. Figure~\ref{fig:intrinsic-source-results} compares the leading encoder from each \hugobis{group} across the four source pairs.
For EP, DAGNN ranks first on every source pair\hugo{, significantly outperforming GATv2 on all 4 ($p<.021$) and Deep Sets on 3 of 4 ($p<.003$, versus $p=.179$ on Uber$\to$Uber). PACE ranks second overall.} Both are DAG-aware and outperform every set-based and general graph encoder on all four source pairs. EP labels depend on whether error spans form a contiguous parent--child chain. DAGNN's topologically ordered message propagation directly follows this partial order, making its inductive bias particularly well aligned with the task. Their consistent advantage over encoders with less specific structural access suggests that DAG-specific inductive bias may benefit EP. LB, although also structural, additionally requires identifying the critical path and comparing exclusive durations globally, for which the advantage of DAG-aware propagation is less direct.
LB instead reveals a gap between in-source performance and cross-source generalization. DAGNN leads both in-source settings\hugo{, significantly improving over the class-prior baseline on Datadog ($p=.0245$) and Uber ($p<.001$). Graphormer leads cross-source, but its gains over the class-prior baselines are only $+0.006$ AUPRC on Uber$\to$Datadog ($p=.280$) and $+0.034$ on Datadog$\to$Uber ($p=.0325$).}

\subsection{Trace Retrieval Across Query Taxonomies}
\label{sec:tr-results}

\begin{figure}[!t]
    \centering
    \includegraphics[width=0.9\linewidth]{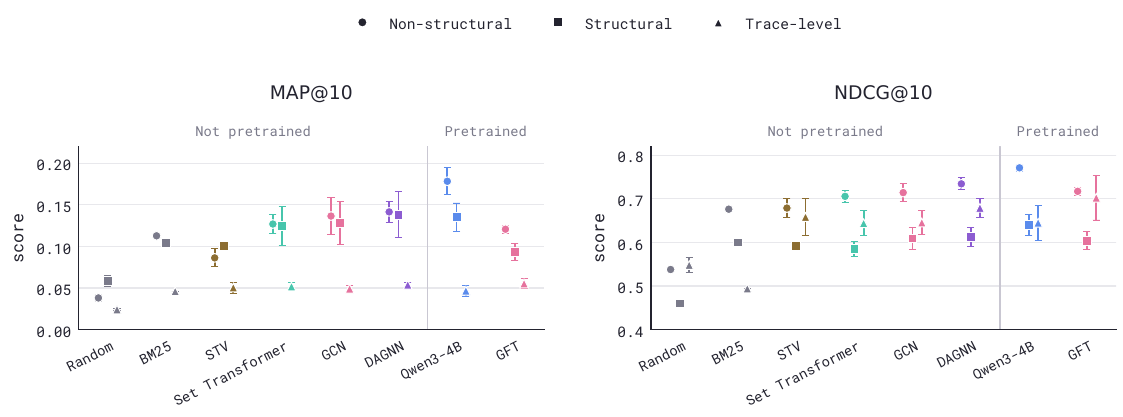}\vspace{-10pt}
    \caption{\textbf{Trace Retrieval across query taxonomies ($B=1$).} Points and error bars report mean $\pm$ sample standard deviation over five seeds. Each \hugobis{group} uses the encoder with the lowest average MAP@10 rank across taxonomies in both panels. Colors correspond to input formats~(cf.  Table~\ref{tab:overall-leaderboard}).}
    \label{fig:tr-taxonomy-results}
    \vspace{-8pt}
\end{figure}

We include two task-specific baselines: Random assigns independent uniform scores to candidate query--trace pairs, while BM25 \citep{robertsonOkapiTREC31994, robertsonProbabilisticRelevanceFramework2009} is a standard lexical IR baseline that remains competitive across heterogeneous datasets \citep{thakurBEIRHeterogeneousBenchmark2021}. Figure~\ref{fig:tr-taxonomy-results} compares the strongest encoder in each \hugobis{group}. Performance varies by taxonomy.
Language encoders lead on non-structural queries: Gemma 3 reaches $0.181$ MAP@10 (Appendix~\ref{app:tr_extended_results})\hugo{, while Qwen3-4B outperforms DAGNN ($0.178$ vs. $0.141$, $p=.0145$), with BM25 at $0.113$.} On structural queries, DAGNN leads at $0.138$, followed by Qwen3-4B at $0.135$\hugo{, with no significant difference ($p=.856$).} \hugo{GCN} and Set Transformer also exceed BM25, but STV does not. Trace-level MAP@10 is lower\hugo{: there GFT leads at $0.055$, without significantly differing from DAGNN ($0.054$, $p=.698$), which itself significantly outperforms Qwen3-4B ($p=.0352$).} NDCG@10 gives a related but not identical pattern, with Qwen3-4B leading on non-structural and structural queries and \hugo{GFT} on trace-level ones.
\hugo{For $B=1$, the strongest encoders reach only $26.9\%$ to \hugo{$39.5\%$} of the exact-match oracle MAP@10 across taxonomies, leaving substantial headroom (Appendix~\ref{app:tr_extended_results}).}

\subsection{Faulty Deployment Across Observation Windows}
\label{sec:fd-results}

\begin{figure}[!t]
    \centering
    \begin{minipage}{0.63\linewidth}
            \centering
            \includegraphics[width=\linewidth]{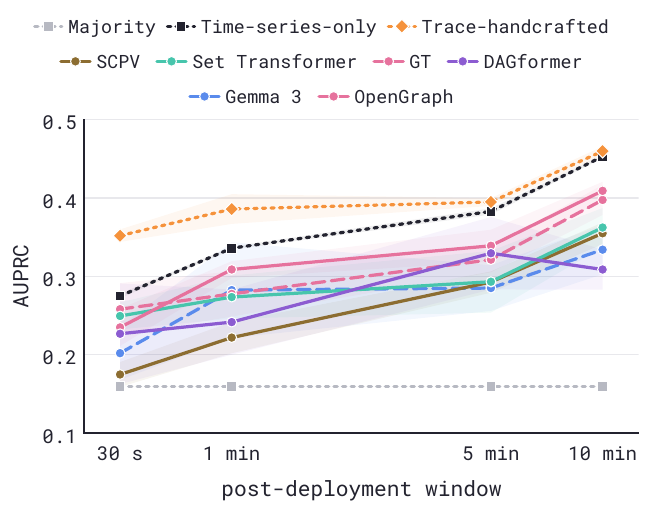}
    \end{minipage}\hfill
    \begin{minipage}{0.35\linewidth}
            \renewcommand{\arraystretch}{0.9}
\renewcommand{\fdscore}[2]{\makebox[6em][c]{$#1 \pm #2$}}
\renewcommand{\fdbest}[2]{\makebox[6em][c]{\scalebox{0.914}[1]{$\mathbf{#1 \pm #2}$}}}
\renewcommand{\fdsecond}[2]{\makebox[6em][c]{$\underline{#1 \pm #2}$}}
\resizebox{\linewidth}{!}{%
\begin{tabular}{@{}c@{\hspace{3pt}}lccc@{}}
\toprule
& Aggregation & Tail & Mean & Attn. \\
\midrule
& Time-series-only & \underline{0.36} & \textbf{0.36} & \textbf{0.36} \\
& \textcolor{\handcraftedcolor}{\rule{0.8mm}{1.8ex}}\,Trace-handcrafted & \textbf{0.40} & 0.32 & 0.25 \\
\midrule
\multirow{7}{*}[-.5pt]{\rotatebox[origin=c]{90}{\hugobis{\textit{Pretrained}}}} & \textcolor{\lmcolor}{\rule{0.8mm}{1.8ex}}\,Qwen3-4B & 0.26 & 0.28 & \underline{0.32} \\
& \textcolor{\lmcolor}{\rule{0.8mm}{1.8ex}}\,Gemma 3 & 0.28 & 0.26 & 0.31 \\
& \textcolor{\lmcolor}{\rule{0.8mm}{1.8ex}}\,MiniLM & 0.27 & 0.19 & 0.31 \\
\addlinespace[1pt]
& \textcolor{\generalgraphcolor}{\rule{0.8mm}{1.8ex}}\,\hugo{GFT} & \hugo{0.27} & \hugo{0.29} & \hugo{0.27} \\
& \textcolor{\generalgraphcolor}{\rule{0.8mm}{1.8ex}}\,\hugo{GCC} & \hugo{0.30} & \hugo{0.27} & \hugo{0.26} \\
& \textcolor{\generalgraphcolor}{\rule{0.8mm}{1.8ex}}\,\hugo{OpenGraph} & \hugo{0.31} & \hugo{0.29} & \hugo{0.30} \\
& \textcolor{\generalgraphcolor}{\rule{0.8mm}{1.8ex}}\,\hugo{AnyGraph} & \hugo{0.30} & \hugo{0.31} & \hugo{0.26} \\
\addlinespace[1pt]
\midrule
\multirow{13}{*}[-1.5pt]{\rotatebox[origin=c]{90}{\hugobis{\textit{Not pretrained}}}} & \textcolor{\callpathcolor}{\rule{0.8mm}{1.8ex}}\,SCPV & 0.26 & 0.16 & 0.18 \\
& \textcolor{\callpathcolor}{\rule{0.8mm}{1.8ex}}\,STV & 0.26 & 0.16 & 0.17 \\
\addlinespace[1pt]
& \textcolor{\setbasedcolor}{\rule{0.8mm}{1.8ex}}\,Deep Sets & 0.28 & 0.33 & 0.31 \\
& \textcolor{\setbasedcolor}{\rule{0.8mm}{1.8ex}}\,Set Transformer & 0.30 & \underline{0.35} & 0.31 \\
\addlinespace[1pt]
& \textcolor{\mpnncolor}{\rule{0.8mm}{1.8ex}}\,GIN & 0.28 & 0.30 & 0.30 \\
& \textcolor{\mpnncolor}{\rule{0.8mm}{1.8ex}}\,GCN & 0.22 & 0.26 & 0.23 \\
& \textcolor{\mpnncolor}{\rule{0.8mm}{1.8ex}}\,GATv2 & 0.23 & 0.27 & 0.26 \\
& \textcolor{\graphtransformercolor}{\rule{0.8mm}{1.8ex}}\,Graphormer & 0.18 & 0.16 & 0.19 \\
& \textcolor{\graphtransformercolor}{\rule{0.8mm}{1.8ex}}\,SAN & 0.18 & 0.20 & 0.20 \\
& \textcolor{\graphtransformercolor}{\rule{0.8mm}{1.8ex}}\,GT & 0.32 & 0.22 & 0.21 \\
\addlinespace[1pt]
& \textcolor{\dagcolor}{\rule{0.8mm}{1.8ex}}\,DAGNN & 0.24 & 0.26 & 0.26 \\
& \textcolor{\dagcolor}{\rule{0.8mm}{1.8ex}}\,PACE & 0.22 & 0.19 & 0.18 \\
& \textcolor{\dagcolor}{\rule{0.8mm}{1.8ex}}\,DAGformer & 0.28 & 0.21 & 0.29 \\
\addlinespace[1pt]
\bottomrule
\end{tabular}%
}

    \end{minipage}
    \vspace{-5pt}
    \caption{\label{fig:fd-main-results}
        \hugo{\textbf{FD results.} Left: the highest-mean-AUPRC encoder per \hugobis{group} and three baselines: Majority, Time-series-only (the time-series branch of Section~\ref{sec:task-architectures}), and Trace-handcrafted (the 25-dimensional encoder of Section~\ref{sec:trace-encoder-families} and Appendix~\ref{app:fd_details}). \hugobis{Dashed lines denote pretrained encoders, solid lines those without pretraining, and dotted lines baselines.} Right: window-averaged AUPRC with tail-exceedance, mean-pooling, and learned attention. Colors correspond to input formats (Table~\ref{tab:overall-leaderboard}). Detailed results and standard deviations appear in Appendix~\ref{app:fd_extended_results}.}\looseness-1
        }
    \vspace{-12pt}
\end{figure}

In Figure~\ref{fig:fd-main-results}~(left) we evaluate \hugobis{representatives of the six groups} on faulty deployment, combining the embeddings with time-series in the manner described in Section~\ref{sec:task-architectures}.
\hugo{With default aggregation, all \hugo{20} encoders significantly underperform Time-series-only on the 4-window mean ($p<.003$).}
\hugo{In contrast,} the handcrafted trace representation described in Section~\ref{sec:trace-encoder-families}\hugo{, combined with} the tail-exceedance aggregation from Section~\ref{sec:task-architectures}\hugo{, improves} over the time-series baseline at every horizon, with the largest gain on the most difficult (short-horizon) tasks: $+0.077$ AUPRC at 30 seconds \hugo{($p<.001$)} compared with $+0.007$ at 10 minutes \hugo{($p=.075$), with significant gains also at 1 min and 5 min ($p<.004$). It also significantly outperforms all \hugo{20} encoders at every horizon \hugo{($p<.032$)} and on the 4-window mean ($p<.001$).}
Our finding is thus that traces do contain useful information for the FD task, but modern graph-based encoders do not seem to successfully extract it.
To verify that this result is not due to the aggregation method, we evaluate three different pooling approaches for all the encoder varieties, with the results in the table in Figure~\ref{fig:fd-main-results}~(right) comparing
tail-exceedance with mean-pooling and learned attention (for the latter two we subtract the baseline-pre from each post-deployment summary and concatenate the difference). Aggregation choice does affect the learned encoders, with language encoders performing best under learned attention and both set-based encoders best under mean-pooling, but only the handcrafted approach with tail-exceedance pooling surpasses time-series-only among all evaluated encoder-aggregation pairs.\looseness-1

\textbf{Cost concerns and frontier LLMs.}
An important consideration with any trace representation is cost, and this is especially true for faulty deployment, where an assessment must be generated quickly from just-generated trace information.
As shown in Table~\ref{tab:encoder-inference-latency}, while the call-path and graph encoders are reasonably efficient, the language encoders can take as long as five minutes, precluding usefulness on short-time-horizon FD.
Note that a similar issue arises for frontier LLMs, which can also be in-principle applied to FD.
While our benchmark's focus is trace {\em representation}, we do evaluate Claude Opus~5 and GPT-5.6~Sol (both in-context and via an agent harness) on the FD tasks, with results in Appendix~\ref{app:fd_frontier_llms}.
We find that both models do better than the learned embeddings but worse than our handcrafted representation, and that their main strength seems to be in their better use of the time-series modality:
when given traces alone, they perform poorly.
Furthermore, their latency is between 12 and 73 seconds on average, limiting their practical utility in this time-sensitive application.\looseness-1

\section{Conclusion}
Iditarod makes trace representation quality measurable through four tasks that examine both individual executions and operational workflows on real-world data.
Our evaluation identifies complementary strengths in DAG-aware and language encoders, alongside open challenges in cross-source latency-bottleneck and deployment-level prediction. For the latter, only the handcrafted representation improves on using time-series alone, revealing useful trace signal that none of the \hugo{twenty} cross-task encoders recovers under the evaluated aggregation schemes.
Together, these findings give future pretrained trace encoders concrete targets: preserve execution properties across sources and make them useful across operational tasks. Iditarod supports the development of such encoders, while offering a real-world benchmark of temporally attributed trees for graph foundation model research.\looseness-1

\appendix
\raggedbottom

\newpage
\section{Shared Data Details \& Release Protocol}\label{app:release_protocol}
\subsection{Data Schema}

Iditarod uses the shared span schema in Table~\ref{tab:released-span-schema} across its four tasks.
Task-specific releases pair these trace records with the queries, labels, or time series required by each task.

\begin{table}[H]
    \centering
    \small
    \setlength{\tabcolsep}{4pt}
    \caption{Released span schema. All denotes fields shared by the four tasks.}
    \label{tab:released-span-schema}
    \begin{tabularx}{\linewidth}{l c X}
        \toprule
        Field & Task & Definition \\
        \midrule
        \texttt{trace\_id} & All & Identifier shared by all spans in one trace. \\
        \texttt{span\_id} & All & Identifier of the span. \\
        \texttt{parent\_id} & All & Identifier of the parent span, or \texttt{0} for the root. \\
        \texttt{start\_time} & All & Span start time in nanoseconds. \\
        \texttt{duration} & All & Span duration in nanoseconds. \\
        \texttt{service} & All & Service that emitted the span. \\
        \texttt{operation\_name} & All & Instrumented operation represented by the span. \\
        \texttt{resource\_name} & All & Resource or action handled by the operation. \\
        \texttt{status} & All & Execution outcome of the span. \\
        \texttt{span\_kind} & All & Role of the span in a distributed call. \\
        \texttt{type} & All & Broad workload category reported by the tracer. \\
        \texttt{language} & All & Runtime language reported by the tracer. \\
        \texttt{version} & FD & Version of the service that emitted the span. \\
        \texttt{instance\_id} & FD & Deployment-instance key joining traces, labels, and time series. \\
        \bottomrule
    \end{tabularx}
\end{table}

Table~\ref{tab:released-categorical-vocabularies} reports the observed categorical vocabularies.
Status is retained unchanged. Span kind, type, and language are replaced with opaque tokens under the anonymization procedure in Appendix~\ref{app:anonymization}, without disclosing their correspondence to the original values.

\begin{table}[H]
    \centering
    \small
    \setlength{\tabcolsep}{4pt}
    \caption{Categorical vocabularies observed before anonymization.}
    \label{tab:released-categorical-vocabularies}
    \begin{tabularx}{\linewidth}{l X}
        \toprule
        Field & Observed values \\
        \midrule
        \texttt{status} & \texttt{ok}, \texttt{error} \\
        \texttt{span\_kind} & \texttt{client}, \texttt{consumer}, \texttt{internal}, \texttt{producer}, \texttt{server} \\
        \texttt{type} & \texttt{android}, \texttt{auth}, \texttt{benchmark}, \texttt{browser}, \texttt{cache}, \texttt{cassandra}, \texttt{cli}, \texttt{cuda}, \texttt{custom}, \texttt{db}, \texttt{elasticsearch}, \texttt{gpu}, \texttt{grpc}, \texttt{http}, \texttt{ios}, \texttt{llm}, \texttt{mongodb}, \texttt{python}, \texttt{queue}, \texttt{redis}, \texttt{rpc}, \texttt{spark}, \texttt{sql}, \texttt{sublayer}, \texttt{synthetic}, \texttt{system}, \texttt{template}, \texttt{web}, \texttt{websocket}, \texttt{worker} \\
        \texttt{language} & \texttt{C++}, \texttt{CPython}, \texttt{dotnet}, \texttt{go}, \texttt{java}, \texttt{javascript}, \texttt{jvm}, \texttt{node}, \texttt{php}, \texttt{python}, \texttt{ruby}, \texttt{rust} \\
        \bottomrule
    \end{tabularx}
\end{table}

\paragraph{Trace Retrieval artifacts.}
The query table contains \texttt{query\_id}, the natural-language query \texttt{nlq}, and its \texttt{taxonomy}.
For each released budget $B\in\{1,3\}$, train and test qrels contain \texttt{query\_id}, \texttt{trace\_id}, and an integer \texttt{relevance}\,$\in\{0,1,2,3\}$, where larger values indicate greater relevance.

\paragraph{Faulty Deployment artifacts.}
Each observation horizon contains label, trace, and time-series tables joined by \texttt{instance\_id}.
The label table contains the service, operation, and resource triplet, \texttt{target\_version}, deployment time \texttt{t0}, and the binary \texttt{label}.
The time-series table provides aligned hit, error, and 50th, 95th, and 99th latency-percentile series for the incumbent and target versions.

\paragraph{Intrinsic-task artifacts.}
LB and EP each provide source-specific trace tables and train/test label tables for the Datadog and Uber corpora. Both use the shared span schema together with their task-specific labels.

\subsection{Anonymization}
\label{app:anonymization}

The Uber corpus is provided in anonymized form \citep{leeTaleErrorsMicroservices2024}.
Traces from Datadog follow a similar de-identification policy across all four tasks.
The fields \texttt{service}, \texttt{resource\_name}, \texttt{operation\_name}, \texttt{version}, \texttt{span\_kind}, \texttt{type}, and \texttt{language} are replaced by field-specific opaque tokens such as \texttt{Service17}.
Trace and span identifiers are pseudonymized consistently so that trace membership and parent-child links remain recoverable from the released fields.

For TR and the intrinsic tasks, span start times are expressed relative to the first span of each trace.
For FD, a single global offset is subtracted from every deployment, span, and time-series timestamp in the dataset.
This removes absolute calendar time while preserving time differences and the global temporal ordering of all FD observations.
Durations, relative ordering, and span status are retained, while direct identifiers and absolute timestamps are not released.

Structured trace queries are transformed with the same categorical maps before NLQ generation and release.
Their values therefore remain aligned with the pseudonymized TR corpus.

\subsection{Global Statistics}
Table~\ref{tab:global-dataset-statistics} separates the Datadog corpus from the Uber trace corpus \citep{leeTaleErrorsMicroservices2024}. Trace and span counts are deduplicated across tasks by \texttt{trace\_id} and $(\texttt{trace\_id},\texttt{span\_id})$, respectively. Service identifiers are deduplicated within each source and treated as source-specific when the two corpora are combined.

\begin{table}[H]
    \centering
    \small
    \setlength{\tabcolsep}{5pt}
    \caption{Global graph statistics for the four-task benchmark. Counts are deduplicated across tasks within each source corpus.}
    \label{tab:global-dataset-statistics}
    \begin{tabular}{lrrrr}
        \toprule
        Corpus & \#Traces & \#Spans & \#Edges & \#Services \\
        \midrule
        \iditarodCorpusName{} & \iditarodReleasedTraceCount & \iditarodReleasedNodeCount & \iditarodReleasedEdgeCount & \iditarodReleasedServiceCount \\
        Uber corpus & \iditarodPublicTraceCount & \iditarodPublicNodeCount & \iditarodPublicEdgeCount & \iditarodPublicServiceCount \\
        \midrule
        Full benchmark & \iditarodBenchmarkTraceCount & \iditarodBenchmarkNodeCount & \iditarodBenchmarkEdgeCount & \iditarodBenchmarkServiceCount \\
        \bottomrule
    \end{tabular}
\end{table}

\begin{figure}[H]
    \centering
    \includegraphics[width=0.95\linewidth]{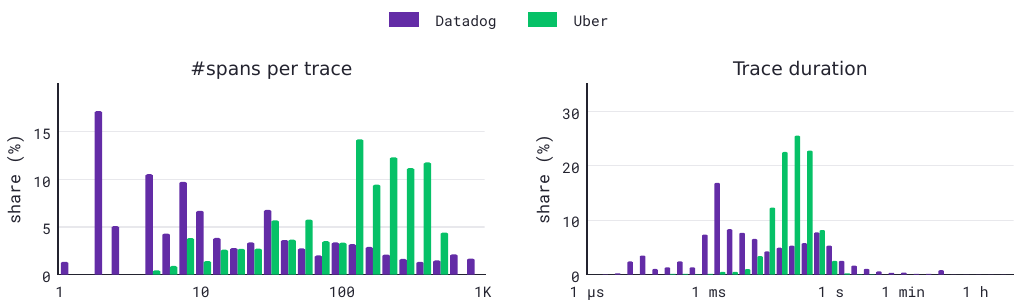}
    \caption{Trace distributions by source across the full benchmark. Bars show per-corpus shares in logarithmically spaced bins.}
    \label{fig:trace-dataset-distributions}
\end{figure}

\newpage
\section{Extended Results}
\label{app:extended-results}

\subsection{Overall Performance Profile}
\label{app:performance-profile}

Figure~\ref{fig:performance-profile} summarizes performance across Iditarod's 15 benchmark cases: three TR taxonomies, four FD observation windows, and four train--test source pairs for each intrinsic task. Each \hugobis{group} is represented by the encoder with the lowest overall average rank in Table~\ref{tab:overall-leaderboard}. For encoder $m$ and benchmark case $c$, let $s_{m,c}$ denote its score and $s_c^\star=\max_m s_{m,c}$ the best score among the displayed encoders. The performance ratio is $r_{m,c}=s_c^\star/s_{m,c}$. Its profile
\begin{equation}
    \rho_m(\tau)=\frac{1}{15}\sum_{c=1}^{15}\mathbbm{1}\!\left[r_{m,c}\leq\tau\right]
\end{equation}
is the fraction of cases on which encoder $m$ lies within a factor $\tau$ of the best displayed score. Thus, $\rho_m(1)$ is the fraction on which $m$ achieves the best score, while $\rho_m(1.25)$ is the fraction on which it achieves at least $80\%$ of the best score. Curves closer to the upper-left corner indicate stronger and more consistent performance.

Among these representatives, DAGNN provides the most consistent performance across the benchmark. It achieves the best score on \hugobis{7} of the 15 cases, lies within a factor of $1.25$ on 12, and is never farther than a factor of \hugobis{$1.33$} from the best. \hugobis{Set Transformer leads four cases, GFT two, and Qwen3-4B and SCPV one each.} Although no encoder leads every case, DAGNN offers the strongest overall profile among the selected \hugobis{group} representatives.

\subsection{Model Size--Performance Trade-off and Computational Cost}
\label{app-perf-size-tradeoff}
\begin{figure}[H]
    \centering
    \includegraphics[width=\linewidth]{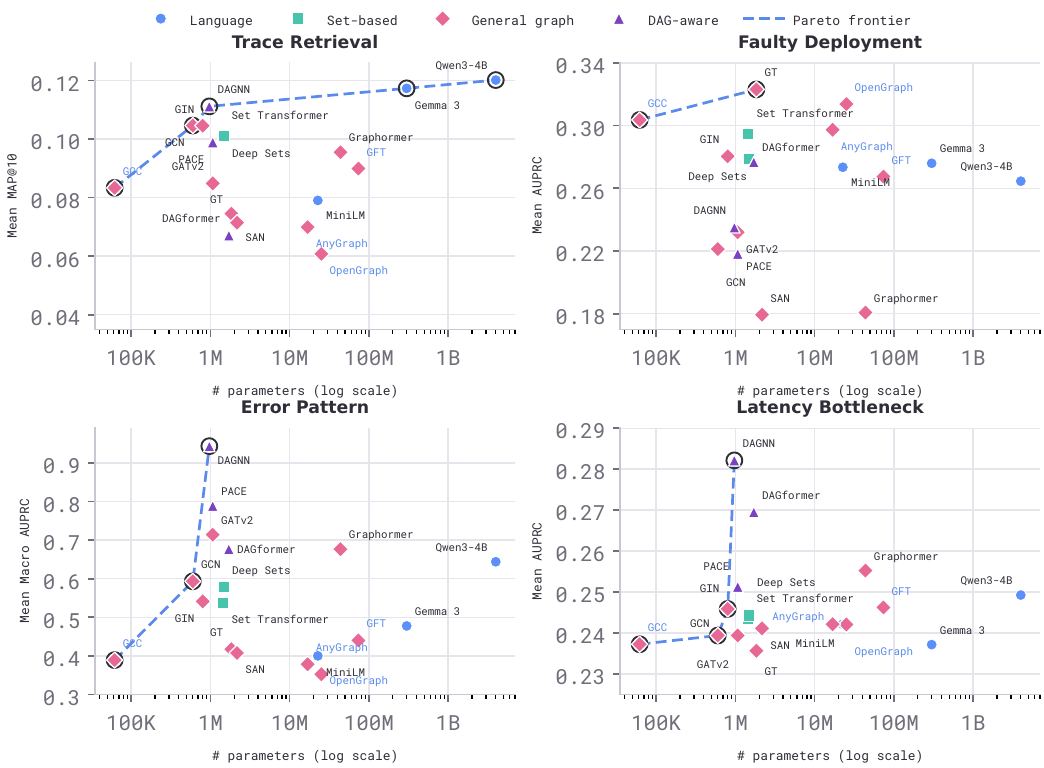}
    \caption{\hugo{\textbf{Task performance against encoder size.} Scores average raw metrics across the same benchmark cases used for each task-level rank in Table~\ref{tab:overall-leaderboard}. Dashed lines mark Pareto frontiers. Parameter-free STV and SCPV are omitted from the logarithmic axis. Colors correspond to input formats~(cf. Table~\ref{tab:overall-leaderboard}).}}
    \label{fig:task-parameter-pareto}
\end{figure}

Figure~\ref{fig:task-parameter-pareto} relates task performance to encoder parameter count for the \hugo{18} parameterized encoders. The plotted means span the same benchmark cases as the task-level leaderboard ranks but aggregate raw scores rather than per-case ranks: TR averages MAP@10 across the three query taxonomies, FD averages AUPRC across the four post-deployment windows, and EP and LB average their primary metrics across the four train--test source pairs. STV and SCPV are parameter-free and omitted from the logarithmic parameter axis.

The dashed line marks the Pareto frontier, comprising encoders for which no other is both no larger and no worse.

\paragraph{Inference latency.}
Table~\ref{tab:encoder-inference-latency} reports mean inference latency across Iditarod's four tasks, measured individually over each test set using an eight-GPU NVIDIA A100 setup. The timed input is a deployment instance for FD, a query--trace pair for TR, and an individual trace for EP and LB.

Call-path encoders are the fastest on TR, EP, and LB. On FD, \hugo{most} non-language encoders process an instance in under one second on average, whereas language encoders require seconds to minutes. \hugo{GFT is the exception: it is the only evaluated graph encoder that uses a language model to encode span attributes, adding to its inference latency.} Language encoders process serialized traces in multiple chunks (Table~\ref{tab:encoder-configurations}, Appendix~\ref{app:encoder_details}), adding computational work beyond what parameter count alone reflects. These measurements complement the performance results by quantifying inference cost under our evaluation setup.

\begin{table}[H]
    \centering
    \caption{\textbf{Encoder size and inference latency.} Latencies are means per task input. Parameter counts cover only the encoder, excluding task-specific modules. Colors correspond to input formats (cf. Table~\ref{tab:overall-leaderboard}).}
    \label{tab:encoder-inference-latency}
    \small
    \setlength{\tabcolsep}{4pt}
    \renewcommand{\arraystretch}{1.08}
    \begin{tabular*}{\linewidth}{@{\extracolsep{\fill}}lrrrrr@{}}
        \toprule
        Encoder & \shortstack{\# encoder\\parameters} & \shortstack{FD\\/ instance} & \shortstack{TR\\/ query--trace} & \shortstack{EP\\/ trace} & \shortstack{LB\\/ trace} \\
        \midrule
        \textcolor{\callpathcolor}{\rule{0.8mm}{1.8ex}}\,SCPV & 0 & 14.08\,ms & 0.83\,ms & 0.26\,ms & 0.25\,ms \\
        \textcolor{\callpathcolor}{\rule{0.8mm}{1.8ex}}\,STV & 0 & 21.10\,ms & 0.83\,ms & 0.28\,ms & 0.25\,ms \\
        \addlinespace[3pt]
        \textcolor{\lmcolor}{\rule{0.8mm}{1.8ex}}\,Qwen3-4B & 4B & 274.80\,s & 3.20\,s & 1.39\,s & 743.40\,ms \\
        \textcolor{\lmcolor}{\rule{0.8mm}{1.8ex}}\,Gemma 3 & 300M & 47.33\,s & 361.51\,ms & 259.25\,ms & 148.75\,ms \\
        \textcolor{\lmcolor}{\rule{0.8mm}{1.8ex}}\,MiniLM & 22.7M & 5.68\,s & 73.02\,ms & 36.89\,ms & 22.03\,ms \\
        \addlinespace[3pt]
        \textcolor{\setbasedcolor}{\rule{0.8mm}{1.8ex}}\,Deep Sets & 1.48M & 13.46\,ms & 2.89\,ms & 1.87\,ms & 1.83\,ms \\
        \textcolor{\setbasedcolor}{\rule{0.8mm}{1.8ex}}\,Set Transformer & 1.45M & 42.75\,ms & 12.66\,ms & 10.66\,ms & 10.60\,ms \\
        \addlinespace[3pt]
        \textcolor{\mpnncolor}{\rule{0.8mm}{1.8ex}}\,GIN & 0.80M & 17.39\,ms & 6.74\,ms & 3.37\,ms & 3.33\,ms \\
        \textcolor{\mpnncolor}{\rule{0.8mm}{1.8ex}}\,GCN & 0.60M & 17.82\,ms & 4.31\,ms & 3.49\,ms & 3.45\,ms \\
        \textcolor{\mpnncolor}{\rule{0.8mm}{1.8ex}}\,GATv2 & 1.07M & 24.12\,ms & 5.82\,ms & 4.93\,ms & 4.85\,ms \\
        \textcolor{\graphtransformercolor}{\rule{0.8mm}{1.8ex}}\,Graphormer & 43.8M & 751.80\,ms & 14.66\,ms & 13.64\,ms & 13.40\,ms \\
        \textcolor{\graphtransformercolor}{\rule{0.8mm}{1.8ex}}\,SAN & 2.17M & 897.28\,ms & 35.28\,ms & 30.57\,ms & 32.76\,ms \\
        \textcolor{\graphtransformercolor}{\rule{0.8mm}{1.8ex}}\,GT & 1.84M & 51.69\,ms & 16.81\,ms & 14.04\,ms & 14.08\,ms \\
        \textcolor{\generalgraphcolor}{\rule{0.8mm}{1.8ex}}\,\hugo{GFT} & \hugo{73.8M} & \hugo{10.15\,s} & \hugo{72.56\,ms} & \hugo{76.63\,ms} & \hugo{42.40\,ms} \\
        \textcolor{\generalgraphcolor}{\rule{0.8mm}{1.8ex}}\,\hugo{GCC} & \hugo{61.9K} & \hugo{18.76\,ms} & \hugo{4.37\,ms} & \hugo{3.85\,ms} & \hugo{3.82\,ms} \\
        \textcolor{\generalgraphcolor}{\rule{0.8mm}{1.8ex}}\,\hugo{OpenGraph} & \hugo{25.2M} & \hugo{184.74\,ms} & \hugo{6.19\,ms} & \hugo{5.93\,ms} & \hugo{5.71\,ms} \\
        \textcolor{\generalgraphcolor}{\rule{0.8mm}{1.8ex}}\,\hugo{AnyGraph} & \hugo{16.9M} & \hugo{72.53\,ms} & \hugo{16.25\,ms} & \hugo{15.84\,ms} & \hugo{16.03\,ms} \\
        \addlinespace[3pt]
        \textcolor{\dagcolor}{\rule{0.8mm}{1.8ex}}\,DAGNN & 0.97M & 92.95\,ms & 43.30\,ms & 31.32\,ms & 24.72\,ms \\
        \textcolor{\dagcolor}{\rule{0.8mm}{1.8ex}}\,PACE & 1.07M & 296.48\,ms & 6.85\,ms & 5.94\,ms & 5.77\,ms \\
        \textcolor{\dagcolor}{\rule{0.8mm}{1.8ex}}\,DAGformer & 1.71M & 678.25\,ms & 14.63\,ms & 13.25\,ms & 13.28\,ms \\
        \bottomrule
    \end{tabular*}
\end{table}

\subsection{Cross-Task Alignment}
\label{app:cross_task_alignment}

Table~\ref{tab:cross-task-correlations} compares task-level encoder ranks using Spearman correlation. LB and EP have the most similar orderings ($\rho=\hugo{0.571}$), while the intrinsic aggregate has a \hugo{moderate} positive association with TR ($\rho=\hugo{0.446}$) but no comparable positive association with FD ($\rho=\hugo{-0.401}$).

This difference is consistent with where each task places its supervision. LB and EP label individual traces directly. TR is extrinsic and cross-modal, but its relevance label applies to a query--trace pair and is determined by properties observable in the trace. In FD, the label applies to a deployment instance rather than to any individual trace. Useful trace evidence may affect only a subset of requests and must survive within-cell pooling, cross-cell comparison, and fusion with time-series evidence.
\begin{table}[H]
    \centering
    \caption{Spearman correlations between task-level rank vectors, with the intrinsic aggregate compared against the extrinsic tasks.}
    \label{tab:cross-task-correlations}
    \small
    \setlength{\tabcolsep}{10pt}
    \begin{tabular}{lrrrr}
        \toprule
        & LB & EP & TR & FD \\
        \midrule
        LB & \hugo{+1.000} & \hugo{+.571} & \hugo{+.202} & \hugo{-.251} \\
        EP & \hugo{+.571} & \hugo{+1.000} & \hugo{+.516} & \hugo{-.404} \\
        TR & \hugo{+.202} & \hugo{+.516} & \hugo{+1.000} & \hugo{-.308} \\
        FD & \hugo{-.251} & \hugo{-.404} & \hugo{-.308} & \hugo{+1.000} \\
        \midrule
        Intrinsic avg. & -- & -- & \hugo{+.446} & \hugo{-.401} \\
        \bottomrule
    \end{tabular}
\end{table}

\section{Trace Retrieval Details}\label{app:tr_details}

\subsection{Positioning with respect to information retrieval benchmarks}\label{app:ir_positioning}
Shared evaluation suites such as BEIR~\citep{thakurBEIRHeterogeneousBenchmark2021} and MMTEB~\citep{enevoldsenMMTEBMassiveMultilingual2025} have been instrumental in driving progress in text retrieval, enabling systematic comparison of embedding models across diverse domains. However, as shown in Table~\ref{tab:ir-comparison}, the vast majority of IR datasets operate on unstructured text, and even learning-to-rank benchmarks that support graded relevance typically release pre-computed numeric features rather than raw documents \citep{qinIntroducingLETOR402013,chapelleYahooLearningRank2011}. Beyond text, graph-based retrieval has primarily focused on structural similarity search between graphs \citep{baiSimGNNNeuralNetwork2020,jainGraphEditDistance2024,liangSimilaritySearchGraph2017a,liGraphMatchingNetworks2019,zhangH2MNGraphSimilarity2021}, while the setting of graph semantic search, retrieving graphs from natural language queries, remains \hugo{comparatively} underexplored~\citep{edwardsText2MolCrossModalMolecule2021}. As with the graph learning benchmarks, observability is notably absent from all these lines of work. This gap is compounded by the cost of relevance labeling, which typically requires expert annotators to judge thousands of query-document pairs \citep{thakurBEIRHeterogeneousBenchmark2021}.
\begin{table}[hh]
  \centering
  \small
  \setlength{\tabcolsep}{4pt}
  \caption{Comparison with IR datasets. \#Qrels reports the number of annotated
           query--document pairs. For MS MARCO and Text2Mol, only relevant pairs
           are recorded; unjudged pairs are assumed non-relevant.}
  \label{tab:ir-comparison}
  \begin{tabular}{lccccc}
    \toprule
    Dataset & Domain & Doc. Type & \#Queries & \#Qrels & Relevancy \\
    \midrule
    MS MARCO \citeyearpar{bajajMSMARCOHuman2018}          & Web         & Text  & 1M+    & 592K+ & Binary \\
    Robust04 \citeyearpar{voorheesOverviewTREC20042004}   & News        & Text  & 249    & 311K+ & 3-levels \\
    TREC-COVID \citeyearpar{voorheesTRECCOVIDConstructingPandemic2020} & Bio-Medical & Text & 50 & 69K+ & 3-levels \\
    DBPedia-Entity \citeyearpar{hasibiDBpediaEntityV2Test2017} & Wikipedia & Text & 467 & 49K+ & 3-levels \\
    
    MQ2007 \citeyearpar{qinIntroducingLETOR402013}        & Web & Text & 1,692  & 69K+  & 3-levels \\
    MSLR-WEB30K \citeyearpar{qinIntroducingLETOR402013}   & Web & Text & 31,531 & 3M+   & 5-levels \\
    Yahoo! \citeyearpar{chapelleYahooLearningRank2011}    & Web & Text & 29,921 & 710K+ & 5-levels \\
    
    Text2Mol \citeyearpar{edwardsText2MolCrossModalMolecule2021} & Chemistry & Graph & 33,010 & 33K+ & Binary \\
    \midrule
    \textbf{Iditarod-TR} & \textbf{Observability} & \textbf{Graph} & \textbf{3,980} & \textbf{1.1M+} & \textbf{4-levels} \\
    \bottomrule
  \end{tabular}
\end{table}

\subsection{Structured Query Syntax}\label{app:structured_query_syntax}

A structured query contains three components. The \texttt{span\_queries} map defines aliases whose predicates select spans, the \texttt{trace\_query} combines these aliases through logical and structural operators, and the optional \texttt{trace\_level\_filters} constrain aggregate trace properties. An alias predicate may combine categorical attributes, numerical comparisons, and one of three scopes. Scopes are expressed as \texttt{scope:root}, \texttt{scope:entry}, and \texttt{scope:any}, which select the trace root, a service-entry span, and any span, respectively. An omitted scope defaults to \texttt{scope:any}. Trace-level filters may constrain \texttt{trace\_duration}, \texttt{total\_span\_count}, or \texttt{span\_count(a)} for an alias $a$.

\begin{table}[H]
    \centering
    \small
    \setlength{\tabcolsep}{5pt}
    \caption{Logical and structural operators supported by structured trace queries.}
    \label{tab:trace-query-operators}
    \begin{tabularx}{\linewidth}{l X}
        \toprule
        Operator & Semantics \\
        \midrule
        \texttt{a => b} & A span matching \texttt{a} is the direct parent of a span matching \texttt{b}. \\
        \texttt{a -> b} & A span matching \texttt{a} is an ancestor of a span matching \texttt{b}. \\
        \texttt{a \&\& b} & Both expressions hold within the trace. \\
        \texttt{a || b} & At least one expression holds within the trace. \\
        \texttt{NOT(a)} & The enclosed alias or relational expression does not hold. \\
        \texttt{(a)} & Parentheses group expressions explicitly. \\
        \bottomrule
    \end{tabularx}
\end{table}
\begingroup
\lstset{
    basicstyle=\ttfamily\scriptsize,
    breaklines=true,
    breakatwhitespace=true,
    columns=fullflexible,
    keepspaces=true,
    showstringspaces=false,
    frame=single
}
\begin{lstlisting}
span_queries:
  a: "scope:root service:Service17"
  b: "service:Service31"
  c: "status:error"
trace_query: "a -> b => c"
trace_level_filters: "trace_duration:[1s TO 5s]"
\end{lstlisting}

\begin{lstlisting}
span_queries:
  a: "scope:entry service:Service42"
  b: "operation_name:OperationName9"
  c: "status:error"
trace_query: "(a -> b) && NOT(c)"
trace_level_filters: "trace_duration:[10s TO 100s]"
\end{lstlisting}
\endgroup

\subsection{Relaxation Policy}\label{app:relaxation_policy}

Table~\ref{tab:atomic-relaxations} completes the catalog of atomic transformations introduced in Section~\ref{sec:trace-retrieval}.
At step $t$, let $\mathcal{A}(q^{(t)})$ contain every target-specific transformation whose preconditions are satisfied.
The next step is sampled uniformly from this set,
\begin{equation}
    a_t \sim \operatorname{Unif}\!\left(\mathcal{A}(q^{(t)})\right),
    \qquad q^{(t+1)}=a_t\!\left(q^{(t)}\right).
\end{equation}
Each selected transformation consumes one unit of relaxation budget.
The policy admits only transformations that preserve the expansion property in Section~\ref{sec:trace-retrieval}.
In a negated context, this requires strengthening the inner predicate rather than weakening it.

\begin{table}[H]
    \centering
    \small
    \setlength{\tabcolsep}{4pt}
    \caption{Atomic query-relaxation actions.}
    \label{tab:atomic-relaxations}
    \begin{tabularx}{\linewidth}{l l X}
        \toprule
        Component & Action & Transition \\
        \midrule
        Predicate & Drop & Remove one categorical span predicate or trace-level filter. \\
        Predicate & Relax threshold & Decrease a lower bound or increase an upper bound. Reverse these directions inside a negation. \\
        Scope & Widen & Follow \textsc{root}$\rightarrow$\textsc{entry}$\rightarrow$\textsc{any}. Inside a negation, follow the reverse order. \\
        Relation & Weaken & Follow direct parent-child$\rightarrow$ancestor-descendant$\rightarrow$co-occurrence. Inside a negation, replace ancestor-descendant by direct parent-child. \\
        Alias literal & Drop & Remove one positive or negated occurrence while retaining its span predicate and scope definition. \\
        Alias literal & Remove & Remove the occurrence together with its definition when no remaining constraint depends on it. \\
        Conjunction & Split & Replace a multi-literal conjunction by a disjunction between one selected literal and the conjunction of the remaining literals. \\
        Negated relation & Remove & Remove the relational literal once its inner relation and associated constraints reach the policy boundary. \\
        Trace query & Drop & Replace $TQ$ by \textsc{true} while retaining the trace-level filter $TF$. \\
        \bottomrule
    \end{tabularx}
\end{table}

\paragraph{Adaptive numerical steps.}
For a numerical attribute $r$, we estimate its relaxation magnitude from the empirical percentiles obtained in the context of the remaining query constraints.
Writing $p_u^{(r)}$ for percentile $u$, the step is the mean spacing between consecutive five-percentile points in the interquartile range,
\begin{equation}
    \delta_r=\frac{1}{10}\sum_{u\in\{25,30,\ldots,70\}}
    \left(p_{u+5}^{(r)}-p_u^{(r)}\right).
\end{equation}
The fixed fallbacks are 1\,ms for span duration, 10\,ms for trace duration, five spans for total span count, and one span for alias-specific span count.

\paragraph{Released configuration.}
We sample $N=5$ paths by selecting uniformly among admissible actions and release the benchmark for $B\in\{1,3\}$.
When a query-trace pair is recovered through several paths, its highest observed relevance is retained.

\subsection{NLQ Generation}\label{app:nlq_generation}

We generate each natural-language query from the anonymized structured query rather than from a retrieved trace.
The released corpus was generated with GPT-4.1 nano.

To diversify surface form, each query receives one of the 15 style instructions and one term from each lexical pool reproduced in Prompt~\ref{lst:nlq-style-variations}.
Their combination fills the \texttt{style\_instruction} field in the generation prompt.
The released NLQ table is the artifact of record.

\begingroup
\renewcommand{\lstlistingname}{Prompt}
\lstset{
    basicstyle=\ttfamily\tiny,
    breaklines=true,
    breakatwhitespace=true,
    columns=fullflexible,
    keepspaces=true,
    showstringspaces=false,
    frame=single,
    literate={—}{{---}}3 {→}{{$\rightarrow$}}1
}
\clearpage
\begin{lstlisting}[caption={Style instructions and lexical variations used for NLQ generation.},label={lst:nlq-style-variations}]
BASE STYLE INSTRUCTIONS

1. Write a neutral declarative sentence describing the topology (which services are upstream/downstream of which). Example tone: "Traces where Service209 is upstream of Service312"

2. Write a casual imperative sentence describing the topology. Example tone: "Show me traces with Service209 above Service312"

3. Write a technical noun phrase describing the topology. Example tone: "Service209-upstream-of-Service312 traces with errors"

4. Write a neutral declarative sentence framing the query as a request flow between services. Example tone: "Traces where requests flow from Service209 to Service312"

5. Write a casual imperative sentence framing the query as a request flow. Example tone: "Give me requests going from Service209 to Service312"

6. Write a technical noun phrase framing the query as a request flow. Example tone: "Service209-to-Service312 request paths, latency >1s"

7. Write a neutral declarative sentence framing the query as causal (one service triggers/spawns activity in another). Example tone: "Traces where Service209 triggers spans in Service312"

8. Write a casual question framing the query as causal. Example tone: "Which traces have Service209 triggering Service312?"

9. Write a technical declarative sentence framing the query as causal. Example tone: "Traces with Service209 spawning downstream Service312 spans, status:error"

10. Write a neutral declarative sentence that leads with the filter condition (duration, span count, error status). Example tone: "Slow traces where Service209 calls Service312"

11. Write a casual imperative sentence that leads with the filter condition. Example tone: "Get me the slow calls from Service209 to Service312"

12. Write a technical noun phrase that leads with the filter condition. Example tone: "High-latency Service209-to-Service312 traces, >500ms"

13. Write a formal declarative sentence using relative clauses. Example tone: "Traces in which Service209 invokes Service312"

14. Write a terse noun phrase (under 8 words), no verb needed. Example tone: "Service209 to Service312 errors"

15. Write a casual question in natural conversational English. Example tone: "Any traces with Service209 hitting Service312?"

LEXICAL VARIATIONS

Retrieval verbs:
show | get | list | return | fetch | retrieve | pull | find | give me | grab | look up | search for | surface | extract | display

Trace nouns:
traces | requests | calls | spans | transactions | invocations | executions | operations | flows

Relationship verbs:
calls | invokes | reaches | hits | triggers | spawns | connects to | flows to | leads to | talks to | contacts | sends to | forwards to | accesses

COMPOSITION

<base style instruction>
Use the verb "<retrieval verb>", refer to traces as "<trace noun>", and express service relationships with "<relationship verb>".
\end{lstlisting}
\clearpage
\begin{lstlisting}[caption={NLQ generation prompt.},label={lst:nlq-generation-prompt}]
You are generating a natural-language query (NLQ) for a trace retrieval benchmark.
The goal is to describe WHAT traces to retrieve, not WHY or for what investigation purpose.

You will be given a JSON object with these fields:
- "span_queries": a dict mapping aliases (e.g., "a", "b") to a query string (e.g., "service:Service209 @env:staging")
- "trace_query": a string combining aliases with operators (e.g., "a", "a -> b", "a => b", "a && b", "a || b")
- "trace_level_filters": either null or a string of extra filters (e.g., "trace_duration:>500ms total_span_count:>=20")

### Operator semantics (must be respected)
- "a": traces containing spans matching alias a.
- "a -> b": traces where a span matching a is an ANCESTOR of a span matching b (any depth — possibly through intermediate spans).
- "a => b": traces where a span matching a is the DIRECT PARENT of a span matching b (immediate, no intermediaries).
- "a && b": traces containing both patterns anywhere.
- "a || b": traces containing either pattern.

CRITICAL — "->" vs "=>" distinction:
- For "->": do NOT use "directly" or "immediate" — the relationship may span multiple levels.
- For "=>": convey that the relationship is immediate (one level). Vary how you express it:
  "directly calls", "is the immediate parent of", "spawns", "hands off to as next hop",
  "forwards without intermediary to", "sits one level above", etc.
- This distinction matters.

### Scope semantics
- "@_trace_root:1": the span is the root of the trace.
- "@_top_level:1": the span is a service-entry span.

### Hard constraints
- Use ONLY information from the input JSON.
- Do not mention alias letters ("a", "b") in output.
- Output exactly one English sentence or phrase.
- Treat anonymized names (Service123, Operationname45) as proper nouns.

### Intent constraint
This is RETRIEVAL only. Describe WHAT to fetch, not WHY.
- GOOD: "Traces from Service209 to Service312"
- BAD: "Debug why Service209 is slow"

### Style
{style_instruction}

Now produce ONE retrieval query following the style above.
\end{lstlisting}
\endgroup

\subsection{Human Validation of Graded Relevance}\label{app:tr_human_validation}

For each comparison, annotators saw only a natural-language query and two traces and answered, ``Which trace is more relevant to the query?'' They responded independently, blind to the qrels and to one another's responses. The evaluation contains \trHumanPairCount{} trace-pair comparisons drawn from \trHumanQueryCount{} queries, with 120 comparisons per query taxonomy and 180 per relaxation budget. The relevance gap covers every unequal label pairing: $\Delta\rel=1$ comprises 3 vs. 2, 2 vs. 1, and 1 vs. 0, $\Delta\rel=2$ comprises 3 vs. 1 and 2 vs. 0, and $\Delta\rel=3$ comprises 3 vs. 0. \trHumanAnnotatorCount{} observability engineers participated.

\begin{figure}[t]
    \centering
    \includegraphics[width=0.95\linewidth]{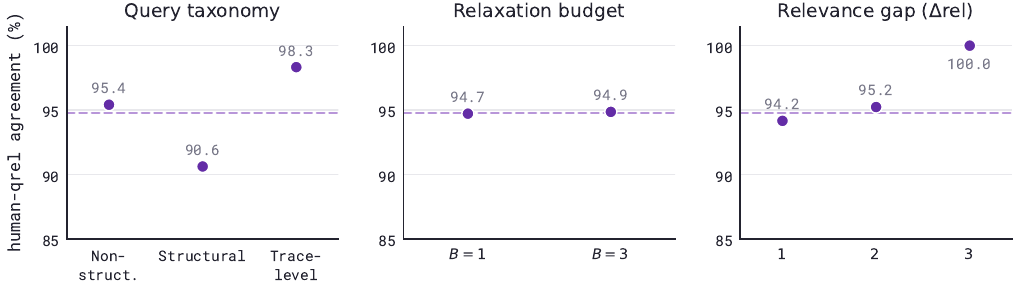}
    \caption{\textbf{Human validation of TR relevance labels.} Agreement between human preferences and the qrel ordering by query taxonomy, relaxation budget, and relevance gap. The dashed line marks the \trHumanQrelAgreement{} overall agreement.}
    \label{fig:tr-human-validation}
\end{figure}

Human-qrel agreement is the fraction of judgments in which the selected trace has the higher qrel score, averaged across comparisons. Pairwise inter-annotator agreement is the fraction of agreeing annotator pairs, averaged across comparisons with multiple judgments. Figure~\ref{fig:tr-human-validation} reports human-qrel agreement by query taxonomy, relaxation budget, and relevance gap.

\subsection{Train/Test Splitting}\label{app:tr_split}

TR assigns query identifiers to an 80/20 train-test partition stratified by query taxonomy.
We then make the trace corpora disjoint: if a trace occurs in qrels associated with both partitions, it is assigned to one partition and all its qrel entries are removed from the other.
Consequently, neither query nor trace identifiers overlap between train and test.

\subsection{Extended Results}\label{app:tr_extended_results}
Let $x_{q,i}$ denote the trace ranked at position $i$ for query $q$, and let $r_{q,i}=\rel(q,x_{q,i})$. NDCG@10 evaluates the full graded relevance scale through
\begin{equation}
    \operatorname{DCG@10}(q)=\sum_{i=1}^{10}\frac{2^{r_{q,i}}-1}{\log_2(i+1)},
    \qquad
    \operatorname{NDCG@10}(q)=\frac{\operatorname{DCG@10}(q)}{\operatorname{IDCG@10}(q)},
\end{equation}
where IDCG@10 is the maximum DCG@10 attainable for $q$. We average NDCG@10 over all test queries.

MAP@10 is evaluated only on queries with at least one exact match. For these queries, a trace is relevant if and only if $\rel(q,x)=3$. Define $e_{q,i}=\mathbbm{1}[r_{q,i}=3]$, $P@i(q)=i^{-1}\sum_{j=1}^{i}e_{q,j}$, and let $R_q$ be the total number of exact matches for $q$. Then
\begin{equation}
    \operatorname{AP@10}(q)=\frac{1}{R_q}\sum_{i=1}^{10}P@i(q)e_{q,i}.
\end{equation}
MAP@10 is the mean of AP@10 over this subset of test queries. Tables~\ref{tab:tr-b1-results} and~\ref{tab:tr-b3-results} report the full results for the two released relaxation budgets.

\hugo{An exact-match oracle, given the original structured query, places all exact matches first. We compute its ceiling from the grade-3 labels in the same $B=1$ test candidate pools, obtaining MAP@10 of $.5042$, $.5135$, and $.1402$ for non-structural, structural, and trace-level queries, respectively. Since $R_q$ counts all exact matches in the candidate pool, the per-query ceiling is $\min(10,R_q)/R_q$, which can be below 1. Exact query execution does not rank partial matches, so it does not directly define an NDCG@10 baseline for soft retrieval.}

\begin{table}[H]
    \centering
    \caption{Iditarod-TR results for $B=1$. Values are mean $\pm$ sample standard deviation over five seeds. \textbf{bold} = best, \underline{underline} = second-best.}
    \label{tab:tr-b1-results}
    \scriptsize
    \setlength{\tabcolsep}{2pt}
    \begin{tabular*}{\linewidth}{@{\extracolsep{\fill}}lcccccc}
        \toprule
        & \multicolumn{3}{c}{MAP@10} & \multicolumn{3}{c}{NDCG@10} \\
        \cmidrule(lr){2-4}\cmidrule(lr){5-7}
        Encoder & Non-struct. & Structural & Trace-level & Non-struct. & Structural & Trace-level \\
        \midrule
        Random & \resultscore{.038}{.004} & \resultscore{.058}{.007} & \resultscore{.024}{.002} & \resultscore{.538}{.004} & \resultscore{.460}{.009} & \resultscore{.548}{.017} \\
        BM25 & \resultscore{.113}{.000} & \resultscore{.104}{.000} & \resultscore{.046}{.000} & \resultscore{.676}{.000} & \resultscore{.600}{.000} & \resultscore{.494}{.000} \\
        \midrule
        \textcolor{\callpathcolor}{\rule{0.8mm}{1.8ex}}\,SCPV & \resultscore{.101}{.010} & \resultscore{.119}{.007} & \resultscore{.042}{.004} & \resultscore{.706}{.017} & \resultscore{.601}{.006} & \resultscore{.594}{.032} \\
        \textcolor{\callpathcolor}{\rule{0.8mm}{1.8ex}}\,STV & \resultscore{.086}{.011} & \resultscore{.101}{.006} & \resultscore{.051}{.007} & \resultscore{.679}{.022} & \resultscore{.592}{.008} & \resultscore{.658}{.043} \\
        \addlinespace[2pt]
        \textcolor{\lmcolor}{\rule{0.8mm}{1.8ex}}\,Qwen3-4B & \resultsecond{.178}{.016} & \resultsecond{.135}{.017} & \resultscore{.047}{.007} & \resultbest{.771}{.008} & \resultsecond{.640}{.023} & \resultscore{.645}{.040} \\
        \textcolor{\lmcolor}{\rule{0.8mm}{1.8ex}}\,Gemma 3 & \resultbest{.181}{.009} & \resultscore{.132}{.007} & \resultscore{.038}{.003} & \resultsecond{.768}{.009} & \resultbest{.654}{.014} & \resultscore{.519}{.027} \\
        \textcolor{\lmcolor}{\rule{0.8mm}{1.8ex}}\,MiniLM & \resultscore{.107}{.006} & \resultscore{.093}{.007} & \resultscore{.037}{.002} & \resultscore{.720}{.010} & \resultscore{.602}{.007} & \resultscore{.608}{.009} \\
        \addlinespace[2pt]
        \textcolor{\setbasedcolor}{\rule{0.8mm}{1.8ex}}\,Deep Sets & \resultscore{.130}{.018} & \resultscore{.124}{.028} & \resultscore{.050}{.004} & \resultscore{.699}{.011} & \resultscore{.590}{.011} & \resultscore{.645}{.037} \\
        \textcolor{\setbasedcolor}{\rule{0.8mm}{1.8ex}}\,Set Transformer & \resultscore{.127}{.011} & \resultscore{.125}{.023} & \resultscore{.052}{.005} & \resultscore{.706}{.014} & \resultscore{.585}{.018} & \resultscore{.644}{.029} \\
        \addlinespace[2pt]
        \textcolor{\mpnncolor}{\rule{0.8mm}{1.8ex}}\,GIN & \resultscore{.137}{.023} & \resultscore{.130}{.020} & \resultscore{.047}{.003} & \resultscore{.720}{.017} & \resultscore{.602}{.023} & \resultscore{.635}{.009} \\
        \textcolor{\mpnncolor}{\rule{0.8mm}{1.8ex}}\,GCN & \resultscore{.136}{.022} & \resultscore{.128}{.025} & \resultscore{.049}{.004} & \resultscore{.714}{.021} & \resultscore{.609}{.025} & \resultscore{.646}{.027} \\
        \textcolor{\mpnncolor}{\rule{0.8mm}{1.8ex}}\,GATv2 & \resultscore{.106}{.019} & \resultscore{.106}{.016} & \resultscore{.043}{.010} & \resultscore{.680}{.015} & \resultscore{.573}{.025} & \resultscore{.623}{.077} \\
        \textcolor{\graphtransformercolor}{\rule{0.8mm}{1.8ex}}\,Graphormer & \resultscore{.114}{.013} & \resultscore{.123}{.019} & \resultscore{.050}{.006} & \resultscore{.694}{.013} & \resultscore{.596}{.015} & \resultscore{.651}{.044} \\
        \textcolor{\graphtransformercolor}{\rule{0.8mm}{1.8ex}}\,SAN & \resultscore{.090}{.031} & \resultscore{.085}{.014} & \resultscore{.039}{.009} & \resultscore{.672}{.051} & \resultscore{.587}{.045} & \resultscore{.478}{.058} \\
        \textcolor{\graphtransformercolor}{\rule{0.8mm}{1.8ex}}\,GT & \resultscore{.081}{.023} & \resultscore{.103}{.020} & \resultscore{.039}{.014} & \resultscore{.656}{.042} & \resultscore{.584}{.027} & \resultscore{.513}{.109} \\
        \textcolor{\generalgraphcolor}{\rule{0.8mm}{1.8ex}}\,\hugo{GFT} & \hugo{\resultscore{.121}{.005}} & \hugo{\resultscore{.094}{.010}} & \hugo{\resultbest{.055}{.006}} & \hugo{\resultscore{.717}{.010}} & \hugo{\resultscore{.604}{.021}} & \hugo{\resultbest{.702}{.051}} \\
        \textcolor{\generalgraphcolor}{\rule{0.8mm}{1.8ex}}\,\hugo{GCC} & \hugo{\resultscore{.095}{.014}} & \hugo{\resultscore{.109}{.008}} & \hugo{\resultscore{.047}{.002}} & \hugo{\resultscore{.679}{.014}} & \hugo{\resultscore{.587}{.017}} & \hugo{\resultscore{.650}{.028}} \\
        \textcolor{\generalgraphcolor}{\rule{0.8mm}{1.8ex}}\,\hugo{OpenGraph} & \hugo{\resultscore{.074}{.008}} & \hugo{\resultscore{.067}{.004}} & \hugo{\resultscore{.042}{.005}} & \hugo{\resultscore{.658}{.007}} & \hugo{\resultscore{.542}{.010}} & \hugo{\resultscore{.611}{.023}} \\
        \textcolor{\generalgraphcolor}{\rule{0.8mm}{1.8ex}}\,\hugo{AnyGraph} & \hugo{\resultscore{.086}{.003}} & \hugo{\resultscore{.076}{.006}} & \hugo{\resultscore{.048}{.009}} & \hugo{\resultscore{.670}{.008}} & \hugo{\resultscore{.578}{.009}} & \hugo{\resultscore{.646}{.050}} \\
        \addlinespace[2pt]
        \textcolor{\dagcolor}{\rule{0.8mm}{1.8ex}}\,DAGNN & \resultscore{.141}{.012} & \resultbest{.138}{.028} & \hugo{\resultsecond{.054}{.003}} & \resultscore{.734}{.014} & \resultscore{.613}{.022} & \hugo{\resultsecond{.679}{.022}} \\
        \textcolor{\dagcolor}{\rule{0.8mm}{1.8ex}}\,PACE & \resultscore{.130}{.014} & \resultscore{.115}{.024} & \hugo{\resultscore{.052}{.005}} & \resultscore{.725}{.020} & \resultscore{.607}{.027} & \hugo{\resultscore{.675}{.030}} \\
        \textcolor{\dagcolor}{\rule{0.8mm}{1.8ex}}\,DAGformer & \resultscore{.084}{.024} & \resultscore{.081}{.015} & \resultscore{.036}{.004} & \resultscore{.626}{.034} & \resultscore{.516}{.026} & \resultscore{.465}{.032} \\
        \bottomrule
    \end{tabular*}
\end{table}

\begin{table}[H]
    \centering
    \caption{Iditarod-TR results for $B=3$. Values are mean $\pm$ sample standard deviation over five seeds. \textbf{bold} = best, \underline{underline} = second-best.}
    \label{tab:tr-b3-results}
    \scriptsize
    \setlength{\tabcolsep}{2pt}
    \begin{tabular*}{\linewidth}{@{\extracolsep{\fill}}lcccccc}
        \toprule
        & \multicolumn{3}{c}{MAP@10} & \multicolumn{3}{c}{NDCG@10} \\
        \cmidrule(lr){2-4}\cmidrule(lr){5-7}
        Encoder & Non-struct. & Structural & Trace-level & Non-struct. & Structural & Trace-level \\
        \midrule
        Random & \resultscore{.047}{.010} & \resultscore{.066}{.011} & \resultscore{.036}{.003} & \resultscore{.623}{.006} & \resultscore{.550}{.017} & \resultscore{.555}{.017} \\
        BM25 & \resultscore{.194}{.000} & \resultscore{.147}{.000} & \resultscore{.046}{.000} & \resultscore{.680}{.000} & \resultscore{.601}{.000} & \resultscore{.417}{.000} \\
        \midrule
        \textcolor{\callpathcolor}{\rule{0.8mm}{1.8ex}}\,SCPV & \resultscore{.115}{.019} & \resultscore{.133}{.023} & \resultscore{.071}{.008} & \resultscore{.667}{.021} & \resultscore{.647}{.030} & \resultscore{.630}{.051} \\
        \textcolor{\callpathcolor}{\rule{0.8mm}{1.8ex}}\,STV & \resultscore{.125}{.013} & \resultscore{.127}{.019} & \resultscore{.061}{.018} & \resultscore{.675}{.012} & \resultscore{.635}{.019} & \resultscore{.586}{.111} \\
        \addlinespace[2pt]
        \textcolor{\lmcolor}{\rule{0.8mm}{1.8ex}}\,Qwen3-4B & \resultscore{.254}{.026} & \resultsecond{.211}{.024} & \resultscore{.084}{.008} & \resultbest{.765}{.022} & \resultbest{.712}{.024} & \resultscore{.732}{.058} \\
        \textcolor{\lmcolor}{\rule{0.8mm}{1.8ex}}\,Gemma 3 & \resultbest{.261}{.030} & \resultscore{.202}{.020} & \resultscore{.077}{.016} & \resultsecond{.755}{.014} & \resultsecond{.700}{.024} & \resultscore{.693}{.101} \\
        \textcolor{\lmcolor}{\rule{0.8mm}{1.8ex}}\,MiniLM & \resultscore{.162}{.010} & \resultscore{.092}{.017} & \resultscore{.065}{.008} & \resultscore{.703}{.009} & \resultscore{.610}{.014} & \resultscore{.673}{.039} \\
        \addlinespace[2pt]
        \textcolor{\setbasedcolor}{\rule{0.8mm}{1.8ex}}\,Deep Sets & \resultscore{.165}{.032} & \resultscore{.151}{.035} & \hugo{\resultscore{.086}{.009}} & \resultscore{.695}{.006} & \resultscore{.646}{.018} & \hugo{\resultscore{.751}{.051}} \\
        \textcolor{\setbasedcolor}{\rule{0.8mm}{1.8ex}}\,Set Transformer & \resultscore{.155}{.013} & \resultscore{.160}{.040} & \resultscore{.075}{.011} & \resultscore{.694}{.024} & \resultscore{.660}{.038} & \resultscore{.695}{.061} \\
        \addlinespace[2pt]
        \textcolor{\mpnncolor}{\rule{0.8mm}{1.8ex}}\,GIN & \resultscore{.206}{.016} & \resultscore{.178}{.054} & \resultscore{.075}{.014} & \resultscore{.736}{.018} & \resultscore{.680}{.047} & \resultscore{.701}{.066} \\
        \textcolor{\mpnncolor}{\rule{0.8mm}{1.8ex}}\,GCN & \resultscore{.205}{.029} & \resultscore{.184}{.038} & \resultscore{.082}{.012} & \resultscore{.719}{.027} & \resultscore{.672}{.026} & \resultscore{.727}{.041} \\
        \textcolor{\mpnncolor}{\rule{0.8mm}{1.8ex}}\,GATv2 & \resultscore{.122}{.031} & \resultscore{.155}{.035} & \resultscore{.061}{.014} & \resultscore{.673}{.012} & \resultscore{.636}{.028} & \resultscore{.628}{.075} \\
        \textcolor{\graphtransformercolor}{\rule{0.8mm}{1.8ex}}\,Graphormer & \resultscore{.224}{.039} & \resultscore{.181}{.023} & \resultscore{.078}{.011} & \resultscore{.739}{.019} & \resultscore{.684}{.014} & \resultscore{.714}{.039} \\
        \textcolor{\graphtransformercolor}{\rule{0.8mm}{1.8ex}}\,SAN & \resultscore{.192}{.041} & \resultscore{.155}{.052} & \resultscore{.041}{.002} & \resultscore{.693}{.015} & \resultscore{.619}{.049} & \resultscore{.439}{.047} \\
        \textcolor{\graphtransformercolor}{\rule{0.8mm}{1.8ex}}\,GT & \resultscore{.168}{.040} & \resultscore{.112}{.028} & \resultscore{.043}{.009} & \resultscore{.701}{.032} & \resultscore{.615}{.031} & \resultscore{.468}{.088} \\
        \textcolor{\generalgraphcolor}{\rule{0.8mm}{1.8ex}}\,\hugo{GFT} & \hugo{\resultscore{.181}{.032}} & \hugo{\resultscore{.109}{.035}} & \hugo{\resultscore{.096}{.007}} & \hugo{\resultscore{.714}{.027}} & \hugo{\resultscore{.609}{.030}} & \hugo{\resultbest{.804}{.028}} \\
        \textcolor{\generalgraphcolor}{\rule{0.8mm}{1.8ex}}\,\hugo{GCC} & \hugo{\resultscore{.163}{.024}} & \hugo{\resultscore{.083}{.012}} & \hugo{\resultbest{.098}{.009}} & \hugo{\resultscore{.701}{.026}} & \hugo{\resultscore{.558}{.025}} & \hugo{\resultscore{.790}{.028}} \\
        \textcolor{\generalgraphcolor}{\rule{0.8mm}{1.8ex}}\,\hugo{OpenGraph} & \hugo{\resultscore{.121}{.019}} & \hugo{\resultscore{.081}{.010}} & \hugo{\resultscore{.079}{.007}} & \hugo{\resultscore{.704}{.012}} & \hugo{\resultscore{.576}{.004}} & \hugo{\resultscore{.732}{.033}} \\
        \textcolor{\generalgraphcolor}{\rule{0.8mm}{1.8ex}}\,\hugo{AnyGraph} & \hugo{\resultscore{.160}{.016}} & \hugo{\resultscore{.098}{.011}} & \hugo{\resultsecond{.096}{.009}} & \hugo{\resultscore{.703}{.012}} & \hugo{\resultscore{.586}{.008}} & \hugo{\resultsecond{.791}{.015}} \\
        \addlinespace[2pt]
        \textcolor{\dagcolor}{\rule{0.8mm}{1.8ex}}\,DAGNN & \resultsecond{.257}{.057} & \resultbest{.224}{.033} & \resultscore{.074}{.010} & \resultscore{.740}{.027} & \resultscore{.687}{.021} & \resultscore{.701}{.047} \\
        \textcolor{\dagcolor}{\rule{0.8mm}{1.8ex}}\,PACE & \resultscore{.212}{.018} & \resultscore{.170}{.027} & \hugo{\resultscore{.089}{.018}} & \resultscore{.716}{.009} & \resultscore{.681}{.021} & \hugo{\resultscore{.762}{.085}} \\
        \textcolor{\dagcolor}{\rule{0.8mm}{1.8ex}}\,DAGformer & \resultscore{.151}{.059} & \resultscore{.147}{.031} & \resultscore{.063}{.018} & \resultscore{.675}{.038} & \resultscore{.612}{.035} & \resultscore{.637}{.133} \\
        \bottomrule
    \end{tabular*}
\end{table}

\clearpage
\subsection{\texorpdfstring{\hugo{Statistical Comparisons}}{Statistical Comparisons}}\label{app:tr_stats}

\begin{figure}[H]
    \centering
    \includegraphics[width=\linewidth]{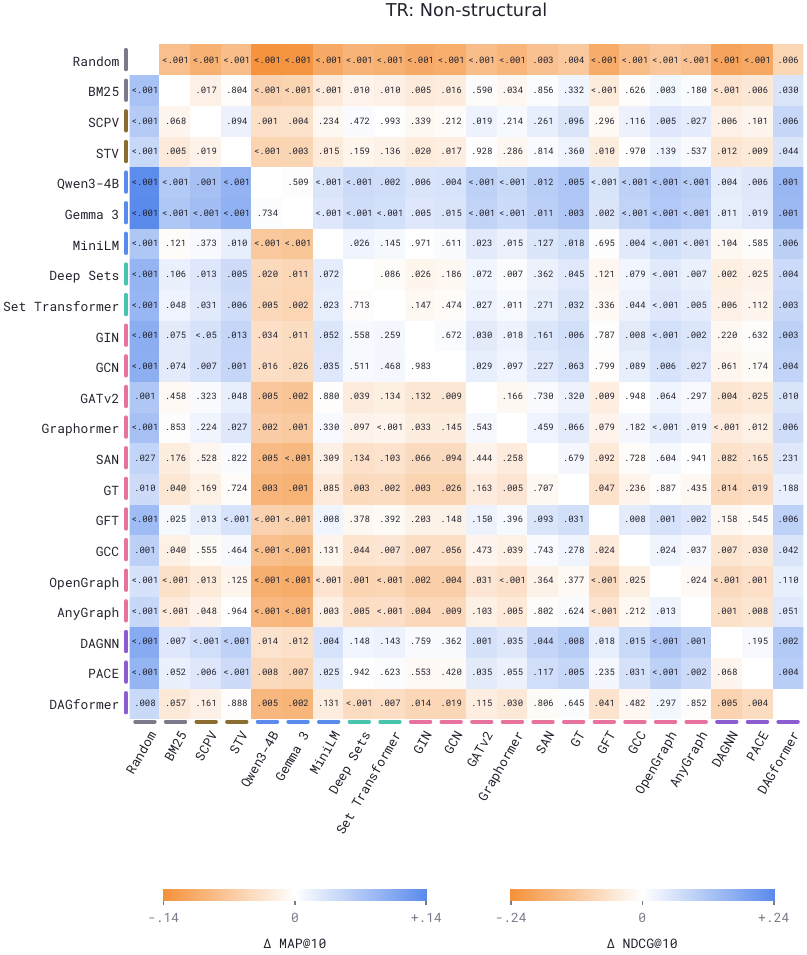}
    \caption{\hugo{\textbf{TR, non-structural queries.} The lower triangle reports MAP@10 comparisons and the upper triangle NDCG@10 comparisons. Values are two-sided paired $t$-test $p$-values across 5 seeds on the fixed test set. Color encodes the mean score difference (row minus column). Colored markers identify input formats as in Table~\ref{tab:overall-leaderboard}.}}
    \label{fig:stats-tr-nonstruct}
\end{figure}

\begin{figure}[H]
    \centering
    \includegraphics[width=\linewidth]{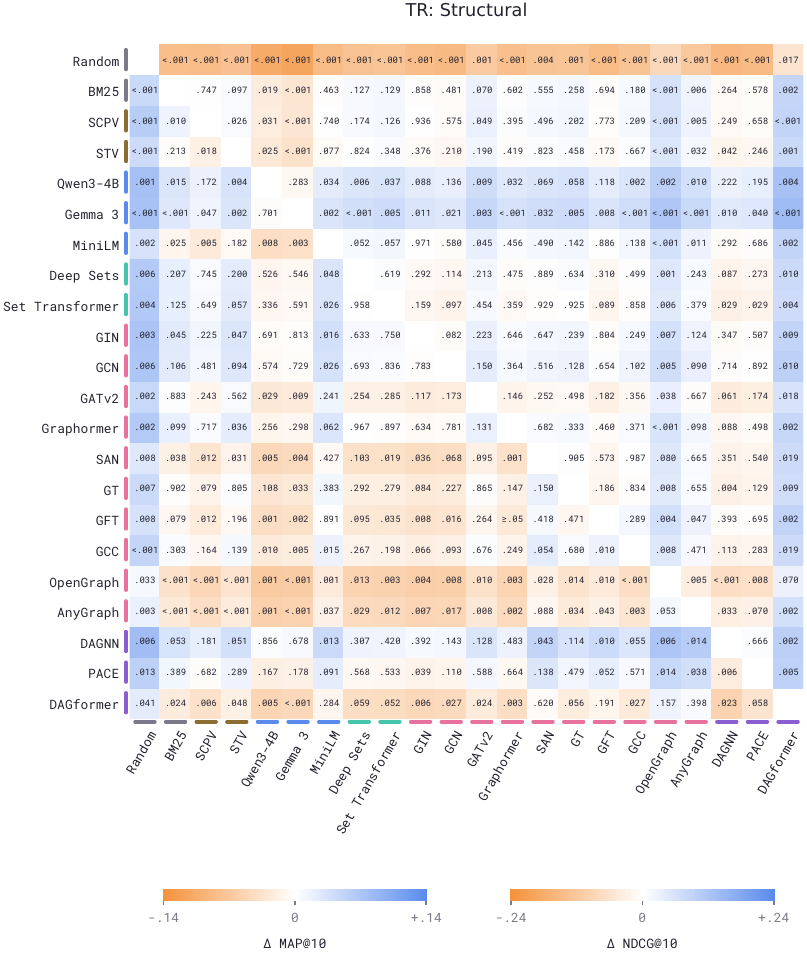}
    \caption{\hugo{\textbf{TR, structural queries.} The lower triangle reports MAP@10 comparisons and the upper triangle NDCG@10 comparisons. Values are two-sided paired $t$-test $p$-values across 5 seeds on the fixed test set. Color encodes the mean score difference (row minus column).}}
    \label{fig:stats-tr-struct}
\end{figure}

\begin{figure}[H]
    \centering
    \includegraphics[width=\linewidth]{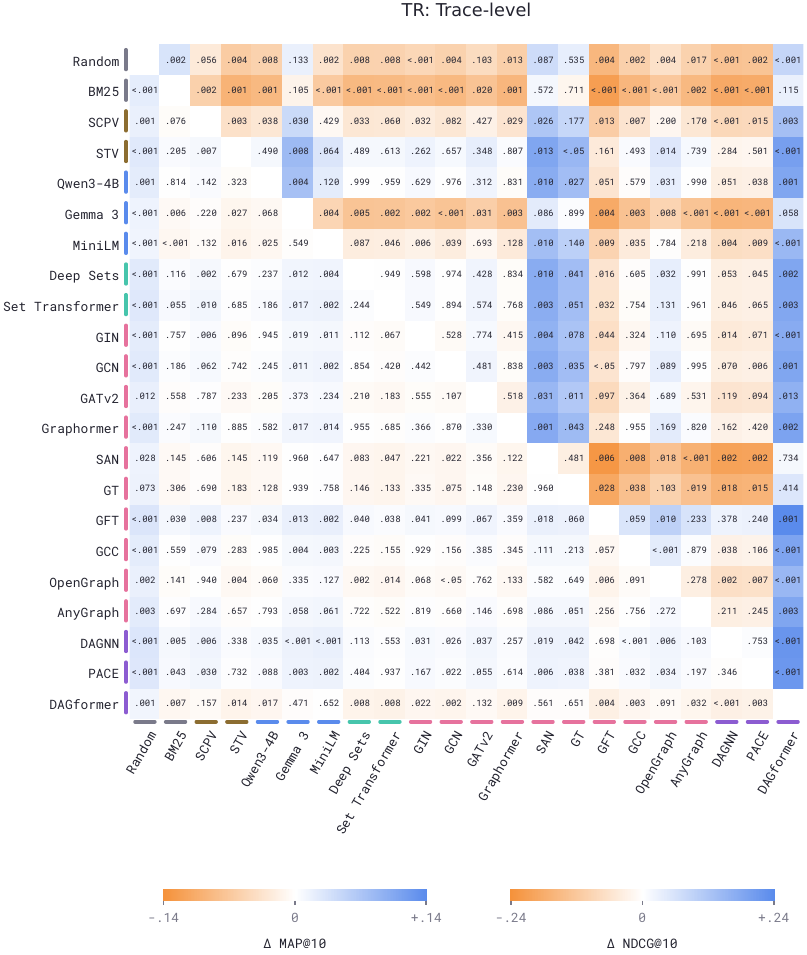}
    \caption{\hugo{\textbf{TR, trace-level queries.} The lower triangle reports MAP@10 comparisons and the upper triangle NDCG@10 comparisons. Values are two-sided paired $t$-test $p$-values across 5 seeds on the fixed test set. Color encodes the mean score difference (row minus column).}}
    \label{fig:stats-tr-trace}
\end{figure}

\hugo{Figures~\ref{fig:stats-tr-nonstruct}--\ref{fig:stats-tr-trace} report all pairwise tests at $B=1$ for the \hugo{20} encoders and the task-specific baselines.}

\clearpage

\clearpage
\clearpage

\subsection{Dataset distributions}\label{app:tr_dataset_distribution}

Table~\ref{tab:tr-dataset-statistics} reports the released query, corpus, and relevance-label counts separately for each relaxation budget. The union row deduplicates query and trace identifiers across budgets.

\begin{table}[H]
    \centering
    \small
    \setlength{\tabcolsep}{4pt}
    \caption{Iditarod-TR dataset statistics by relaxation budget. Counts combine the train and test partitions.}
    \label{tab:tr-dataset-statistics}
    \begin{tabular}{crrrrrrr}
        \toprule
        $B$ & \#Queries & \#Traces & \#Qrels & $\rel=0$ & $\rel=1$ & $\rel=2$ & $\rel=3$ \\
        \midrule
        1 & 3,857 & 24,946 & 786,778 & 168,730 & 287,603 & 267,379 & 63,066 \\
        3 & 2,264 & 20,131 & 347,843 & 11,795 & 43,600 & 241,217 & 51,231 \\
        \midrule
        Union & \trQueryCount & \trTraceCount & \trQrelCount & 180,525 & 331,203 & 508,596 & 114,297 \\
        \bottomrule
    \end{tabular}
\end{table}

\begin{figure}[H]
    \centering
    \includegraphics[width=0.95\linewidth]{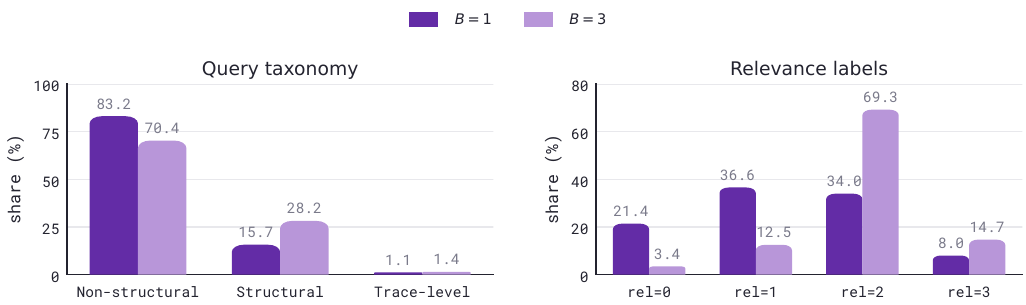}
    \caption{Iditarod-TR distributions by relaxation budget. Left: fraction of unique queries in each taxonomy. Right: fraction of query-trace pairs at each relevance level. Percentages are normalized independently within each budget, and relevance increases from $\rel=0$ to $\rel=3$.}
    \label{fig:tr-dataset-distributions}
\end{figure}

\paragraph{Representation-size calculation.}
From a sample of 24{,}946 traces, the serialized JSON representations occupy 1.17~GB in total, or 46.99~kB per trace on average. A Snappy-compressed Parquet encoding of the same fields occupies 304.27~MB in total, or 12.20~kB per trace. A 512-dimensional float32 embedding requires 2.048~kB per trace. The JSON-to-embedding ratio is $46.99 / 2.048 = 22.94$, reported as 23$\times$ in Section~\ref{sec:trace-retrieval}, while the Parquet-to-embedding ratio is $12.20 / 2.048 = 5.96$.

\section{Faulty Deployment Details}\label{app:fd_details}

\subsection{Benchmark Comparisons}\label{app:benchmark_comparisons}
\begin{table}[ht]
  \centering
  \small
  \caption{Comparison with anomaly detection benchmarks. 
  Service counts are comma-separated per system.}
  \label{tab:fd-comparison}
  \begin{tabular}{lcccc}
    \toprule
    Benchmark & Modality & Environment & Faults & \#Services \\
    \midrule
    RCAEval \citeyearpar{phamRCAEvalBenchmarkRoot2025}   & traces, time series, \& logs & Testbed & Injected & 12, 15, 64 \\
    TADBench \citeyearpar{sunComprehensiveBenchmarkEmpirical2025} & traces & Mixed & Injected & 29, 10, 10, 40, 37 \\
    OpenRCA \citeyearpar{xu2025openrca}          & traces, time series, \& logs & Real & Injected & 31, 6, 10 \\
    \midrule
    Iditarod-FD & traces \& time series & Real & Real & \fdServiceCountShort \\
    \bottomrule
  \end{tabular}
\end{table}

\subsection{Instance Construction}

\begin{figure}[H]
    \centering
    \includegraphics[width=\linewidth]{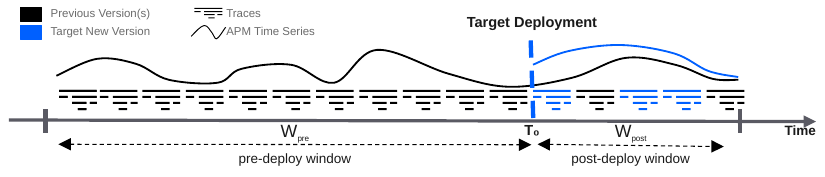}
    \caption{\textbf{Faulty Deployment instance construction.}
    Traces and APM time series are aligned at deployment time $T_0$ and partitioned by time and
    version into baseline-pre, baseline-post, and new-post cells.}
    \label{fig:fd-instance}
\end{figure}

\subsection{Three-cell FD architecture}

\begin{figure}[H]
    \centering
    \includegraphics[width=\linewidth]{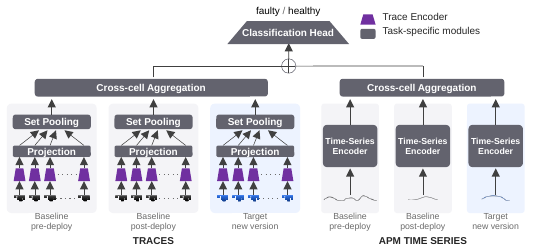}
    \caption{\textbf{Three-cell FD architecture.} Per-trace encoding, within-cell set pooling, and cross-cell aggregation produce $h_T$, which is combined with the APM time-series block $h_{\mathrm{TS}}$ for classification.}
    \label{fig:fd-architecture}
\end{figure}

\subsection{Tail-Exceedance Aggregation}

\paragraph{Numerical configuration.}
We set $\alpha_\ell=0.05$ and $\alpha_u=0.95$, yielding the 5th and 95th empirical quantiles of baseline-pre as the lower and upper reference thresholds. The baseline-pre cell is pooled into these two per-dimension quantiles and a reference scale. Each post-deployment cell is instead represented by its $K=64$ largest and $K=64$ smallest values per dimension.
The lower- and upper-tail rates are then averaged.

The denominator of each rate is the full cell size $N_c$, and comparisons use strict inequalities.
The baseline-pre cell provides the thresholds but contributes no separate block to $h_T$.

\paragraph{Straight-through gradients.}
Hard indicators prevent gradients from reaching a trainable trace encoder.
Let $\Delta^-_{c,n,j}=\ell_j-z_{c,n,j}$ and $\Delta^+_{c,n,j}=z_{c,n,j}-u_j$ denote signed distances into the lower and upper tails. For either tail, we use
\begin{equation}
    h=\mathbbm{1}[\Delta>0],
    \qquad
    s=\operatorname{sigmoid}\!\left(\frac{\Delta}{\tau\sigma_j}\right),
    \qquad
    \widetilde{h}=s+\operatorname{stopgrad}(h-s).
\end{equation}
Here, $\operatorname{stopgrad}(\cdot)$ is the identity in the forward pass and has zero derivative. Thus $\widetilde{h}=h$ in the forward pass, while its backward derivative is that of $s$. For trainable encoders, we set $\tau=0.1$.
The reference scale $\sigma_j$ is the per-dimension standard deviation in baseline-pre, lower-bounded for numerical stability and detached from the gradient graph.

\paragraph{Block dimensions and normalization.}
In the primary configuration, the shared projection maps every trace to 25 dimensions. Averaging the lower and upper rates leaves 25 coordinates per post-deployment cell, so concatenating new-post and baseline-post produces a 50-dimensional trace block.
In the primary multimodal experiments, the time-series branch uses no learned temporal encoder: it flattens and concatenates the aligned per-cell APM series and engineered scalar features, then applies standardization fitted on the training split. The trace and time-series blocks are concatenated before the binary classification head.

\subsection{Train/Test Splitting}\label{app:fd_split}

All four FD subtasks use the same deployment instances and split membership.
We reserve the final two weeks of the dataset for testing and enforce disjoint services across train and test.
Using the widest observation window, from one hour before to ten minutes after deployment, we exclude any instance whose window crosses the temporal boundary.
Shorter-horizon subtasks inherit this partition and differ only in the post-deployment evidence exposed to the model.

\subsection{Dataset distributions}

All four observation horizons share the same \fdInstanceCount{} labeled deployments, comprising \fdFaultyCount{} faulty and \fdHealthyCount{} healthy instances. At the widest 10-minute horizon, the active release contains \fdTraceCount{} unique traces, \fdNodeCount{} unique spans, and \fdEdgeCount{} parent-child edges across \fdServiceCount{} services. The median instance contains 1,022 traces and the 95th percentile contains 10,604.

\begin{figure}[H]
    \centering
    \includegraphics[width=0.58\linewidth]{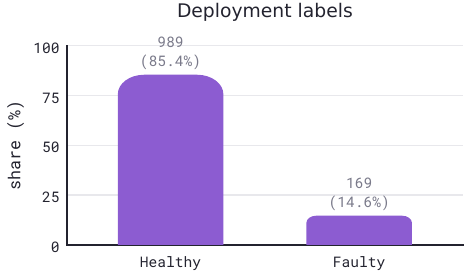}
    \caption{Iditarod-FD label distribution, shared by all four observation horizons.}
    \label{fig:fd-dataset-distributions}
\end{figure}

\subsection{Task-Specific Baselines}

\begin{itemize}
    \item \textbf{Majority.} Every instance receives the faulty-deployment prevalence measured on the training split.
    \item \textbf{Version-error delta.} Instances are scored by the difference between the new-post and baseline-post overall error rates.
    \item \textbf{Time-series-only.} The trace branch is removed, and the identity time-series encoder passes the three cells' error-rate series to the logistic head.
    \item \textbf{Trace-zero.} The multimodal architecture is retained, but every trace is represented by a 25-dimensional zero vector.
    \item \textbf{Trace-handcrafted.} Let a trace be $x=(V,E)$, with spans $V$ and parent-child edges $E$. Let $\mathcal{D}=\{0,1,2,3,4{+}\}$ denote the depth buckets and $\mathcal{A}$ the anonymized values taken directly by the span attribute \texttt{type} defined in Table~\ref{tab:released-span-schema}. The representation concatenates
    \[
        \begin{aligned}
            d_b(x)&=\frac{1}{|V|}\sum_{v\in V}\mathbbm{1}[\operatorname{bucket}(\operatorname{depth}(v))=b],
            && b\in\mathcal{D},\\
            p_a(x)&=\frac{1}{\max(1,|E|)}\sum_{(u,v)\in E}\mathbbm{1}[\operatorname{type}(u)=a],
            && a\in\mathcal{A}.
        \end{aligned}
    \]
    Their concatenation produces a parameter-free $(|\mathcal{D}|+|\mathcal{A}|)$-dimensional vector.
\end{itemize}

Trace-zero and Trace-handcrafted use the same Tail-exceedance aggregation and linear logistic head as the evaluated trace encoders.

\begingroup
\raggedbottom
\subsection{Extended Results}\label{app:fd_extended_results}

Tables~\ref{tab:fd-metric-trace-auprc} and~\ref{tab:fd-metric-trace-auroc} report the full threshold-free results for all \hugo{20} trace encoders and the task-specific references used in Section~\ref{sec:fd-results}.
As a control, Trace-zero differs from Time-series-only by at most $0.006$ AUPRC across observation windows, indicating that an uninformative trace branch leaves time-series-based performance essentially unchanged.

\begin{table}[H]
    \centering
    \caption{FD AUPRC results. Values are mean $\pm$ sample standard deviation over five seeds. \textbf{bold} = best, \underline{underline} = second-best.}
    \label{tab:fd-metric-trace-auprc}
    \scriptsize
    \setlength{\tabcolsep}{3pt}
    \begin{tabular*}{\linewidth}{@{\extracolsep{\fill}}lcccc}
        \toprule
        Model & FD-30s & FD-1m & FD-5m & FD-10m \\
        \midrule
        \multicolumn{5}{l}{\textit{Task-specific references}} \\
        Majority & \fdscore{.159}{.000} & \fdscore{.159}{.000} & \fdscore{.159}{.000} & \fdscore{.159}{.000} \\
        Version-error delta & \fdscore{.264}{.000} & \fdscore{.288}{.000} & \fdscore{.328}{.000} & \fdscore{.338}{.000} \\
        Time-series-only & \fdscore{.275}{.003} & \fdscore{.336}{.002} & \fdscore{.383}{.004} & \fdsecond{.453}{.002} \\
        \midrule
        \multicolumn{5}{l}{\textit{Trace + Time Series}} \\
        Trace-zero & \fdsecond{.281}{.010} & \fdsecond{.341}{.006} & \fdsecond{.386}{.002} & \fdscore{.451}{.006} \\
        Trace-handcrafted & \fdbest{.352}{.008} & \fdbest{.386}{.019} & \fdbest{.395}{.005} & \fdbest{.460}{.006} \\
        \addlinespace[2pt]
        \textcolor{\callpathcolor}{\rule{0.8mm}{1.8ex}}\,SCPV & \fdscore{.175}{.016} & \fdscore{.222}{.020} & \fdscore{.293}{.014} & \fdscore{.355}{.014} \\
        \textcolor{\callpathcolor}{\rule{0.8mm}{1.8ex}}\,STV & \fdscore{.203}{.018} & \fdscore{.209}{.010} & \fdscore{.273}{.009} & \fdscore{.343}{.019} \\
        \addlinespace[2pt]
        \textcolor{\lmcolor}{\rule{0.8mm}{1.8ex}}\,Qwen3-4B & \fdscore{.184}{.029} & \fdscore{.247}{.028} & \fdscore{.282}{.027} & \fdscore{.345}{.012} \\
        \textcolor{\lmcolor}{\rule{0.8mm}{1.8ex}}\,Gemma 3 & \fdscore{.202}{.034} & \fdscore{.282}{.061} & \fdscore{.285}{.029} & \fdscore{.334}{.032} \\
        \textcolor{\lmcolor}{\rule{0.8mm}{1.8ex}}\,MiniLM & \fdscore{.230}{.029} & \fdscore{.265}{.033} & \fdscore{.276}{.028} & \fdscore{.322}{.022} \\
        \addlinespace[2pt]
        \textcolor{\setbasedcolor}{\rule{0.8mm}{1.8ex}}\,Deep Sets & \fdscore{.218}{.015} & \fdscore{.245}{.024} & \fdscore{.287}{.008} & \fdscore{.364}{.006} \\
        \textcolor{\setbasedcolor}{\rule{0.8mm}{1.8ex}}\,Set Transformer & \fdscore{.249}{.017} & \fdscore{.274}{.027} & \fdscore{.293}{.039} & \fdscore{.362}{.025} \\
        \addlinespace[2pt]
        \textcolor{\mpnncolor}{\rule{0.8mm}{1.8ex}}\,GIN & \fdscore{.243}{.008} & \fdscore{.239}{.018} & \fdscore{.268}{.025} & \fdscore{.371}{.016} \\
        \textcolor{\mpnncolor}{\rule{0.8mm}{1.8ex}}\,GCN & \fdscore{.176}{.018} & \fdscore{.200}{.022} & \fdscore{.238}{.049} & \fdscore{.271}{.029} \\
        \textcolor{\mpnncolor}{\rule{0.8mm}{1.8ex}}\,GATv2 & \fdscore{.196}{.019} & \fdscore{.209}{.025} & \fdscore{.217}{.023} & \fdscore{.306}{.040} \\
        \textcolor{\graphtransformercolor}{\rule{0.8mm}{1.8ex}}\,Graphormer & \fdscore{.188}{.024} & \fdscore{.200}{.041} & \fdscore{.166}{.013} & \fdscore{.169}{.034} \\
        \textcolor{\graphtransformercolor}{\rule{0.8mm}{1.8ex}}\,SAN & \fdscore{.189}{.020} & \fdscore{.166}{.024} & \fdscore{.171}{.041} & \fdscore{.191}{.034} \\
        \textcolor{\graphtransformercolor}{\rule{0.8mm}{1.8ex}}\,GT & \fdscore{.235}{.024} & \fdscore{.309}{.011} & \fdscore{.339}{.021} & \fdscore{.409}{.012} \\
        \textcolor{\generalgraphcolor}{\rule{0.8mm}{1.8ex}}\,\hugo{GFT} & \hugo{\fdscore{.169}{.017}} & \hugo{\fdscore{.242}{.026}} & \hugo{\fdscore{.286}{.012}} & \hugo{\fdscore{.373}{.013}} \\
        \textcolor{\generalgraphcolor}{\rule{0.8mm}{1.8ex}}\,\hugo{GCC} & \hugo{\fdscore{.232}{.036}} & \hugo{\fdscore{.305}{.042}} & \hugo{\fdscore{.303}{.038}} & \hugo{\fdscore{.374}{.043}} \\
        \textcolor{\generalgraphcolor}{\rule{0.8mm}{1.8ex}}\,\hugo{OpenGraph} & \hugo{\fdscore{.258}{.033}} & \hugo{\fdscore{.278}{.029}} & \hugo{\fdscore{.321}{.016}} & \hugo{\fdscore{.398}{.019}} \\
        \textcolor{\generalgraphcolor}{\rule{0.8mm}{1.8ex}}\,\hugo{AnyGraph} & \hugo{\fdscore{.224}{.021}} & \hugo{\fdscore{.267}{.026}} & \hugo{\fdscore{.310}{.024}} & \hugo{\fdscore{.389}{.023}} \\
        \addlinespace[2pt]
        \textcolor{\dagcolor}{\rule{0.8mm}{1.8ex}}\,DAGNN & \fdscore{.206}{.029} & \fdscore{.230}{.035} & \fdscore{.223}{.023} & \fdscore{.281}{.023} \\
        \textcolor{\dagcolor}{\rule{0.8mm}{1.8ex}}\,PACE & \fdscore{.190}{.043} & \fdscore{.192}{.036} & \fdscore{.237}{.040} & \fdscore{.255}{.063} \\
        \textcolor{\dagcolor}{\rule{0.8mm}{1.8ex}}\,DAGformer & \fdscore{.227}{.064} & \fdscore{.242}{.042} & \fdscore{.330}{.046} & \fdscore{.309}{.026} \\
        \bottomrule
    \end{tabular*}
\end{table}

\begin{table}[H]
    \centering
    \caption{FD AUROC results. Values are mean $\pm$ sample standard deviation over five seeds. \textbf{bold} = best, \underline{underline} = second-best.}
    \label{tab:fd-metric-trace-auroc}
    \scriptsize
    \setlength{\tabcolsep}{3pt}
    \begin{tabular*}{\linewidth}{@{\extracolsep{\fill}}lcccc}
        \toprule
        Model & FD-30s & FD-1m & FD-5m & FD-10m \\
        \midrule
        \multicolumn{5}{l}{\textit{Task-specific references}} \\
        Majority & \fdscore{.500}{.000} & \fdscore{.500}{.000} & \fdscore{.500}{.000} & \fdscore{.500}{.000} \\
        Version-error delta & \fdscore{.651}{.000} & \fdscore{.675}{.000} & \fdscore{.683}{.000} & \fdscore{.699}{.000} \\
        Time-series-only & \fdsecond{.667}{.003} & \fdsecond{.677}{.003} & \fdsecond{.723}{.014} & \fdsecond{.738}{.002} \\
        \midrule
        \multicolumn{5}{l}{\textit{Trace + Time Series}} \\
        Trace-zero & \fdbest{.667}{.002} & \fdscore{.676}{.004} & \fdscore{.715}{.008} & \fdscore{.737}{.003} \\
        Trace-handcrafted & \fdscore{.662}{.003} & \fdbest{.777}{.015} & \fdbest{.741}{.003} & \fdbest{.759}{.002} \\
        \addlinespace[2pt]
        \textcolor{\callpathcolor}{\rule{0.8mm}{1.8ex}}\,SCPV & \fdscore{.559}{.036} & \fdscore{.586}{.024} & \fdscore{.622}{.018} & \fdscore{.676}{.021} \\
        \textcolor{\callpathcolor}{\rule{0.8mm}{1.8ex}}\,STV & \fdscore{.580}{.013} & \fdscore{.571}{.022} & \fdscore{.610}{.009} & \fdscore{.653}{.019} \\
        \addlinespace[2pt]
        \textcolor{\lmcolor}{\rule{0.8mm}{1.8ex}}\,Qwen3-4B & \fdscore{.562}{.056} & \fdscore{.607}{.023} & \fdscore{.636}{.024} & \fdscore{.653}{.032} \\
        \textcolor{\lmcolor}{\rule{0.8mm}{1.8ex}}\,Gemma 3 & \fdscore{.557}{.063} & \fdscore{.642}{.041} & \fdscore{.628}{.037} & \fdscore{.647}{.040} \\
        \textcolor{\lmcolor}{\rule{0.8mm}{1.8ex}}\,MiniLM & \fdscore{.597}{.031} & \fdscore{.617}{.031} & \fdscore{.608}{.043} & \fdscore{.628}{.011} \\
        \addlinespace[2pt]
        \textcolor{\setbasedcolor}{\rule{0.8mm}{1.8ex}}\,Deep Sets & \fdscore{.591}{.019} & \fdscore{.620}{.026} & \fdscore{.595}{.007} & \fdscore{.668}{.008} \\
        \textcolor{\setbasedcolor}{\rule{0.8mm}{1.8ex}}\,Set Transformer & \fdscore{.647}{.010} & \fdscore{.628}{.009} & \fdscore{.616}{.036} & \fdscore{.643}{.015} \\
        \addlinespace[2pt]
        \textcolor{\mpnncolor}{\rule{0.8mm}{1.8ex}}\,GIN & \fdscore{.640}{.006} & \fdscore{.624}{.023} & \fdscore{.571}{.028} & \fdscore{.662}{.026} \\
        \textcolor{\mpnncolor}{\rule{0.8mm}{1.8ex}}\,GCN & \fdscore{.524}{.059} & \fdscore{.557}{.051} & \fdscore{.570}{.040} & \fdscore{.583}{.045} \\
        \textcolor{\mpnncolor}{\rule{0.8mm}{1.8ex}}\,GATv2 & \fdscore{.549}{.031} & \fdscore{.573}{.026} & \fdscore{.540}{.024} & \fdscore{.591}{.039} \\
        \textcolor{\graphtransformercolor}{\rule{0.8mm}{1.8ex}}\,Graphormer & \fdscore{.556}{.026} & \fdscore{.566}{.050} & \fdscore{.520}{.044} & \fdscore{.497}{.078} \\
        \textcolor{\graphtransformercolor}{\rule{0.8mm}{1.8ex}}\,SAN & \fdscore{.516}{.040} & \fdscore{.479}{.073} & \fdscore{.503}{.078} & \fdscore{.495}{.057} \\
        \textcolor{\graphtransformercolor}{\rule{0.8mm}{1.8ex}}\,GT & \fdscore{.620}{.012} & \fdscore{.655}{.021} & \fdscore{.683}{.020} & \fdscore{.702}{.014} \\
        \textcolor{\generalgraphcolor}{\rule{0.8mm}{1.8ex}}\,\hugo{GFT} & \hugo{\fdscore{.529}{.028}} & \hugo{\fdscore{.605}{.050}} & \hugo{\fdscore{.599}{.025}} & \hugo{\fdscore{.665}{.030}} \\
        \textcolor{\generalgraphcolor}{\rule{0.8mm}{1.8ex}}\,\hugo{GCC} & \hugo{\fdscore{.622}{.048}} & \hugo{\fdscore{.634}{.029}} & \hugo{\fdscore{.645}{.037}} & \hugo{\fdscore{.646}{.061}} \\
        \textcolor{\generalgraphcolor}{\rule{0.8mm}{1.8ex}}\,\hugo{OpenGraph} & \hugo{\fdscore{.625}{.022}} & \hugo{\fdscore{.621}{.032}} & \hugo{\fdscore{.659}{.016}} & \hugo{\fdscore{.693}{.024}} \\
        \textcolor{\generalgraphcolor}{\rule{0.8mm}{1.8ex}}\,\hugo{AnyGraph} & \hugo{\fdscore{.613}{.030}} & \hugo{\fdscore{.632}{.043}} & \hugo{\fdscore{.634}{.034}} & \hugo{\fdscore{.709}{.026}} \\
        \addlinespace[2pt]
        \textcolor{\dagcolor}{\rule{0.8mm}{1.8ex}}\,DAGNN & \fdscore{.577}{.048} & \fdscore{.589}{.013} & \fdscore{.585}{.030} & \fdscore{.634}{.018} \\
        \textcolor{\dagcolor}{\rule{0.8mm}{1.8ex}}\,PACE & \fdscore{.522}{.051} & \fdscore{.528}{.062} & \fdscore{.586}{.067} & \fdscore{.598}{.055} \\
        \textcolor{\dagcolor}{\rule{0.8mm}{1.8ex}}\,DAGformer & \fdscore{.566}{.052} & \fdscore{.608}{.037} & \fdscore{.666}{.057} & \fdscore{.621}{.057} \\
        \bottomrule
    \end{tabular*}
\end{table}

\paragraph{Trace-only results.}
Tables~\ref{tab:fd-trace-only-auprc} and~\ref{tab:fd-trace-only-auroc} remove the time-series branch while retaining the same trace encoder, Tail-exceedance aggregation, and logistic head. This isolates the predictive signal available from traces alone.

\begin{table}[H]
    \centering
    \caption{Trace-only FD AUPRC results. Values are mean $\pm$ sample standard deviation over five seeds. \textbf{bold} = best, \underline{underline} = second-best.}
    \label{tab:fd-trace-only-auprc}
    \scriptsize
    \setlength{\tabcolsep}{3pt}
    \begin{tabular*}{\linewidth}{@{\extracolsep{\fill}}lcccc}
        \toprule
        Model & FD-30s & FD-1m & FD-5m & FD-10m \\
        \midrule
        Trace-zero & \fdscore{.159}{.000} & \fdscore{.159}{.000} & \fdscore{.159}{.000} & \fdscore{.159}{.000} \\
        Trace-handcrafted & \fdbest{.280}{.011} & \fdbest{.263}{.004} & \fdbest{.303}{.006} & \fdbest{.328}{.020} \\
        \midrule
        \textcolor{\callpathcolor}{\rule{0.8mm}{1.8ex}}\,SCPV & \fdscore{.137}{.007} & \fdscore{.148}{.009} & \fdscore{.176}{.022} & \fdscore{.204}{.012} \\
        \textcolor{\callpathcolor}{\rule{0.8mm}{1.8ex}}\,STV & \fdscore{.151}{.022} & \fdscore{.146}{.008} & \fdscore{.156}{.012} & \fdscore{.190}{.025} \\
        \addlinespace[2pt]
        \textcolor{\lmcolor}{\rule{0.8mm}{1.8ex}}\,Qwen3-4B & \fdscore{.163}{.010} & \fdscore{.192}{.011} & \fdscore{.174}{.025} & \fdscore{.175}{.027} \\
        \textcolor{\lmcolor}{\rule{0.8mm}{1.8ex}}\,Gemma 3 & \fdscore{.216}{.051} & \fdscore{.199}{.027} & \fdscore{.155}{.019} & \fdscore{.166}{.026} \\
        \textcolor{\lmcolor}{\rule{0.8mm}{1.8ex}}\,MiniLM & \fdscore{.187}{.030} & \fdscore{.175}{.017} & \fdscore{.155}{.021} & \fdscore{.182}{.042} \\
        \addlinespace[2pt]
        \textcolor{\setbasedcolor}{\rule{0.8mm}{1.8ex}}\,Deep Sets & \fdscore{.175}{.006} & \fdscore{.189}{.010} & \fdscore{.166}{.013} & \fdscore{.191}{.025} \\
        \textcolor{\setbasedcolor}{\rule{0.8mm}{1.8ex}}\,Set Transformer & \fdscore{.166}{.021} & \fdscore{.179}{.025} & \fdscore{.176}{.039} & \fdscore{.166}{.019} \\
        \addlinespace[2pt]
        \textcolor{\mpnncolor}{\rule{0.8mm}{1.8ex}}\,GIN & \fdscore{.176}{.009} & \fdscore{.189}{.006} & \fdscore{.155}{.010} & \fdscore{.185}{.018} \\
        \textcolor{\mpnncolor}{\rule{0.8mm}{1.8ex}}\,GCN & \fdscore{.162}{.014} & \fdscore{.173}{.009} & \fdscore{.179}{.035} & \fdscore{.179}{.017} \\
        \textcolor{\mpnncolor}{\rule{0.8mm}{1.8ex}}\,GATv2 & \fdscore{.159}{.017} & \fdscore{.172}{.023} & \fdscore{.170}{.013} & \fdscore{.169}{.023} \\
        \textcolor{\graphtransformercolor}{\rule{0.8mm}{1.8ex}}\,Graphormer & \fdscore{.198}{.026} & \hugo{\fdscore{.203}{.044}} & \fdscore{.211}{.020} & \fdsecond{.223}{.063} \\
        \textcolor{\graphtransformercolor}{\rule{0.8mm}{1.8ex}}\,SAN & \fdscore{.176}{.045} & \fdscore{.165}{.029} & \fdscore{.164}{.037} & \fdscore{.158}{.037} \\
        \textcolor{\graphtransformercolor}{\rule{0.8mm}{1.8ex}}\,GT & \fdscore{.187}{.040} & \fdscore{.195}{.035} & \fdsecond{.235}{.035} & \fdscore{.222}{.018} \\
        \textcolor{\generalgraphcolor}{\rule{0.8mm}{1.8ex}}\,\hugo{GFT} & \hugo{\fdscore{.144}{.015}} & \hugo{\fdscore{.159}{.019}} & \hugo{\fdscore{.178}{.011}} & \hugo{\fdscore{.202}{.021}} \\
        \textcolor{\generalgraphcolor}{\rule{0.8mm}{1.8ex}}\,\hugo{GCC} & \hugo{\fdscore{.204}{.036}} & \hugo{\fdscore{.193}{.010}} & \hugo{\fdscore{.214}{.030}} & \hugo{\fdscore{.220}{.039}} \\
        \textcolor{\generalgraphcolor}{\rule{0.8mm}{1.8ex}}\,\hugo{OpenGraph} & \hugo{\fdscore{.185}{.022}} & \hugo{\fdsecond{.234}{.072}} & \hugo{\fdscore{.230}{.022}} & \hugo{\fdscore{.194}{.034}} \\
        \textcolor{\generalgraphcolor}{\rule{0.8mm}{1.8ex}}\,\hugo{AnyGraph} & \hugo{\fdscore{.201}{.028}} & \hugo{\fdscore{.166}{.013}} & \hugo{\fdscore{.186}{.038}} & \hugo{\fdscore{.182}{.011}} \\
        \addlinespace[2pt]
        \textcolor{\dagcolor}{\rule{0.8mm}{1.8ex}}\,DAGNN & \fdscore{.190}{.021} & \fdscore{.200}{.020} & \fdscore{.214}{.058} & \fdscore{.213}{.029} \\
        \textcolor{\dagcolor}{\rule{0.8mm}{1.8ex}}\,PACE & \fdscore{.181}{.031} & \fdscore{.197}{.030} & \fdscore{.203}{.018} & \fdscore{.214}{.021} \\
        \textcolor{\dagcolor}{\rule{0.8mm}{1.8ex}}\,DAGformer & \fdsecond{.228}{.060} & \fdscore{.182}{.020} & \fdscore{.187}{.032} & \fdscore{.168}{.047} \\
        \bottomrule
    \end{tabular*}
\end{table}

\begin{table}[H]
    \centering
    \caption{Trace-only FD AUROC results. Values are mean $\pm$ sample standard deviation over five seeds. \textbf{bold} = best, \underline{underline} = second-best. Colors correspond to input formats~(cf. Table~\ref{tab:overall-leaderboard}).}
    \label{tab:fd-trace-only-auroc}
    \scriptsize
    \setlength{\tabcolsep}{3pt}
    \begin{tabular*}{\linewidth}{@{\extracolsep{\fill}}lcccc}
        \toprule
        Model & FD-30s & FD-1m & FD-5m & FD-10m \\
        \midrule
        Trace-zero & \fdscore{.500}{.000} & \fdscore{.500}{.000} & \fdscore{.500}{.000} & \fdscore{.500}{.000} \\
        Trace-handcrafted & \fdbest{.591}{.009} & \fdbest{.642}{.003} & \fdbest{.666}{.010} & \fdbest{.672}{.014} \\
        \midrule
        \textcolor{\callpathcolor}{\rule{0.8mm}{1.8ex}}\,SCPV & \fdscore{.400}{.025} & \fdscore{.446}{.032} & \fdscore{.489}{.042} & \fdscore{.547}{.041} \\
        \textcolor{\callpathcolor}{\rule{0.8mm}{1.8ex}}\,STV & \fdscore{.457}{.055} & \fdscore{.437}{.027} & \fdscore{.450}{.036} & \fdscore{.503}{.019} \\
        \addlinespace[2pt]
        \textcolor{\lmcolor}{\rule{0.8mm}{1.8ex}}\,Qwen3-4B & \fdscore{.502}{.019} & \fdscore{.526}{.028} & \fdscore{.487}{.031} & \fdscore{.502}{.075} \\
        \textcolor{\lmcolor}{\rule{0.8mm}{1.8ex}}\,Gemma 3 & \fdscore{.521}{.059} & \fdscore{.505}{.036} & \fdscore{.457}{.039} & \fdscore{.480}{.051} \\
        \textcolor{\lmcolor}{\rule{0.8mm}{1.8ex}}\,MiniLM & \fdscore{.513}{.061} & \fdscore{.485}{.045} & \fdscore{.468}{.053} & \fdscore{.487}{.039} \\
        \addlinespace[2pt]
        \textcolor{\setbasedcolor}{\rule{0.8mm}{1.8ex}}\,Deep Sets & \fdscore{.502}{.008} & \fdscore{.518}{.030} & \fdscore{.449}{.025} & \fdscore{.506}{.034} \\
        \textcolor{\setbasedcolor}{\rule{0.8mm}{1.8ex}}\,Set Transformer & \fdscore{.480}{.042} & \fdscore{.495}{.050} & \fdscore{.474}{.073} & \fdscore{.464}{.039} \\
        \addlinespace[2pt]
        \textcolor{\mpnncolor}{\rule{0.8mm}{1.8ex}}\,GIN & \fdscore{.512}{.015} & \fdscore{.492}{.014} & \fdscore{.435}{.020} & \fdscore{.486}{.028} \\
        \textcolor{\mpnncolor}{\rule{0.8mm}{1.8ex}}\,GCN & \fdscore{.478}{.035} & \fdscore{.472}{.048} & \fdscore{.479}{.049} & \fdscore{.475}{.040} \\
        \textcolor{\mpnncolor}{\rule{0.8mm}{1.8ex}}\,GATv2 & \fdscore{.453}{.040} & \fdscore{.454}{.025} & \fdscore{.462}{.016} & \fdscore{.431}{.031} \\
        \textcolor{\graphtransformercolor}{\rule{0.8mm}{1.8ex}}\,Graphormer & \fdscore{.554}{.043} & \hugo{\fdscore{.553}{.074}} & \fdscore{.562}{.039} & \hugo{\fdscore{.550}{.102}} \\
        \textcolor{\graphtransformercolor}{\rule{0.8mm}{1.8ex}}\,SAN & \fdscore{.474}{.062} & \fdscore{.462}{.083} & \fdscore{.469}{.087} & \fdscore{.427}{.055} \\
        \textcolor{\graphtransformercolor}{\rule{0.8mm}{1.8ex}}\,GT & \fdscore{.508}{.030} & \fdscore{.538}{.072} & \fdsecond{.575}{.041} & \fdscore{.524}{.021} \\
        \textcolor{\generalgraphcolor}{\rule{0.8mm}{1.8ex}}\,\hugo{GFT} & \hugo{\fdscore{.437}{.053}} & \hugo{\fdscore{.489}{.064}} & \hugo{\fdscore{.487}{.031}} & \hugo{\fdscore{.515}{.032}} \\
        \textcolor{\generalgraphcolor}{\rule{0.8mm}{1.8ex}}\,\hugo{GCC} & \hugo{\fdscore{.522}{.050}} & \hugo{\fdscore{.498}{.029}} & \hugo{\fdscore{.520}{.046}} & \hugo{\fdsecond{.566}{.072}} \\
        \textcolor{\generalgraphcolor}{\rule{0.8mm}{1.8ex}}\,\hugo{OpenGraph} & \hugo{\fdscore{.515}{.056}} & \hugo{\fdsecond{.574}{.097}} & \hugo{\fdscore{.562}{.059}} & \hugo{\fdscore{.538}{.064}} \\
        \textcolor{\generalgraphcolor}{\rule{0.8mm}{1.8ex}}\,\hugo{AnyGraph} & \hugo{\fdscore{.566}{.045}} & \hugo{\fdscore{.503}{.026}} & \hugo{\fdscore{.489}{.052}} & \hugo{\fdscore{.524}{.033}} \\
        \addlinespace[2pt]
        \textcolor{\dagcolor}{\rule{0.8mm}{1.8ex}}\,DAGNN & \fdscore{.513}{.036} & \fdscore{.547}{.031} & \fdscore{.517}{.056} & \fdscore{.536}{.026} \\
        \textcolor{\dagcolor}{\rule{0.8mm}{1.8ex}}\,PACE & \fdscore{.502}{.053} & \fdscore{.526}{.060} & \fdscore{.556}{.043} & \fdscore{.545}{.044} \\
        \textcolor{\dagcolor}{\rule{0.8mm}{1.8ex}}\,DAGformer & \fdsecond{.580}{.068} & \fdscore{.514}{.040} & \fdscore{.504}{.078} & \fdscore{.465}{.102} \\
        \bottomrule
    \end{tabular*}
\end{table}

\paragraph{Threshold-dependent metrics.}
For each run, the decision threshold is selected on the validation split to maximize F1 and then applied unchanged to the test split. Tables~\ref{tab:fd-threshold-metrics} and~\ref{tab:fd-trace-only-threshold-metrics} average each test metric across the four observation windows for each seed before aggregating across seeds.

\begin{table}[H]
    \centering
    \caption{Threshold-dependent Trace + Time Series FD results. For each seed, each metric is averaged across the four post-deployment windows. Values are mean $\pm$ sample standard deviation over five seeds. \textbf{bold} = best, \underline{underline} = second-best. Colors correspond to input formats~(cf. Table~\ref{tab:overall-leaderboard}).\looseness-1}
    \label{tab:fd-threshold-metrics}
    \scriptsize
    \setlength{\tabcolsep}{3pt}
    \begin{tabular*}{\linewidth}{@{\extracolsep{\fill}}lcccc}
        \toprule
        Model & Precision & Recall & F1 & Accuracy \\
        \midrule
        \multicolumn{5}{l}{\textit{Task-specific references}} \\
        Majority & \fdscore{.159}{.000} & \fdbest{1.000}{.000} & \fdscore{.274}{.000} & \fdscore{.159}{.000} \\
        Version-error delta & \fdscore{.437}{.000} & \fdscore{.201}{.000} & \fdscore{.206}{.000} & \fdscore{.808}{.000} \\
        Time-series-only & \fdscore{.422}{.025} & \fdscore{.199}{.004} & \fdscore{.244}{.002} & \fdsecond{.831}{.003} \\
        \midrule
        \multicolumn{5}{l}{\textit{Trace + Time Series}} \\
        Trace-zero & \fdscore{.421}{.016} & \fdscore{.214}{.037} & \fdscore{.252}{.027} & \fdbest{.831}{.004} \\
        Trace-handcrafted & \fdsecond{.460}{.033} & \fdscore{.338}{.021} & \fdbest{.373}{.013} & \fdscore{.828}{.007} \\
        \addlinespace[2pt]
        \textcolor{\callpathcolor}{\rule{0.8mm}{1.8ex}}\,SCPV & \fdscore{.335}{.011} & \fdscore{.192}{.026} & \fdscore{.221}{.018} & \fdscore{.781}{.014} \\
        \textcolor{\callpathcolor}{\rule{0.8mm}{1.8ex}}\,STV & \fdscore{.339}{.081} & \fdscore{.190}{.017} & \fdscore{.221}{.015} & \fdscore{.785}{.016} \\
        \addlinespace[2pt]
        \textcolor{\lmcolor}{\rule{0.8mm}{1.8ex}}\,Qwen3-4B & \fdscore{.328}{.035} & \fdscore{.263}{.080} & \fdscore{.247}{.042} & \fdscore{.758}{.037} \\
        \textcolor{\lmcolor}{\rule{0.8mm}{1.8ex}}\,Gemma 3 & \fdscore{.394}{.094} & \fdscore{.194}{.081} & \fdscore{.209}{.040} & \fdscore{.789}{.036} \\
        \textcolor{\lmcolor}{\rule{0.8mm}{1.8ex}}\,MiniLM & \fdscore{.348}{.044} & \fdscore{.201}{.049} & \fdscore{.233}{.027} & \fdscore{.796}{.027} \\
        \addlinespace[2pt]
        \textcolor{\setbasedcolor}{\rule{0.8mm}{1.8ex}}\,Deep Sets & \fdscore{.424}{.016} & \fdscore{.193}{.023} & \fdscore{.240}{.018} & \fdscore{.806}{.008} \\
        \textcolor{\setbasedcolor}{\rule{0.8mm}{1.8ex}}\,Set Transformer & \fdbest{.465}{.056} & \fdscore{.183}{.043} & \fdscore{.236}{.035} & \fdscore{.818}{.018} \\
        \addlinespace[2pt]
        \textcolor{\mpnncolor}{\rule{0.8mm}{1.8ex}}\,GIN & \fdscore{.403}{.043} & \fdscore{.172}{.041} & \fdscore{.227}{.041} & \fdscore{.817}{.005} \\
        \textcolor{\mpnncolor}{\rule{0.8mm}{1.8ex}}\,GCN & \fdscore{.243}{.044} & \fdscore{.303}{.033} & \fdscore{.232}{.034} & \fdscore{.688}{.034} \\
        \textcolor{\mpnncolor}{\rule{0.8mm}{1.8ex}}\,GATv2 & \fdscore{.278}{.040} & \fdscore{.296}{.035} & \fdscore{.237}{.034} & \fdscore{.713}{.020} \\
        \textcolor{\graphtransformercolor}{\rule{0.8mm}{1.8ex}}\,Graphormer & \fdscore{.178}{.026} & \fdscore{.596}{.279} & \fdscore{.245}{.041} & \fdscore{.468}{.180} \\
        \textcolor{\graphtransformercolor}{\rule{0.8mm}{1.8ex}}\,SAN & \fdscore{.191}{.021} & \fdscore{.607}{.240} & \fdscore{.241}{.031} & \fdscore{.456}{.164} \\
        \textcolor{\graphtransformercolor}{\rule{0.8mm}{1.8ex}}\,GT & \fdscore{.405}{.048} & \fdscore{.260}{.045} & \fdsecond{.297}{.028} & \fdscore{.812}{.012} \\
        \textcolor{\generalgraphcolor}{\rule{0.8mm}{1.8ex}}\,\hugo{GFT} & \hugo{\fdscore{.354}{.027}} & \hugo{\fdscore{.192}{.027}} & \hugo{\fdscore{.225}{.021}} & \hugo{\fdscore{.784}{.013}} \\
        \textcolor{\generalgraphcolor}{\rule{0.8mm}{1.8ex}}\,\hugo{GCC} & \hugo{\fdscore{.394}{.076}} & \hugo{\fdscore{.218}{.033}} & \hugo{\fdscore{.262}{.014}} & \hugo{\fdscore{.813}{.023}} \\
        \textcolor{\generalgraphcolor}{\rule{0.8mm}{1.8ex}}\,\hugo{OpenGraph} & \hugo{\fdscore{.425}{.058}} & \hugo{\fdscore{.232}{.023}} & \hugo{\fdscore{.280}{.025}} & \hugo{\fdscore{.813}{.013}} \\
        \textcolor{\generalgraphcolor}{\rule{0.8mm}{1.8ex}}\,\hugo{AnyGraph} & \hugo{\fdscore{.388}{.062}} & \hugo{\fdscore{.260}{.074}} & \hugo{\fdscore{.279}{.037}} & \hugo{\fdscore{.794}{.030}} \\
        \addlinespace[2pt]
        \textcolor{\dagcolor}{\rule{0.8mm}{1.8ex}}\,DAGNN & \fdscore{.260}{.031} & \fdscore{.325}{.015} & \fdscore{.276}{.025} & \fdscore{.724}{.033} \\
        \textcolor{\dagcolor}{\rule{0.8mm}{1.8ex}}\,PACE & \fdscore{.198}{.053} & \fdsecond{.768}{.116} & \fdscore{.262}{.008} & \fdscore{.357}{.110} \\
        \textcolor{\dagcolor}{\rule{0.8mm}{1.8ex}}\,DAGformer & \fdscore{.402}{.068} & \fdscore{.271}{.147} & \fdscore{.236}{.042} & \fdscore{.745}{.094} \\
        \bottomrule
    \end{tabular*}
\end{table}

\begin{table}[H]
    \centering
    \caption{Trace-only FD threshold-dependent results averaged across the four observation windows. For each seed, the threshold is selected on validation to maximize F1 and then applied to test. Values are mean $\pm$ sample standard deviation over five seeds. \textbf{bold} = best, \underline{underline} = second-best. Colors correspond to input formats~(cf. Table~\ref{tab:overall-leaderboard}).}
    \label{tab:fd-trace-only-threshold-metrics}
    \scriptsize
    \setlength{\tabcolsep}{3pt}
    \begin{tabular*}{\linewidth}{@{\extracolsep{\fill}}lcccc}
        \toprule
        Model & Precision & Recall & F1 & Accuracy \\
        \midrule
        Trace-zero & \fdscore{.159}{.000} & \fdbest{1.000}{.000} & \fdsecond{.274}{.000} & \fdscore{.159}{.000} \\
        Trace-handcrafted & \fdbest{.318}{.010} & \fdscore{.372}{.084} & \fdbest{.313}{.033} & \fdbest{.761}{.026} \\
        \midrule
        \textcolor{\callpathcolor}{\rule{0.8mm}{1.8ex}}\,SCPV & \fdscore{.163}{.017} & \fdscore{.619}{.168} & \fdscore{.246}{.025} & \fdscore{.421}{.098} \\
        \textcolor{\callpathcolor}{\rule{0.8mm}{1.8ex}}\,STV & \fdscore{.149}{.009} & \fdscore{.413}{.124} & \fdscore{.203}{.026} & \fdscore{.539}{.077} \\
        \addlinespace[2pt]
        \textcolor{\lmcolor}{\rule{0.8mm}{1.8ex}}\,Qwen3-4B & \fdscore{.158}{.012} & \fdscore{.325}{.116} & \fdscore{.197}{.046} & \hugo{\fdscore{.629}{.075}} \\
        \textcolor{\lmcolor}{\rule{0.8mm}{1.8ex}}\,Gemma 3 & \fdscore{.158}{.012} & \fdscore{.469}{.129} & \fdscore{.213}{.019} & \fdscore{.513}{.103} \\
        \textcolor{\lmcolor}{\rule{0.8mm}{1.8ex}}\,MiniLM & \fdscore{.150}{.014} & \fdscore{.422}{.093} & \fdscore{.209}{.019} & \fdscore{.543}{.067} \\
        \addlinespace[2pt]
        \textcolor{\setbasedcolor}{\rule{0.8mm}{1.8ex}}\,Deep Sets & \fdscore{.163}{.003} & \fdscore{.464}{.128} & \fdscore{.230}{.014} & \fdscore{.519}{.090} \\
        \textcolor{\setbasedcolor}{\rule{0.8mm}{1.8ex}}\,Set Transformer & \fdscore{.163}{.014} & \fdscore{.467}{.094} & \fdscore{.229}{.016} & \fdscore{.522}{.089} \\
        \addlinespace[2pt]
        \textcolor{\mpnncolor}{\rule{0.8mm}{1.8ex}}\,GIN & \fdscore{.167}{.016} & \fdscore{.410}{.029} & \fdscore{.212}{.010} & \fdscore{.552}{.032} \\
        \textcolor{\mpnncolor}{\rule{0.8mm}{1.8ex}}\,GCN & \fdscore{.152}{.012} & \fdscore{.412}{.085} & \fdscore{.214}{.015} & \fdscore{.531}{.066} \\
        \textcolor{\mpnncolor}{\rule{0.8mm}{1.8ex}}\,GATv2 & \fdscore{.142}{.011} & \fdscore{.464}{.106} & \fdscore{.210}{.016} & \fdscore{.467}{.065} \\
        \textcolor{\graphtransformercolor}{\rule{0.8mm}{1.8ex}}\,Graphormer & \hugo{\fdscore{.190}{.023}} & \fdscore{.660}{.149} & \fdscore{.270}{.034} & \fdscore{.464}{.138} \\
        \textcolor{\graphtransformercolor}{\rule{0.8mm}{1.8ex}}\,SAN & \fdscore{.157}{.015} & \hugo{\fdscore{.688}{.235}} & \fdscore{.244}{.017} & \fdscore{.350}{.189} \\
        \textcolor{\graphtransformercolor}{\rule{0.8mm}{1.8ex}}\,GT & \fdscore{.172}{.017} & \fdscore{.540}{.083} & \fdscore{.234}{.030} & \fdscore{.489}{.045} \\
        \textcolor{\generalgraphcolor}{\rule{0.8mm}{1.8ex}}\,\hugo{GFT} & \hugo{\fdscore{.157}{.019}} & \hugo{\fdscore{.350}{.084}} & \hugo{\fdscore{.209}{.028}} & \hugo{\fdscore{.594}{.056}} \\
        \textcolor{\generalgraphcolor}{\rule{0.8mm}{1.8ex}}\,\hugo{GCC} & \hugo{\fdsecond{.200}{.027}} & \hugo{\fdscore{.450}{.164}} & \hugo{\fdscore{.251}{.033}} & \hugo{\fdscore{.588}{.105}} \\
        \textcolor{\generalgraphcolor}{\rule{0.8mm}{1.8ex}}\,\hugo{OpenGraph} & \hugo{\fdscore{.168}{.010}} & \hugo{\fdsecond{.760}{.114}} & \hugo{\fdscore{.262}{.026}} & \hugo{\fdscore{.334}{.077}} \\
        \textcolor{\generalgraphcolor}{\rule{0.8mm}{1.8ex}}\,\hugo{AnyGraph} & \hugo{\fdscore{.173}{.012}} & \hugo{\fdscore{.329}{.073}} & \hugo{\fdscore{.212}{.020}} & \hugo{\fdsecond{.644}{.055}} \\
        \addlinespace[2pt]
        \textcolor{\dagcolor}{\rule{0.8mm}{1.8ex}}\,DAGNN & \fdscore{.166}{.010} & \fdscore{.386}{.102} & \fdscore{.220}{.015} & \fdscore{.586}{.077} \\
        \textcolor{\dagcolor}{\rule{0.8mm}{1.8ex}}\,PACE & \fdscore{.170}{.019} & \fdscore{.656}{.194} & \fdscore{.258}{.027} & \fdscore{.422}{.164} \\
        \textcolor{\dagcolor}{\rule{0.8mm}{1.8ex}}\,DAGformer & \fdscore{.156}{.014} & \fdscore{.588}{.115} & \fdscore{.216}{.010} & \fdscore{.438}{.093} \\
        \bottomrule
    \end{tabular*}
\end{table}

\endgroup

\clearpage
\subsection{\texorpdfstring{\hugo{Statistical Comparisons}}{Statistical Comparisons}}\label{app:fd_stats}

\begin{figure}[H]
    \centering
    \includegraphics[width=\linewidth]{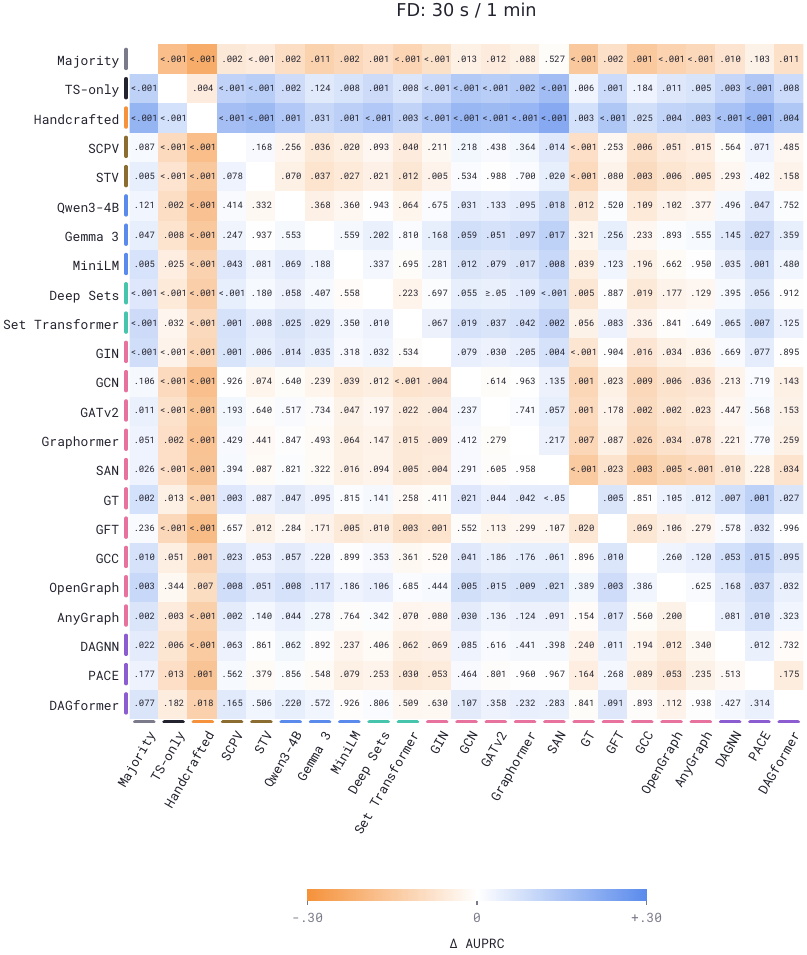}
    \caption{\hugo{\textbf{FD, early observation windows.} The lower triangle reports 30-s comparisons and the upper triangle 1-min comparisons. Values are two-sided paired $t$-test $p$-values across 5 seeds on the fixed test set. Color encodes the mean score difference (row minus column). Colored markers identify input formats as in Table~\ref{tab:overall-leaderboard}.}}
    \label{fig:stats-fd-early}
\end{figure}

\begin{figure}[H]
    \centering
    \includegraphics[width=\linewidth]{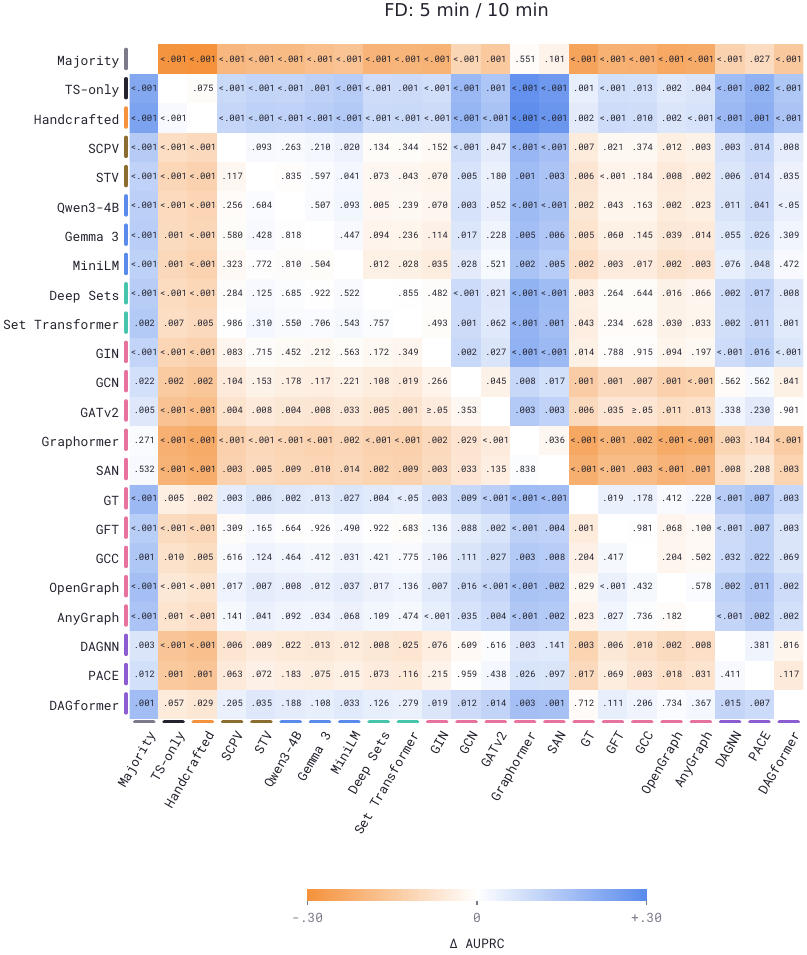}
    \caption{\hugo{\textbf{FD, later observation windows.} The lower triangle reports 5-min comparisons and the upper triangle 10-min comparisons. Values are two-sided paired $t$-test $p$-values across 5 seeds on the fixed test set. Color encodes the mean score difference (row minus column).}}
    \label{fig:stats-fd-later}
\end{figure}

\hugo{Figures~\ref{fig:stats-fd-early}--\ref{fig:stats-fd-later} report all pairwise AUPRC tests by observation window with the default aggregation. Table~\ref{tab:stats-fd-mean} compares the \hugo{20} encoders against Time-series-only and Trace-handcrafted on the 4-window mean.}

\clearpage

\clearpage
\begin{table}[H]
    \centering
    \caption{\hugo{\textbf{FD comparisons on mean AUPRC.} Two-sided paired $t$-test $p$-values across 5 seeds on the fixed test set. AUPRC is averaged across the 4 windows within each seed before testing. All \hugo{20} encoders score below both references. Colors correspond to input formats (Table~\ref{tab:overall-leaderboard}).}}
    \label{tab:stats-fd-mean}
    \small
    \setlength{\tabcolsep}{14pt}
    \renewcommand{\arraystretch}{1.02}
    \hugo{\begin{tabular}{@{}lcc@{}}
        \toprule
        & \multicolumn{2}{c}{$p$-value against reference} \\
        \cmidrule(l){2-3}
        Trace encoder & Time-series-only & Trace-handcrafted \\
        \midrule
        \textcolor{\callpathcolor}{\rule{0.8mm}{1.8ex}}\,SCPV & $8.9\times10^{-6}$ & $6.5\times10^{-6}$ \\
        \textcolor{\callpathcolor}{\rule{0.8mm}{1.8ex}}\,STV & $1.2\times10^{-5}$ & $1.0\times10^{-5}$ \\
        \addlinespace[2pt]
        \textcolor{\lmcolor}{\rule{0.8mm}{1.8ex}}\,Qwen3-4B & $2.7\times10^{-5}$ & $1.8\times10^{-5}$ \\
        \textcolor{\lmcolor}{\rule{0.8mm}{1.8ex}}\,Gemma 3 & $4.8\times10^{-4}$ & $1.4\times10^{-4}$ \\
        \textcolor{\lmcolor}{\rule{0.8mm}{1.8ex}}\,MiniLM & $7.1\times10^{-5}$ & $2.0\times10^{-5}$ \\
        \addlinespace[2pt]
        \textcolor{\setbasedcolor}{\rule{0.8mm}{1.8ex}}\,Deep Sets & $1.8\times10^{-5}$ & $5.8\times10^{-6}$ \\
        \textcolor{\setbasedcolor}{\rule{0.8mm}{1.8ex}}\,Set Transformer & $1.1\times10^{-3}$ & $1.8\times10^{-4}$ \\
        \addlinespace[2pt]
        \textcolor{\generalgraphcolor}{\rule{0.8mm}{1.8ex}}\,GIN & $1.2\times10^{-5}$ & $2.3\times10^{-5}$ \\
        \textcolor{\generalgraphcolor}{\rule{0.8mm}{1.8ex}}\,GCN & $2.0\times10^{-4}$ & $5.5\times10^{-5}$ \\
        \textcolor{\generalgraphcolor}{\rule{0.8mm}{1.8ex}}\,GATv2 & $1.5\times10^{-4}$ & $3.9\times10^{-5}$ \\
        \textcolor{\generalgraphcolor}{\rule{0.8mm}{1.8ex}}\,Graphormer & $2.0\times10^{-5}$ & $2.6\times10^{-6}$ \\
        \textcolor{\generalgraphcolor}{\rule{0.8mm}{1.8ex}}\,SAN & $1.9\times10^{-5}$ & $4.2\times10^{-6}$ \\
        \textcolor{\generalgraphcolor}{\rule{0.8mm}{1.8ex}}\,GT & $2.5\times10^{-4}$ & $4.8\times10^{-5}$ \\
        \textcolor{\generalgraphcolor}{\rule{0.8mm}{1.8ex}}\,\hugo{GFT} & \hugo{$3.2\times10^{-5}$} & \hugo{$2.1\times10^{-5}$} \\
        \textcolor{\generalgraphcolor}{\rule{0.8mm}{1.8ex}}\,\hugo{GCC} & \hugo{$3.4\times10^{-4}$} & \hugo{$1.9\times10^{-4}$} \\
        \textcolor{\generalgraphcolor}{\rule{0.8mm}{1.8ex}}\,\hugo{OpenGraph} & \hugo{$7.0\times10^{-4}$} & \hugo{$1.3\times10^{-4}$} \\
        \textcolor{\generalgraphcolor}{\rule{0.8mm}{1.8ex}}\,\hugo{AnyGraph} & \hugo{$7.0\times10^{-5}$} & \hugo{$5.0\times10^{-5}$} \\
        \addlinespace[2pt]
        \textcolor{\dagcolor}{\rule{0.8mm}{1.8ex}}\,DAGNN & $2.0\times10^{-5}$ & $2.0\times10^{-5}$ \\
        \textcolor{\dagcolor}{\rule{0.8mm}{1.8ex}}\,PACE & $5.9\times10^{-4}$ & $2.9\times10^{-4}$ \\
        \textcolor{\dagcolor}{\rule{0.8mm}{1.8ex}}\,DAGformer & $2.5\times10^{-3}$ & $9.2\times10^{-4}$ \\
        \bottomrule
    \end{tabular}}
\end{table}

\subsection{Time-Series-Only Variates and Predictors}\label{app:fd_metric_only}

We vary the input variates and predictor used by Time-series-only. The model reported in the main results uses an identity time-series encoder and a linear logistic head. We compare it with LightGBM under the same train/test split. Each predictor receives either all five released variates (hits, errors, and P50, P95, and P99 latency), only hits and errors, or the derived error-rate series.

\begin{table}[H]
    \centering
    \caption{\textbf{Time-series-only variates and predictors.} Mean AUPRC across the four FD observation windows $\pm$ sd over five seeds. Within each predictor, \textbf{bold} = best and \underline{underline} = second-best.}
    \label{tab:fd-metric-only-design}
    \small
    \setlength{\tabcolsep}{8pt}
    \begin{tabular}{lcc}
        \toprule
        Input time-series variates & LightGBM & Time-series-only \\
        \midrule
        All variates & \fdscore{.247}{.011} & \fdscore{.295}{.002} \\
        Hits + errors & \fdbest{.250}{.010} & \fdsecond{.342}{.003} \\
        Error rate & \fdsecond{.249}{.005} & \fdbest{.362}{.001} \\
        \bottomrule
    \end{tabular}
\end{table}

The error-rate configuration obtains the highest mean AUPRC for Time-series-only, which outperforms LightGBM for every tested input. This supports the configuration used in the main experiments.\looseness-1

\subsection{{Frontier LLM Evaluation}}\label{app:fd_frontier_llms}

We evaluate Claude Opus 5 and GPT-5.6 Sol on FD in two modes. In-context inference supplies the observations directly in the prompt and requests a faulty-deployment score. Agentic inference supplies paths to the data, which the model can inspect using tools before returning its score. Each mode is evaluated with time series and traces, time series alone, and traces alone.
\begin{table}[!htbp]
    \centering
    \caption[Frontier LLMs and Trace-handcrafted on FD.]{\textbf{Frontier LLMs and Trace-handcrafted on FD.} AUPRC is averaged across the four observation windows. Tokens and latency are per-instance averages with time series and traces. Token counts include input tokens for in-context inference and total tokens for agentic inference. Within each AUPRC column, \textbf{bold} = best and \underline{underline} = second-best.}
    \label{tab:fd-frontier-llms}
    \small
    \setlength{\tabcolsep}{4pt}
    \begin{tabular*}{\linewidth}{@{\extracolsep{\fill}}llcccrr@{}}
        \toprule
        & & \multicolumn{3}{c}{AUPRC} & \multicolumn{2}{c}{Average per instance} \\
        \cmidrule(lr){3-5}\cmidrule(lr){6-7}
        Model & Mode & \shortstack{Time series\\+ traces} & \shortstack{Time series\\only} & \shortstack{Traces\\only} & Tokens & Latency \\
        \midrule
        Claude Opus 5 & In-context & .328 & \underline{.379} & .161 & 629.2k & 27\,s \\
        GPT-5.6 Sol & In-context & \underline{.361} & .366 & .182 & 528.0k & 12\,s \\
        \addlinespace[3pt]
        Claude Opus 5 & Agentic & .303 & \textbf{.383} & .199 & 99.7k & 54\,s \\
        GPT-5.6 Sol & Agentic & .296 & .364 & \underline{.203} & 112.4k & 73\,s \\
        \midrule
        Trace-handcrafted & Representation & \textbf{.398} & .362 & \textbf{.294} & -- & 7\,ms \\
        \bottomrule
    \end{tabular*}
\end{table}

On time series alone, the LLMs achieve 0.364--0.383 AUPRC, compared with 0.362 for the trained Time-series-only baseline. Adding traces does not improve either LLM's score in either mode. With traces alone, all four configurations underperform Trace-handcrafted (Table~\ref{tab:fd-trace-only-auprc}). The highest combined-input LLM score is 0.361, compared with 0.398 for Trace-handcrafted with Tail-exceedance (Figure~\ref{fig:fd-main-results}). Agentic inference uses fewer reported tokens but takes longer for both models, averaging 54--73 seconds per instance compared with 12--27 seconds for in-context inference. By comparison, Trace-handcrafted requires only 7\,ms per instance, illustrating the potential of compact and efficient trace representations for low-latency deployment monitoring.

\section{Intrinsic Task Details}
\label{app:intrinsic_details}

\begin{figure}[h]
    \centering
    \includegraphics[width=0.60\linewidth]{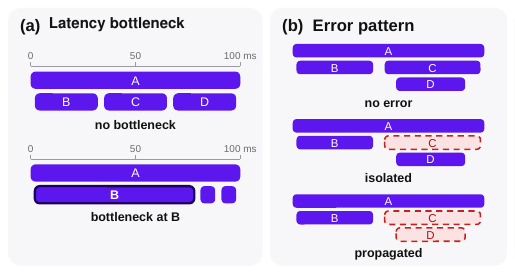}
    \caption{\textbf{The two intrinsic tasks, one example trace per label.}}
    \label{fig:intrinsic}
\end{figure}

\subsection{Dataset Statistics}
\label{app:intrinsic_stat_split}

LB contains \lbTraceCount{} labeled traces, comprising \lbNoBottleneckCount{} \emph{no bottleneck} and \lbHasBottleneckCount{} \emph{has bottleneck} examples. EP contains \epTraceCount{} labeled traces, comprising \epNoErrorCount{} \emph{no error}, \epIsolatedCount{} \emph{isolated}, and \epPropagatedCount{} \emph{propagated} examples. Each source is split independently by root service, with no root service shared between train and test. Table~\ref{tab:intrinsic-dataset-statistics} gives the source-level graph and split statistics.
\begin{table}[H]
    \centering
    \small
    \setlength{\tabcolsep}{4pt}
    \caption{Intrinsic-task dataset statistics by source. Train and test counts refer to labeled traces.}
    \label{tab:intrinsic-dataset-statistics}
    \begin{tabular}{llrrrrr}
        \toprule
        Task & Source & \#Traces & \#Spans & \#Edges & Train & Test \\
        \midrule
        LB & \iditarodCorpusName{} & 9,735 & 144,090 & 134,355 & 7,788 & 1,947 \\
        LB & Uber & 6,020 & 1,528,009 & 1,521,989 & 4,816 & 1,204 \\
        \midrule
        EP & \iditarodCorpusName{} & 20,000 & 549,433 & 529,433 & 16,000 & 4,000 \\
        EP & Uber & 19,000 & 2,825,653 & 2,806,653 & 15,200 & 3,800 \\
        \bottomrule
    \end{tabular}
\end{table}

\begin{figure}[H]
    \centering
    \includegraphics[width=0.95\linewidth]{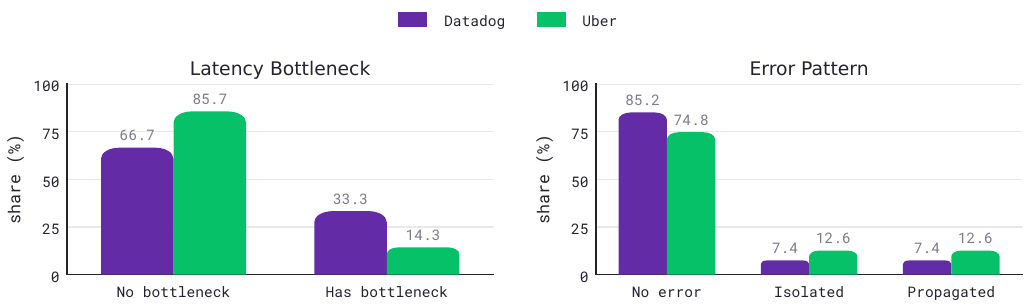}
    \caption{Intrinsic-task label distributions by source. Percentages are normalized independently within each task and source.}
    \label{fig:intrinsic-dataset-distributions}
\end{figure}

\subsection{Latency Bottleneck}

We derive the latency-bottleneck label from the critical path of each trace. Following CRISP, the critical path identifies the sequence of dependent computations that determines end-to-end latency \citep{zhangCRISPCriticalPath2022}. We use the recursive single-trace construction in CRISP's Listing~1. At each span, its children are sorted by decreasing end time. The last-finishing child is selected first. The remaining children are then selected in that order only when they finish before the previously selected child starts. The same procedure is applied recursively to every selected child. Our implementation uses the exact happens-before relation, $\operatorname{end}(c)\leq\operatorname{start}(c')$.

Let $\mathcal{P}(x)$ denote the resulting critical-path spans of trace $x$, let $r$ be its root span, let $d(s)$ be the duration of span $s$, and let $\operatorname{ch}(s)$ be its direct children. CRISP associates each critical-path span with an inclusive time, its wall-clock duration, and an exclusive time, the critical-path time not attributed to its selected callees. In our implementation, the exclusive time of $s\in\mathcal{P}(x)$ is
\begin{equation}
    e_x(s)=d(s)-\sum_{c\in\operatorname{ch}(s)\cap\mathcal{P}(x)}d(c).
\end{equation}
These exclusive times partition the root duration, so $\sum_{s\in\mathcal{P}(x)}e_x(s)=d(r)$. The root itself is not a bottleneck candidate. We measure the largest non-root contribution as
\begin{equation}
    \kappa(x)=\frac{\max_{s\in\mathcal{P}(x)\setminus\{r\}} e_x(s)}{d(r)},
\end{equation}
and assign
\begin{equation}
    y_{\mathrm{lat}}(x)=
    \begin{cases}
        \textsc{has bottleneck}, & \kappa(x)>0.5,\\
        \textsc{no bottleneck}, & \text{otherwise}.
    \end{cases}
\end{equation}
Because the exclusive times sum to $d(r)$, the strict threshold at $0.5$ is equivalent to requiring one non-root span to contribute more exclusive time than all remaining critical-path spans combined.

\subsection{Error Pattern}

Let $L(x)$ be the longest consecutive run of error-status spans along any parent chain in trace $x$. The label is \emph{no error} when $L(x)=0$, \emph{isolated} when $L(x)=1$, and \emph{propagated} when $L(x)\geq2$. Thus propagation requires at least one error-status span whose direct parent also has error status. Errors separated by a non-error span do not form one propagated chain.

\subsection{Extended Results}\label{app:intrinsic_extended_results}

\textbf{Task-specific baselines.} Majority assigns every trace the empirical class-prior vector of the training source. EP additionally includes Error count, a single-feature logistic classifier based on the number of error-status spans. LB includes Span count and Max duration, single-feature logistic classifiers based on the number of spans and $\log(1+d_{\max})$, where $d_{\max}$ is the maximum span duration. Each scalar feature is standardized on the training data, and the logistic classifiers use class-balanced training.\looseness-1

EP is a three-class task. Table~\ref{tab:ep-primary-results} reports Macro AUPRC and Macro AUROC for every source pair. Table~\ref{tab:ep-threshold-results} additionally reports Macro Precision, Macro Recall, Macro F1, and accuracy, averaging each seed across the four source pairs before computing summary statistics.
\begin{table}[H]
    \centering
    \caption{EP results across trace sources. Arrows indicate train--test source pairs. Values are mean $\pm$ sample standard deviation over five seeds. \textbf{bold} = best, \underline{underline} = second-best.}
    \label{tab:ep-primary-results}
    \scriptsize
    \setlength{\tabcolsep}{2pt}
    \resizebox{\linewidth}{!}{%
    \begin{tabular}{lcccccccc}
        \toprule
        & \multicolumn{4}{c}{Macro AUPRC} & \multicolumn{4}{c}{Macro AUROC} \\
        \cmidrule(lr){2-5}\cmidrule(lr){6-9}
        Model & Datadog$\to$Datadog & Datadog$\to$Uber & Uber$\to$Datadog & Uber$\to$Uber
        & Datadog$\to$Datadog & Datadog$\to$Uber & Uber$\to$Datadog & Uber$\to$Uber \\
        \midrule
        \multicolumn{9}{l}{\textit{Baselines}} \\
        Majority & \resultscore{.333}{.000} & \resultscore{.333}{.000} & \resultscore{.333}{.000} & \resultscore{.333}{.000} & \resultscore{.500}{.000} & \resultscore{.500}{.000} & \resultscore{.500}{.000} & \resultscore{.500}{.000} \\
        Error count & \resultscore{.667}{.000} & \resultscore{.667}{.000} & \resultscore{.667}{.000} & \resultscore{.667}{.000} & \resultscore{.973}{.000} & \resultscore{.952}{.000} & \resultbest{.973}{.000} & \resultscore{.952}{.000} \\
        \midrule
        \textcolor{\callpathcolor}{\rule{0.8mm}{1.8ex}}\,SCPV & \resultscore{.333}{.000} & \resultscore{.333}{.000} & \resultscore{.333}{.000} & \resultscore{.333}{.000} & \resultscore{.499}{.002} & \resultscore{.500}{.000} & \resultscore{.500}{.000} & \resultscore{.500}{.000} \\
        \textcolor{\callpathcolor}{\rule{0.8mm}{1.8ex}}\,STV & \resultscore{.333}{.000} & \resultscore{.333}{.000} & \resultscore{.333}{.000} & \resultscore{.333}{.000} & \resultscore{.495}{.011} & \resultscore{.500}{.000} & \resultscore{.500}{.000} & \resultscore{.500}{.000} \\
        \addlinespace[2pt]
        \textcolor{\lmcolor}{\rule{0.8mm}{1.8ex}}\,Qwen3-4B & \resultscore{.754}{.020} & \resultscore{.552}{.019} & \resultscore{.562}{.009} & \resultscore{.706}{.005} & \resultscore{.975}{.002} & \resultscore{.859}{.016} & \resultscore{.858}{.011} & \resultscore{.929}{.005} \\
        \textcolor{\lmcolor}{\rule{0.8mm}{1.8ex}}\,Gemma 3 & \resultscore{.577}{.002} & \resultscore{.374}{.001} & \resultscore{.507}{.001} & \resultscore{.453}{.001} & \resultscore{.899}{.001} & \resultscore{.568}{.001} & \resultscore{.774}{.002} & \resultscore{.682}{.001} \\
        \textcolor{\lmcolor}{\rule{0.8mm}{1.8ex}}\,MiniLM & \resultscore{.455}{.002} & \resultscore{.375}{.006} & \resultscore{.381}{.000} & \resultscore{.390}{.000} & \resultscore{.774}{.005} & \resultscore{.585}{.010} & \resultscore{.600}{.000} & \resultscore{.602}{.000} \\
        \addlinespace[2pt]
        \textcolor{\setbasedcolor}{\rule{0.8mm}{1.8ex}}\,Deep Sets & \resultscore{.525}{.076} & \resultscore{.364}{.036} & \resultscore{.551}{.065} & \resultscore{.871}{.072} & \resultscore{.732}{.070} & \resultscore{.526}{.092} & \resultscore{.787}{.091} & \resultbest{.965}{.036} \\
        \textcolor{\setbasedcolor}{\rule{0.8mm}{1.8ex}}\,Set Transformer & \resultscore{.712}{.082} & \resultscore{.641}{.099} & \resultscore{.338}{.016} & \resultscore{.459}{.098} & \resultscore{.931}{.091} & \resultscore{.903}{.082} & \resultscore{.487}{.069} & \resultscore{.684}{.062} \\
        \addlinespace[2pt]
        \textcolor{\mpnncolor}{\rule{0.8mm}{1.8ex}}\,GIN & \resultscore{.563}{.139} & \resultscore{.354}{.018} & \resultscore{.614}{.101} & \resultscore{.634}{.151} & \resultscore{.746}{.137} & \resultscore{.522}{.060} & \resultscore{.725}{.096} & \resultscore{.827}{.099} \\
        \textcolor{\mpnncolor}{\rule{0.8mm}{1.8ex}}\,GCN & \resultscore{.553}{.048} & \resultscore{.413}{.047} & \resultscore{.579}{.087} & \resultscore{.828}{.034} & \resultscore{.824}{.061} & \resultscore{.624}{.068} & \resultscore{.749}{.079} & \resultscore{.926}{.021} \\
        \textcolor{\mpnncolor}{\rule{0.8mm}{1.8ex}}\,GATv2 & \resultscore{.716}{.082} & \resultscore{.663}{.135} & \resultscore{.623}{.124} & \resultscore{.853}{.031} & \resultscore{.914}{.032} & \resultscore{.867}{.072} & \resultscore{.806}{.106} & \resultscore{.928}{.019} \\
        \textcolor{\graphtransformercolor}{\rule{0.8mm}{1.8ex}}\,Graphormer & \resultscore{.656}{.056} & \resultscore{.669}{.096} & \resultscore{.619}{.146} & \resultscore{.761}{.173} & \resultscore{.900}{.075} & \resultscore{.872}{.115} & \resultscore{.841}{.181} & \resultscore{.875}{.155} \\
        \textcolor{\graphtransformercolor}{\rule{0.8mm}{1.8ex}}\,SAN & \resultscore{.383}{.016} & \resultscore{.403}{.006} & \resultscore{.398}{.035} & \resultscore{.446}{.098} & \resultscore{.652}{.059} & \resultscore{.587}{.009} & \resultscore{.640}{.055} & \resultscore{.628}{.086} \\
        \textcolor{\graphtransformercolor}{\rule{0.8mm}{1.8ex}}\,GT & \resultscore{.462}{.053} & \resultscore{.376}{.066} & \resultscore{.352}{.021} & \resultscore{.479}{.048} & \resultscore{.711}{.072} & \resultscore{.510}{.066} & \resultscore{.532}{.065} & \resultscore{.728}{.039} \\
        \textcolor{\generalgraphcolor}{\rule{0.8mm}{1.8ex}}\,\hugo{GFT} & \hugo{\resultscore{.510}{.001}} & \hugo{\resultscore{.386}{.001}} & \hugo{\resultscore{.415}{.002}} & \hugo{\resultscore{.450}{.005}} & \hugo{\resultscore{.829}{.002}} & \hugo{\resultscore{.562}{.002}} & \hugo{\resultscore{.632}{.005}} & \hugo{\resultscore{.669}{.006}} \\
        \textcolor{\generalgraphcolor}{\rule{0.8mm}{1.8ex}}\,\hugo{GCC} & \hugo{\resultscore{.386}{.001}} & \hugo{\resultscore{.349}{.003}} & \hugo{\resultscore{.432}{.001}} & \hugo{\resultscore{.391}{.004}} & \hugo{\resultscore{.649}{.002}} & \hugo{\resultscore{.462}{.006}} & \hugo{\resultscore{.674}{.000}} & \hugo{\resultscore{.630}{.006}} \\
        \textcolor{\generalgraphcolor}{\rule{0.8mm}{1.8ex}}\,\hugo{OpenGraph} & \hugo{\resultscore{.368}{.003}} & \hugo{\resultscore{.339}{.005}} & \hugo{\resultscore{.343}{.004}} & \hugo{\resultscore{.361}{.006}} & \hugo{\resultscore{.604}{.012}} & \hugo{\resultscore{.503}{.010}} & \hugo{\resultscore{.516}{.010}} & \hugo{\resultscore{.545}{.008}} \\
        \textcolor{\generalgraphcolor}{\rule{0.8mm}{1.8ex}}\,\hugo{AnyGraph} & \hugo{\resultscore{.376}{.004}} & \hugo{\resultscore{.357}{.001}} & \hugo{\resultscore{.378}{.002}} & \hugo{\resultscore{.403}{.001}} & \hugo{\resultscore{.649}{.008}} & \hugo{\resultscore{.553}{.002}} & \hugo{\resultscore{.604}{.007}} & \hugo{\resultscore{.627}{.001}} \\
        \addlinespace[2pt]
        \textcolor{\dagcolor}{\rule{0.8mm}{1.8ex}}\,DAGNN & \resultbest{.957}{.032} & \resultbest{.999}{.002} & \resultbest{.876}{.056} & \resultbest{.941}{.048} & \resultbest{.992}{.007} & \resultbest{1.000}{.000} & \resultsecond{.955}{.023} & \resultscore{.964}{.031} \\
        \textcolor{\dagcolor}{\rule{0.8mm}{1.8ex}}\,PACE & \resultsecond{.785}{.085} & \resultsecond{.764}{.087} & \resultscore{.697}{.146} & \resultsecond{.908}{.046} & \resultsecond{.976}{.012} & \resultsecond{.954}{.017} & \resultscore{.917}{.059} & \resultsecond{.964}{.024} \\
        \textcolor{\dagcolor}{\rule{0.8mm}{1.8ex}}\,DAGformer & \resultscore{.720}{.064} & \resultscore{.535}{.096} & \resultsecond{.718}{.105} & \resultscore{.733}{.096} & \resultscore{.921}{.015} & \resultscore{.784}{.120} & \resultscore{.929}{.053} & \resultscore{.925}{.042} \\
        \bottomrule
    \end{tabular}}
\end{table}

\begin{table}[H]
    \centering
    \caption{EP threshold-dependent results. For each seed, metrics are averaged across the four train--test source pairs. Values are mean $\pm$ sample standard deviation over five seeds. \textbf{bold} = best, \underline{underline} = second-best.}
    \label{tab:ep-threshold-results}
    \scriptsize
    \setlength{\tabcolsep}{4pt}
    \begin{tabular*}{\linewidth}{@{\extracolsep{\fill}}lcccc}
        \toprule
        Model & Macro Precision & Macro Recall & Macro F1 & Accuracy \\
        \midrule
        \multicolumn{5}{@{}l}{\textit{Baselines}} \\
        Majority & \resultscore{.267}{.000} & \resultscore{.333}{.000} & \resultscore{.296}{.000} & \resultscore{.800}{.000} \\
        Error count & \resultscore{.583}{.000} & \resultscore{.667}{.000} & \resultscore{.572}{.000} & \resultsecond{.900}{.000} \\
        \midrule
        \textcolor{\callpathcolor}{\rule{0.8mm}{1.8ex}}\,SCPV & \resultscore{.127}{.098} & \resultscore{.333}{.000} & \resultscore{.155}{.099} & \resultscore{.380}{.293} \\
        \textcolor{\callpathcolor}{\rule{0.8mm}{1.8ex}}\,STV & \resultscore{.173}{.052} & \resultscore{.333}{.000} & \resultscore{.202}{.053} & \resultscore{.520}{.157} \\
        \addlinespace[2pt]
        \textcolor{\lmcolor}{\rule{0.8mm}{1.8ex}}\,Qwen3-4B & \resultscore{.647}{.045} & \resultscore{.653}{.012} & \resultscore{.595}{.029} & \resultscore{.842}{.019} \\
        \textcolor{\lmcolor}{\rule{0.8mm}{1.8ex}}\,Gemma 3 & \resultscore{.465}{.007} & \resultscore{.469}{.008} & \resultscore{.356}{.011} & \resultscore{.549}{.014} \\
        \textcolor{\lmcolor}{\rule{0.8mm}{1.8ex}}\,MiniLM & \resultscore{.278}{.026} & \resultscore{.370}{.015} & \resultscore{.284}{.018} & \resultscore{.569}{.007} \\
        \addlinespace[2pt]
        \textcolor{\setbasedcolor}{\rule{0.8mm}{1.8ex}}\,Deep Sets & \resultscore{.589}{.031} & \resultscore{.611}{.019} & \resultscore{.540}{.041} & \resultscore{.765}{.120} \\
        \textcolor{\setbasedcolor}{\rule{0.8mm}{1.8ex}}\,Set Transformer & \resultscore{.417}{.064} & \resultscore{.447}{.042} & \resultscore{.383}{.066} & \resultscore{.714}{.164} \\
        \addlinespace[2pt]
        \textcolor{\mpnncolor}{\rule{0.8mm}{1.8ex}}\,GIN & \resultscore{.531}{.073} & \resultscore{.556}{.066} & \resultscore{.436}{.093} & \resultscore{.653}{.193} \\
        \textcolor{\mpnncolor}{\rule{0.8mm}{1.8ex}}\,GCN & \resultscore{.569}{.036} & \resultscore{.589}{.031} & \resultscore{.494}{.017} & \resultscore{.716}{.077} \\
        \textcolor{\mpnncolor}{\rule{0.8mm}{1.8ex}}\,GATv2 & \resultsecond{.695}{.076} & \resultscore{.618}{.089} & \resultscore{.602}{.098} & \resultscore{.858}{.039} \\
        \textcolor{\graphtransformercolor}{\rule{0.8mm}{1.8ex}}\,Graphormer & \resultscore{.669}{.088} & \resultscore{.636}{.114} & \resultscore{.600}{.100} & \resultscore{.836}{.100} \\
        \textcolor{\graphtransformercolor}{\rule{0.8mm}{1.8ex}}\,SAN & \resultscore{.293}{.126} & \resultscore{.385}{.022} & \resultscore{.229}{.049} & \resultscore{.388}{.091} \\
        \textcolor{\graphtransformercolor}{\rule{0.8mm}{1.8ex}}\,GT & \resultscore{.321}{.063} & \resultscore{.397}{.045} & \resultscore{.288}{.032} & \resultscore{.566}{.032} \\
        \textcolor{\generalgraphcolor}{\rule{0.8mm}{1.8ex}}\,\hugo{GFT} & \hugo{\resultscore{.360}{.007}} & \hugo{\resultscore{.382}{.002}} & \hugo{\resultscore{.317}{.002}} & \hugo{\resultscore{.628}{.009}} \\
        \textcolor{\generalgraphcolor}{\rule{0.8mm}{1.8ex}}\,\hugo{GCC} & \hugo{\resultscore{.359}{.010}} & \hugo{\resultscore{.406}{.017}} & \hugo{\resultscore{.313}{.014}} & \hugo{\resultscore{.532}{.008}} \\
        \textcolor{\generalgraphcolor}{\rule{0.8mm}{1.8ex}}\,\hugo{OpenGraph} & \hugo{\resultscore{.370}{.004}} & \hugo{\resultscore{.379}{.005}} & \hugo{\resultscore{.332}{.005}} & \hugo{\resultscore{.544}{.008}} \\
        \textcolor{\generalgraphcolor}{\rule{0.8mm}{1.8ex}}\,\hugo{AnyGraph} & \hugo{\resultscore{.375}{.005}} & \hugo{\resultscore{.390}{.002}} & \hugo{\resultscore{.331}{.006}} & \hugo{\resultscore{.532}{.023}} \\
        \addlinespace[2pt]
        \textcolor{\dagcolor}{\rule{0.8mm}{1.8ex}}\,DAGNN & \resultbest{.884}{.040} & \resultbest{.856}{.028} & \resultbest{.833}{.046} & \resultbest{.935}{.054} \\
        \textcolor{\dagcolor}{\rule{0.8mm}{1.8ex}}\,PACE & \resultscore{.675}{.038} & \resultsecond{.710}{.032} & \resultsecond{.649}{.036} & \resultscore{.876}{.047} \\
        \textcolor{\dagcolor}{\rule{0.8mm}{1.8ex}}\,DAGformer & \resultscore{.584}{.108} & \resultscore{.578}{.048} & \resultscore{.502}{.085} & \resultscore{.726}{.119} \\
        \bottomrule
    \end{tabular*}
\end{table}

LB is binary, with \emph{has bottleneck} as the positive class. Tables~\ref{tab:lb-primary-results} and~\ref{tab:lb-threshold-results} report AUPRC and AUROC by source pair and the threshold-dependent metrics, respectively.
\begin{table}[H]
    \centering
    \caption{LB results across trace sources. Arrows indicate train--test source pairs. Values are mean $\pm$ sample standard deviation over five seeds. \textbf{bold} = best, \underline{underline} = second-best. Colors correspond to input formats~(cf. Table~\ref{tab:overall-leaderboard}).}
    \label{tab:lb-primary-results}
    \scriptsize
    \setlength{\tabcolsep}{2pt}
    \resizebox{\linewidth}{!}{%
    \begin{tabular}{lcccccccc}
        \toprule
        & \multicolumn{4}{c}{AUPRC} & \multicolumn{4}{c}{AUROC} \\
        \cmidrule(lr){2-5}\cmidrule(lr){6-9}
        Model & Datadog$\to$Datadog & Datadog$\to$Uber & Uber$\to$Datadog & Uber$\to$Uber
        & Datadog$\to$Datadog & Datadog$\to$Uber & Uber$\to$Datadog & Uber$\to$Uber \\
        \midrule
        \multicolumn{9}{l}{\textit{Baselines}} \\
        Majority & \resultscore{.333}{.000} & \resultscore{.143}{.000} & \resultscore{.333}{.000} & \resultscore{.143}{.000} & \resultscore{.500}{.000} & \resultscore{.500}{.000} & \resultscore{.500}{.000} & \resultscore{.500}{.000} \\
        Span count & \resultscore{.333}{.000} & \resultscore{.143}{.000} & \resultscore{.333}{.000} & \resultscore{.143}{.000} & \resultscore{.500}{.000} & \resultscore{.500}{.000} & \resultscore{.500}{.000} & \resultscore{.500}{.000} \\
        Max duration & \resultscore{.336}{.000} & \resultscore{.143}{.000} & \resultscore{.336}{.000} & \resultscore{.143}{.000} & \resultscore{.502}{.000} & \resultscore{.487}{.000} & \resultscore{.502}{.000} & \resultscore{.487}{.000} \\
        \midrule
        \textcolor{\callpathcolor}{\rule{0.8mm}{1.8ex}}\,SCPV & \resultscore{.333}{.000} & \resultscore{.143}{.000} & \resultscore{.333}{.000} & \resultscore{.143}{.000} & \resultscore{.500}{.000} & \resultscore{.500}{.000} & \resultscore{.500}{.000} & \resultscore{.500}{.000} \\
        \textcolor{\callpathcolor}{\rule{0.8mm}{1.8ex}}\,STV & \resultscore{.333}{.000} & \resultscore{.143}{.000} & \resultscore{.333}{.000} & \resultscore{.143}{.000} & \resultscore{.500}{.000} & \resultscore{.500}{.000} & \resultscore{.500}{.000} & \resultscore{.500}{.000} \\
        \addlinespace[2pt]
        \textcolor{\lmcolor}{\rule{0.8mm}{1.8ex}}\,Qwen3-4B & \resultsecond{.357}{.005} & \resultscore{.157}{.010} & \resultscore{.324}{.002} & \resultscore{.160}{.006} & \resultsecond{.536}{.008} & \resultscore{.503}{.023} & \resultscore{.479}{.005} & \resultscore{.528}{.010} \\
        \textcolor{\lmcolor}{\rule{0.8mm}{1.8ex}}\,Gemma 3 & \resultscore{.335}{.002} & \resultscore{.139}{.002} & \resultscore{.332}{.004} & \resultscore{.143}{.006} & \resultscore{.509}{.001} & \resultscore{.492}{.010} & \resultscore{.497}{.007} & \resultscore{.503}{.019} \\
        \textcolor{\lmcolor}{\rule{0.8mm}{1.8ex}}\,MiniLM & \resultscore{.339}{.009} & \resultscore{.147}{.014} & \resultscore{.335}{.006} & \resultscore{.149}{.008} & \resultscore{.500}{.011} & \resultscore{.506}{.019} & \resultscore{.492}{.006} & \resultscore{.524}{.016} \\
        \addlinespace[2pt]
        \textcolor{\setbasedcolor}{\rule{0.8mm}{1.8ex}}\,Deep Sets & \resultscore{.341}{.006} & \resultscore{.145}{.008} & \resultscore{.329}{.009} & \resultscore{.162}{.010} & \resultscore{.508}{.009} & \resultscore{.498}{.005} & \resultscore{.486}{.017} & \resultscore{.510}{.011} \\
        \textcolor{\setbasedcolor}{\rule{0.8mm}{1.8ex}}\,Set Transformer & \resultscore{.335}{.010} & \resultscore{.162}{.027} & \resultscore{.328}{.008} & \resultscore{.148}{.007} & \resultscore{.507}{.012} & \resultscore{.507}{.011} & \resultscore{.482}{.013} & \resultscore{.499}{.017} \\
        \addlinespace[2pt]
        \textcolor{\mpnncolor}{\rule{0.8mm}{1.8ex}}\,GIN & \resultscore{.350}{.007} & \resultscore{.154}{.010} & \resultscore{.325}{.011} & \resultscore{.154}{.016} & \resultscore{.521}{.010} & \resultscore{.499}{.004} & \resultscore{.489}{.008} & \resultscore{.514}{.020} \\
        \textcolor{\mpnncolor}{\rule{0.8mm}{1.8ex}}\,GCN & \resultscore{.347}{.021} & \resultscore{.141}{.004} & \resultscore{.316}{.010} & \resultscore{.154}{.011} & \resultscore{.519}{.015} & \resultscore{.485}{.016} & \resultscore{.470}{.005} & \resultscore{.512}{.020} \\
        \textcolor{\mpnncolor}{\rule{0.8mm}{1.8ex}}\,GATv2 & \resultscore{.342}{.012} & \resultscore{.141}{.008} & \resultscore{.323}{.011} & \resultscore{.152}{.011} & \resultscore{.515}{.013} & \resultscore{.493}{.019} & \resultscore{.481}{.017} & \resultscore{.514}{.026} \\
        \textcolor{\graphtransformercolor}{\rule{0.8mm}{1.8ex}}\,Graphormer & \resultscore{.351}{.008} & \resultbest{.177}{.024} & \resultbest{.339}{.011} & \resultscore{.154}{.012} & \resultscore{.521}{.013} & \resultbest{.549}{.032} & \resultbest{.503}{.017} & \resultscore{.508}{.018} \\
        \textcolor{\graphtransformercolor}{\rule{0.8mm}{1.8ex}}\,SAN & \resultscore{.337}{.004} & \resultscore{.142}{.001} & \resultsecond{.337}{.005} & \resultscore{.148}{.004} & \resultscore{.502}{.003} & \resultscore{.499}{.002} & \resultscore{.500}{.005} & \resultscore{.501}{.001} \\
        \textcolor{\graphtransformercolor}{\rule{0.8mm}{1.8ex}}\,GT & \resultscore{.337}{.013} & \resultscore{.143}{.004} & \resultscore{.322}{.008} & \resultscore{.141}{.003} & \resultscore{.501}{.015} & \resultscore{.501}{.015} & \resultscore{.480}{.010} & \resultscore{.490}{.009} \\
        \textcolor{\generalgraphcolor}{\rule{0.8mm}{1.8ex}}\,\hugo{GFT} & \hugo{\resultscore{.345}{.003}} & \hugo{\resultscore{.137}{.007}} & \hugo{\resultscore{.332}{.002}} & \hugo{\resultscore{.171}{.005}} & \hugo{\resultscore{.520}{.003}} & \hugo{\resultscore{.482}{.018}} & \hugo{\resultscore{.488}{.002}} & \hugo{\resultscore{.570}{.008}} \\
        \textcolor{\generalgraphcolor}{\rule{0.8mm}{1.8ex}}\,\hugo{GCC} & \hugo{\resultscore{.325}{.001}} & \hugo{\resultscore{.150}{.002}} & \hugo{\resultscore{.328}{.001}} & \hugo{\resultscore{.146}{.004}} & \hugo{\resultscore{.491}{.007}} & \hugo{\resultscore{.503}{.003}} & \hugo{\resultscore{.494}{.005}} & \hugo{\resultscore{.499}{.001}} \\
        \textcolor{\generalgraphcolor}{\rule{0.8mm}{1.8ex}}\,\hugo{OpenGraph} & \hugo{\resultscore{.336}{.007}} & \hugo{\resultscore{.149}{.010}} & \hugo{\resultscore{.333}{.007}} & \hugo{\resultscore{.150}{.011}} & \hugo{\resultscore{.493}{.005}} & \hugo{\resultscore{.505}{.017}} & \hugo{\resultscore{.491}{.006}} & \hugo{\resultscore{.504}{.020}} \\
        \textcolor{\generalgraphcolor}{\rule{0.8mm}{1.8ex}}\,\hugo{AnyGraph} & \hugo{\resultscore{.337}{.005}} & \hugo{\resultscore{.148}{.009}} & \hugo{\resultscore{.329}{.006}} & \hugo{\resultscore{.155}{.004}} & \hugo{\resultscore{.501}{.004}} & \hugo{\resultscore{.500}{.018}} & \hugo{\resultscore{.500}{.005}} & \hugo{\resultscore{.507}{.006}} \\
        \addlinespace[2pt]
        \textcolor{\dagcolor}{\rule{0.8mm}{1.8ex}}\,DAGNN & \resultbest{.395}{.039} & \resultscore{.155}{.022} & \resultscore{.332}{.002} & \resultbest{.246}{.017} & \resultbest{.555}{.029} & \resultscore{.487}{.019} & \resultscore{.483}{.005} & \resultbest{.644}{.029} \\
        \textcolor{\dagcolor}{\rule{0.8mm}{1.8ex}}\,PACE & \resultscore{.342}{.012} & \resultscore{.147}{.006} & \resultscore{.333}{.005} & \resultscore{.183}{.026} & \resultscore{.513}{.013} & \resultscore{.496}{.010} & \resultscore{.500}{.010} & \resultscore{.548}{.050} \\
        \textcolor{\dagcolor}{\rule{0.8mm}{1.8ex}}\,DAGformer & \resultscore{.344}{.010} & \resultsecond{.166}{.021} & \resultscore{.336}{.002} & \resultsecond{.233}{.041} & \resultscore{.515}{.012} & \resultsecond{.527}{.040} & \resultsecond{.502}{.003} & \resultsecond{.617}{.073} \\
        \bottomrule
    \end{tabular}}
\end{table}

\begin{table}[H]
    \centering
    \caption{LB threshold-dependent results. For each seed, metrics are averaged across the four train--test source pairs. Values are mean $\pm$ sample standard deviation over five seeds. \textbf{bold} = best, \underline{underline} = second-best. Colors correspond to input formats~(cf. Table~\ref{tab:overall-leaderboard}).}
    \label{tab:lb-threshold-results}
    \scriptsize
    \setlength{\tabcolsep}{4pt}
    \begin{tabular*}{\linewidth}{@{\extracolsep{\fill}}lcccc}
        \toprule
        Model & Precision & Recall & F1 & Accuracy \\
        \midrule
        \multicolumn{5}{@{}l}{\textit{Baselines}} \\
        Majority & \resultscore{.000}{.000} & \resultscore{.000}{.000} & \resultscore{.000}{.000} & \resultbest{.762}{.000} \\
        Span count & \resultscore{.000}{.000} & \resultscore{.000}{.000} & \resultscore{.000}{.000} & \resultbest{.762}{.000} \\
        Max duration & \resultscore{.241}{.000} & \resultscore{.557}{.000} & \resultscore{.246}{.000} & \resultscore{.409}{.000} \\
        \midrule
        \textcolor{\callpathcolor}{\rule{0.8mm}{1.8ex}}\,SCPV & \resultscore{.095}{.053} & \resultscore{.400}{.224} & \resultscore{.150}{.084} & \resultscore{.552}{.117} \\
        \textcolor{\callpathcolor}{\rule{0.8mm}{1.8ex}}\,STV & \resultscore{.167}{.065} & \resultbest{.700}{.274} & \resultscore{.263}{.103} & \resultscore{.395}{.143} \\
        \addlinespace[2pt]
        \textcolor{\lmcolor}{\rule{0.8mm}{1.8ex}}\,Qwen3-4B & \resultscore{.247}{.003} & \resultscore{.334}{.142} & \resultscore{.197}{.055} & \resultscore{.602}{.088} \\
        \textcolor{\lmcolor}{\rule{0.8mm}{1.8ex}}\,Gemma 3 & \resultscore{.072}{.066} & \resultscore{.220}{.230} & \resultscore{.103}{.095} & \resultscore{.648}{.120} \\
        \textcolor{\lmcolor}{\rule{0.8mm}{1.8ex}}\,MiniLM & \resultscore{.024}{.053} & \resultscore{.100}{.224} & \resultscore{.037}{.084} & \resultsecond{.709}{.117} \\
        \addlinespace[2pt]
        \textcolor{\setbasedcolor}{\rule{0.8mm}{1.8ex}}\,Deep Sets & \resultscore{.080}{.058} & \resultscore{.097}{.095} & \resultscore{.046}{.035} & \resultscore{.696}{.066} \\
        \textcolor{\setbasedcolor}{\rule{0.8mm}{1.8ex}}\,Set Transformer & \resultscore{.071}{.065} & \resultscore{.300}{.274} & \resultscore{.113}{.103} & \resultscore{.605}{.143} \\
        \addlinespace[2pt]
        \textcolor{\mpnncolor}{\rule{0.8mm}{1.8ex}}\,GIN & \resultscore{.142}{.094} & \resultscore{.166}{.154} & \resultscore{.123}{.091} & \resultscore{.679}{.086} \\
        \textcolor{\mpnncolor}{\rule{0.8mm}{1.8ex}}\,GCN & \resultscore{.179}{.074} & \resultscore{.344}{.314} & \resultscore{.188}{.148} & \resultscore{.582}{.166} \\
        \textcolor{\mpnncolor}{\rule{0.8mm}{1.8ex}}\,GATv2 & \resultscore{.131}{.086} & \resultscore{.300}{.188} & \resultscore{.148}{.084} & \resultscore{.603}{.098} \\
        \textcolor{\graphtransformercolor}{\rule{0.8mm}{1.8ex}}\,Graphormer & \resultscore{.071}{.106} & \resultscore{.239}{.336} & \resultscore{.093}{.131} & \resultscore{.630}{.189} \\
        \textcolor{\graphtransformercolor}{\rule{0.8mm}{1.8ex}}\,SAN & \resultscore{.071}{.065} & \resultscore{.249}{.250} & \resultscore{.092}{.094} & \resultscore{.623}{.132} \\
        \textcolor{\graphtransformercolor}{\rule{0.8mm}{1.8ex}}\,GT & \resultscore{.048}{.106} & \resultscore{.200}{.447} & \resultscore{.075}{.168} & \resultscore{.657}{.234} \\
        \textcolor{\generalgraphcolor}{\rule{0.8mm}{1.8ex}}\,\hugo{GFT} & \hugo{\resultscore{.145}{.104}} & \hugo{\resultscore{.430}{.298}} & \hugo{\resultscore{.190}{.124}} & \hugo{\resultscore{.541}{.170}} \\
        \textcolor{\generalgraphcolor}{\rule{0.8mm}{1.8ex}}\,\hugo{GCC} & \hugo{\resultscore{.175}{.047}} & \hugo{\resultscore{.094}{.078}} & \hugo{\resultscore{.083}{.052}} & \hugo{\resultscore{.705}{.052}} \\
        \textcolor{\generalgraphcolor}{\rule{0.8mm}{1.8ex}}\,\hugo{OpenGraph} & \hugo{\resultscore{.235}{.001}} & \hugo{\resultscore{.567}{.080}} & \hugo{\resultbest{.320}{.027}} & \hugo{\resultscore{.477}{.035}} \\
        \textcolor{\generalgraphcolor}{\rule{0.8mm}{1.8ex}}\,\hugo{AnyGraph} & \hugo{\resultscore{.244}{.008}} & \hugo{\resultscore{.243}{.076}} & \hugo{\resultscore{.230}{.026}} & \hugo{\resultscore{.649}{.047}} \\
        \addlinespace[2pt]
        \textcolor{\dagcolor}{\rule{0.8mm}{1.8ex}}\,DAGNN & \resultsecond{.256}{.034} & \resultsecond{.600}{.276} & \hugo{\resultsecond{.310}{.062}} & \resultscore{.474}{.149} \\
        \textcolor{\dagcolor}{\rule{0.8mm}{1.8ex}}\,PACE & \resultscore{.171}{.070} & \resultscore{.456}{.287} & \resultscore{.228}{.094} & \resultscore{.534}{.138} \\
        \textcolor{\dagcolor}{\rule{0.8mm}{1.8ex}}\,DAGformer & \resultbest{.278}{.037} & \resultscore{.458}{.191} & \hugo{\resultscore{.265}{.066}} & \resultscore{.530}{.111} \\
        \bottomrule
    \end{tabular*}
\end{table}

\clearpage
\subsection{\texorpdfstring{\hugo{Statistical Comparisons}}{Statistical Comparisons}}\label{app:intrinsic_stats}

\begin{figure}[H]
    \centering
    \includegraphics[width=\linewidth]{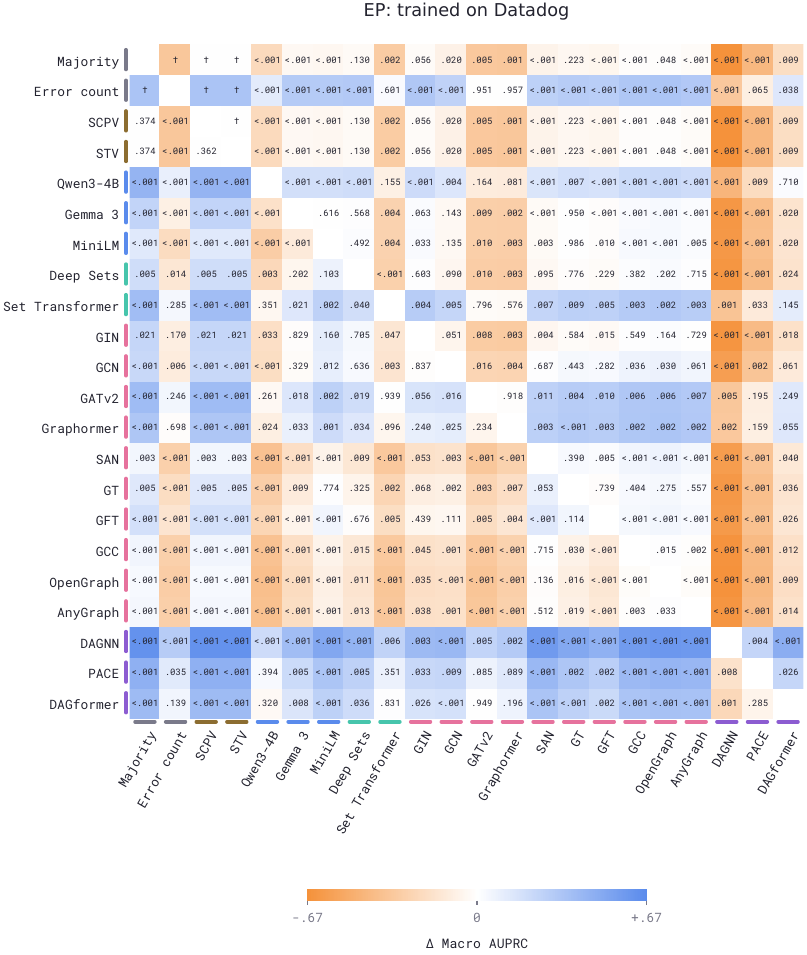}
    \caption{\hugo{\textbf{EP, training on Datadog, Macro AUPRC.} The lower triangle reports Datadog$\to$Datadog comparisons and the upper triangle Datadog$\to$Uber comparisons. Values are two-sided paired $t$-test $p$-values across 5 seeds on the fixed test set. Color encodes the mean score difference (row minus column). A $\dagger$ marks zero variance in the paired differences, for which the test is undefined. Colored markers identify input formats as in Table~\ref{tab:overall-leaderboard}.}}
    \label{fig:stats-ep-obs}
\end{figure}

\begin{figure}[H]
    \centering
    \includegraphics[width=\linewidth]{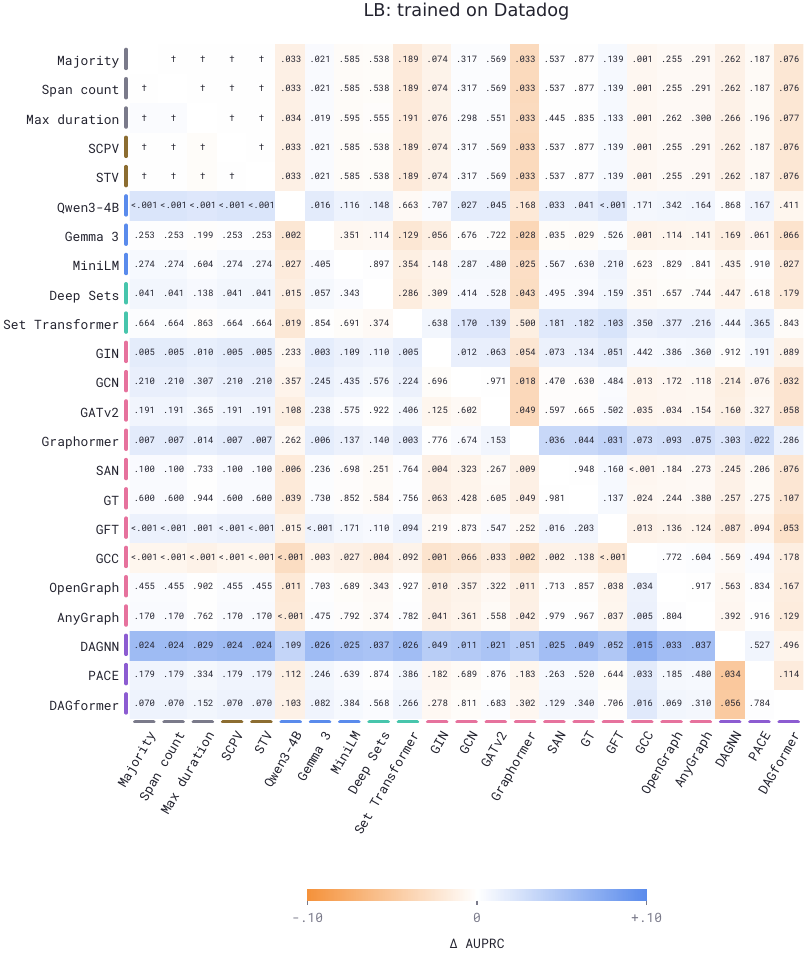}
    \caption{\hugo{\textbf{LB, training on Datadog, AUPRC.} The lower triangle reports Datadog$\to$Datadog comparisons and the upper triangle Datadog$\to$Uber comparisons. Values are two-sided paired $t$-test $p$-values across 5 seeds on the fixed test set. Color encodes the mean score difference (row minus column). A $\dagger$ marks zero variance in the paired differences, for which the test is undefined.}}
    \label{fig:stats-lb-obs}
\end{figure}

\begin{figure}[H]
    \centering
    \includegraphics[width=\linewidth]{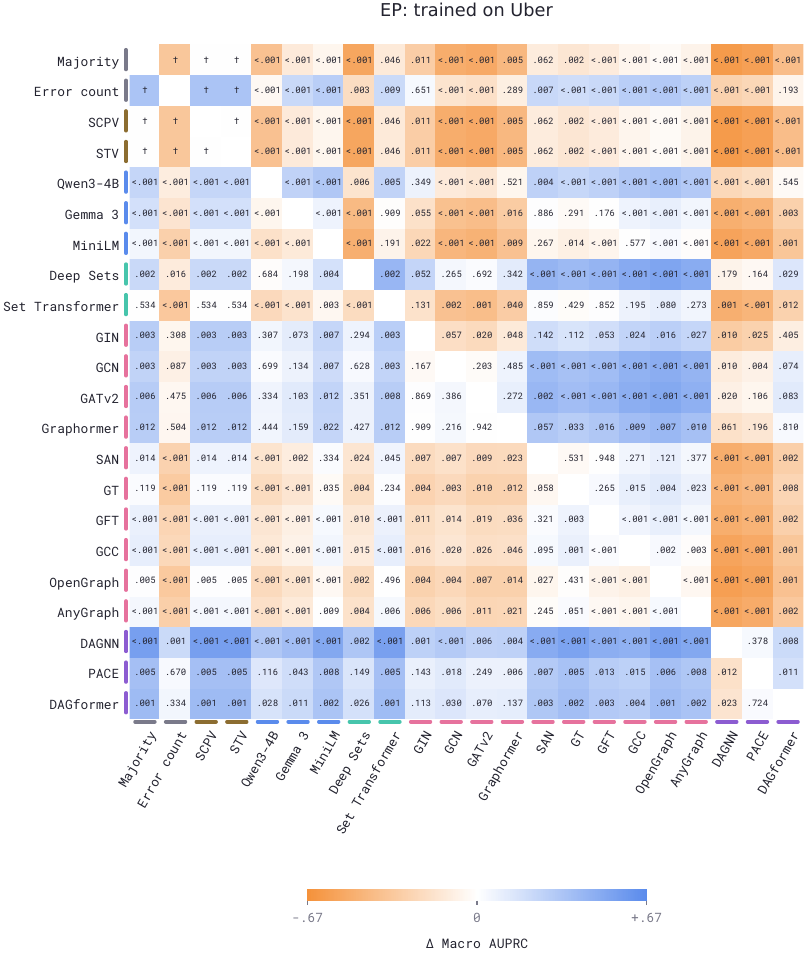}
    \caption{\hugo{\textbf{EP, training on Uber, Macro AUPRC.} The lower triangle reports Uber$\to$Datadog comparisons and the upper triangle Uber$\to$Uber comparisons. Values are two-sided paired $t$-test $p$-values across 5 seeds on the fixed test set. Color encodes the mean score difference (row minus column). A $\dagger$ marks zero variance in the paired differences, for which the test is undefined.}}
    \label{fig:stats-ep-uber}
\end{figure}

\begin{figure}[H]
    \centering
    \includegraphics[width=0.84\linewidth]{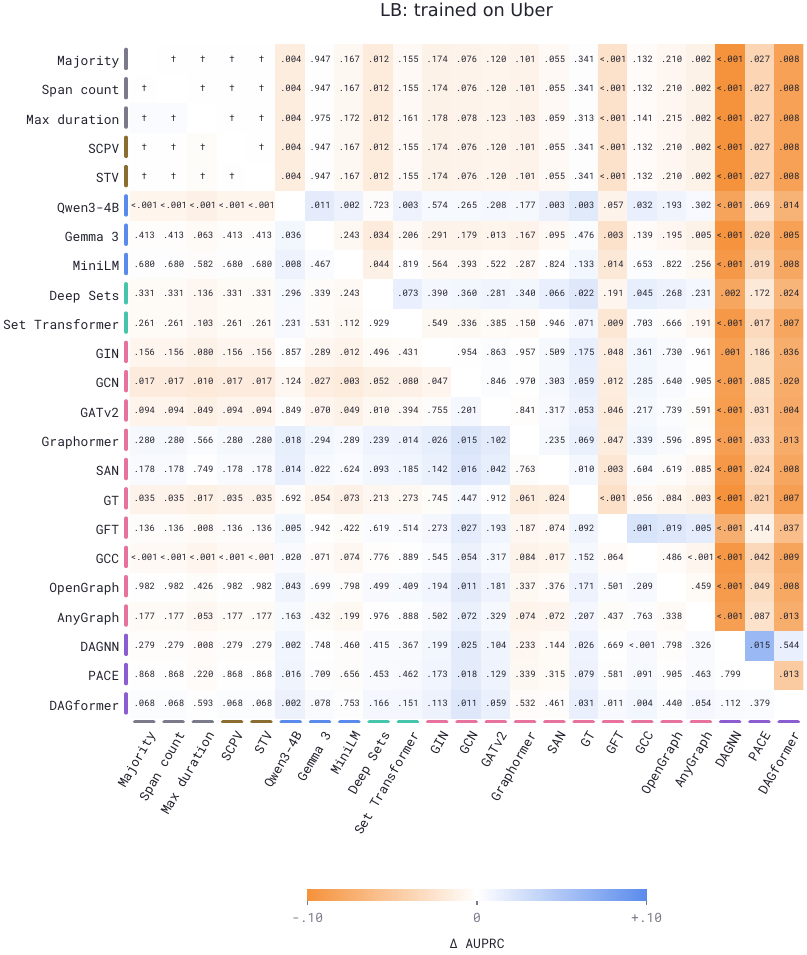}
    \caption{\hugo{\textbf{LB, training on Uber, AUPRC.} The lower triangle reports Uber$\to$Datadog comparisons and the upper triangle Uber$\to$Uber comparisons. Values are two-sided paired $t$-test $p$-values across 5 seeds on the fixed test set. Color encodes the mean score difference (row minus column). A $\dagger$ marks zero variance in the paired differences, for which the test is undefined.}}
    \label{fig:stats-lb-uber}
\end{figure}

\hugo{Figures~\ref{fig:stats-ep-obs}--\ref{fig:stats-lb-uber} report all pairwise EP and LB tests for each train--test source pair, including the task-specific baselines.}

\clearpage

\clearpage

\clearpage

\section{Encoder and Implementation Details}
\label{app:encoder_details}

\subsection{Trace Inputs}

\begin{figure}[h]
    \centering
    \includegraphics[width=0.40\linewidth]{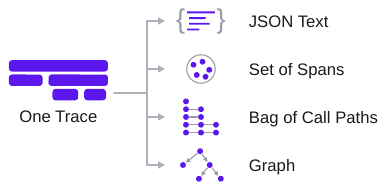}
    \caption{The input views derived from each trace.}
    \label{fig:trace-input-views}
\end{figure}

Figure~\ref{fig:trace-input-views} summarizes the four inputs derived from each trace. \hugo{Task-trained} set-based and graph encoders \hugo{embed} \texttt{service}, \texttt{operation\_name}, and \texttt{resource\_name}. \hugo{Each field uses 32-dimensional lookup embeddings trained jointly with the encoder.} \hugo{They} concatenate one-hot encodings of \texttt{status}, \texttt{span\_kind}, \texttt{type}, and \texttt{language} with span duration after a $\log(1+x)$ transform and start time min--max normalized within each trace. Categorical vocabularies are fitted on the corresponding training split. \hugo{Unseen values map to a reserved unknown embedding or one-hot bin, preserving spans and other attributes.} General graph encoders use symmetrized parent--child edges, while DAG-aware encoders retain their direction.
\hugo{STV and SCPV collect unseen call paths in an extra coordinate. Language encoders use pretrained tokenization without task-fitted identifier vocabularies. Pretrained graph encoders use model-specific preprocessing. GFT encodes serialized span attributes with its frozen sentence encoder and graph encoder, concatenating mean-pooled embeddings with tree-vocabulary codes. GCC uses degree, spectral positional features, and a root indicator. OpenGraph uses adjacency spectral features. AnyGraph combines spectral projections of adjacency and span attributes.}

\subsection{Encoder Configurations}

\begin{table}[H]
    \centering
    \scriptsize
    \setlength{\tabcolsep}{3.2pt}
    \renewcommand{\arraystretch}{1.08}
    \caption{Encoder configurations. Parameters exclude task-specific projection and prediction heads. Colors correspond to input formats~(cf. Table~\ref{tab:overall-leaderboard}).}
    \label{tab:encoder-configurations}
    \begin{tabularx}{\linewidth}{lrrcX}
        \toprule
        Encoder & Parameters & Output dim. & Pretrained & Configuration \\
        \midrule
        \textcolor{\lmcolor}{\rule{0.8mm}{1.8ex}}\,MiniLM \citeyearpar{wangMINILMDeepSelfattention2020,reimersSentenceBERTSentenceEmbeddings2019} & 22.7M & 384 & Yes & \{chunk: 256, overlap: 64, token pool: mean, chunk pool: weighted mean\} \\
        \textcolor{\lmcolor}{\rule{0.8mm}{1.8ex}}\,Gemma 3 \citeyearpar{embedding_gemma_2025} & 300M & 768 & Yes & \{chunk: 2{,}048, overlap: 256, token pool: mean, chunk pool: weighted mean\} \\
        \textcolor{\lmcolor}{\rule{0.8mm}{1.8ex}}\,Qwen3-Embedding-4B \citeyearpar{zhangQwen3EmbeddingAdvancing2025} & 4B & 2{,}560 & Yes & \{chunk: 32{,}768, overlap: 256, token pool: last, chunk pool: weighted mean\} \\
        \addlinespace[2pt]
        \textcolor{\setbasedcolor}{\rule{0.8mm}{1.8ex}}\,Deep Sets \citeyearpar{zaheerDeepSets2017} & 1.48M & 128 & No & \{$\phi$ layers: 4, $\rho$ layers: 4, hidden dim.: 384, pool: sum\} \\
        \textcolor{\setbasedcolor}{\rule{0.8mm}{1.8ex}}\,Set Transformer \citeyearpar{leeSetTransformerFramework2019} & 1.45M & 128 & No & \{ISAB blocks: 5, heads: 8, inducing points: 32, PMA seeds: 1\} \\
        \addlinespace[2pt]
        \textcolor{\mpnncolor}{\rule{0.8mm}{1.8ex}}\,GCN \citeyearpar{kipfSemiSupervisedClassificationGraph2017a} & 0.60M & 256 & No & \{layers: 4, hidden dim.: 128, pool: mean\} \\
        \textcolor{\mpnncolor}{\rule{0.8mm}{1.8ex}}\,GATv2 \citeyearpar{brodyHowAttentiveAre2021} & 1.07M & 256 & No & \{layers: 4, hidden dim.: 128, heads: 4, pool: mean\} \\
        \textcolor{\mpnncolor}{\rule{0.8mm}{1.8ex}}\,GIN \citeyearpar{xu*HowPowerfulAre2018} & 0.80M & 256 & No & \{layers: 4, hidden dim.: 128, pool: JK-sum\} \\
        \textcolor{\graphtransformercolor}{\rule{0.8mm}{1.8ex}}\,GT \citeyearpar{dwivediGeneralizationTransformerNetworks2021} & 1.84M & 128 & No & \{layers: 10, heads: 8, Laplacian eigenvectors: 8, norm: batch, pool: mean\} \\
        \textcolor{\graphtransformercolor}{\rule{0.8mm}{1.8ex}}\,Graphormer \citeyearpar{yingTransformersReallyPerform2021} & 43.8M & 768 & No & \{layers: 12, heads: 16, max. spatial distance: 20, pool: virtual node\} \\
        \textcolor{\graphtransformercolor}{\rule{0.8mm}{1.8ex}}\,SAN \citeyearpar{kreuzerRethinkingGraphTransformers2021a} & 2.17M & 128 & No & \{layers: 10, heads: 8, Laplacian eigenvectors: 10, norm: batch, pool: sum\} \\
        \textcolor{\generalgraphcolor}{\rule{0.8mm}{1.8ex}}\,\hugo{GFT} & \hugo{73.8M} & \hugo{3{,}840} & \hugo{Yes} & \leavevmode\hugo{\{pool: mean\}} \\
        \textcolor{\generalgraphcolor}{\rule{0.8mm}{1.8ex}}\,\hugo{GCC} & \hugo{61.9K} & \hugo{64} & \hugo{Yes} & \leavevmode\hugo{\{pool: sum\}} \\
        \textcolor{\generalgraphcolor}{\rule{0.8mm}{1.8ex}}\,\hugo{OpenGraph} & \hugo{25.2M} & \hugo{1{,}024} & \hugo{Yes} & \leavevmode\hugo{\{pool: sum\}} \\
        \textcolor{\generalgraphcolor}{\rule{0.8mm}{1.8ex}}\,\hugo{AnyGraph} & \hugo{16.9M} & \hugo{512} & \hugo{Yes} & \leavevmode\hugo{\{pool: mean\}} \\
        \addlinespace[2pt]
        \textcolor{\dagcolor}{\rule{0.8mm}{1.8ex}}\,DAGNN \citeyearpar{thostDirectedAcyclicGraph2020} & 0.97M & 128 & No & \{layers: 2, propagation: bidirectional, aggregation: attention, pool: max endpoint\} \\
        \textcolor{\dagcolor}{\rule{0.8mm}{1.8ex}}\,PACE \citeyearpar{dongPACEParallelizableComputation2022} & 1.07M & 128 & No & \{layers: 3, heads: 8, pool: virtual sink\} \\
        \textcolor{\dagcolor}{\rule{0.8mm}{1.8ex}}\,DAGformer \citeyearpar{luoTransformersDirectedAcyclic2023} & 1.71M & 128 & No & \{layers: 4, heads: 8, extractor: 3-hop, encoding: depth, pool: mean\} \\
        \bottomrule
    \end{tabularx}
\end{table}

Gemma 3 denotes the \texttt{google/embeddinggemma-300m} checkpoint. For the language encoders \hugo{and GFMs}, only task-specific downstream components are trained. In TR, Qwen3-Embedding-4B encodes the query for every non-language trace encoder. Language configurations share their respective encoder across the query and trace towers.

\subsection{Task-Specific Optimization}

All neural experiments ran on NVIDIA A100 GPUs. Table~\ref{tab:task-training-configurations} gives the task-level training configurations.\looseness-1

\begin{table}[H]
    \centering
    \footnotesize
    \setlength{\tabcolsep}{4pt}
    \caption{Task-specific optimization configurations.}
    \label{tab:task-training-configurations}
    \begin{tabular*}{\linewidth}{@{\extracolsep{\fill}}llllrr}
        \toprule
        Task & Objective & Head & Optimizer & Learning rate & Max epochs \\
        \midrule
        TR & Margin ranking, $m=1$ & Linear projections & AdamW & $[10^{-4},\,7\!\times\!10^{-4}]$ & 50 \\
        FD & Class-weighted BCE & Linear & AdamW & $[10^{-5},\,3\!\times\!10^{-2}]$ & 100 \\
        LB & Class-weighted CE & Linear & AdamW & $[10^{-4},\,10^{-3}]$ & 50 \\
        EP & Class-weighted CE & Linear & AdamW & $[10^{-4},\,10^{-3}]$ & 50 \\
        \bottomrule
    \end{tabular*}
\end{table}

\end{document}